\documentclass[10pt,letterpaper]{article}
\usepackage[margin=1in]{geometry}
\usepackage{amsmath,amssymb,amsthm,booktabs,longtable,graphicx,microtype}
\usepackage[authoryear,round]{natbib}
\usepackage{xurl,array,placeins,flafter,etoolbox,enumitem,needspace,xcolor,hyperref,algorithm}
\usepackage{wrapfig}
\usepackage{fontawesome5}
\AtBeginEnvironment{figure}{\setlength{\abovecaptionskip}{3pt}}
\makeatletter
\patchcmd{\LT@makecaption}{\reset@font}{\reset@font\normalsize}
  {}{\PackageError{draft}{Could not set longtable caption size}{Check the longtable caption definition.}}
\makeatother
\hypersetup{hypertexnames=false,colorlinks=true,linkcolor=blue,citecolor=blue,urlcolor=blue,
  pdftitle={Adaptive Residual Transport for Counterfactual World Models},
  pdfauthor={Ning Ning}}
\newtheorem{proposition}{Proposition}
\newtheorem{lemma}[proposition]{Lemma}
\newtheorem{corollary}[proposition]{Corollary}
\newtheorem*{linearrestatement}{Proposition~\ref{prop:linear} (restated)}
\newtheorem*{scorerestatement}{Proposition~\ref{prop:score} (restated)}
\newtheorem*{sphericalrestatement}{Proposition~\ref{prop:spherical} (restated)}
\newcommand{\E}{\mathbb E}
\newcommand{\tr}{\operatorname{tr}}
\newcommand{\Cov}{\operatorname{Cov}}
\newcommand{\R}{\mathbb R}
\newcommand{\SO}{\operatorname{SO}}
\newcommand{\diag}{\operatorname{diag}}
\newcommand{\norm}[1]{\left\lVert#1\right\rVert}
\newcommand{\FollowupStatus}{This section expands the appearance and nonvisual state-space studies summarized in Section~\ref{sec:experiment}, and reports exploratory calibration sensitivity on the mechanism-study datasets.}

\title{Adaptive Residual Transport for Counterfactual World Models}
\author{Ning Ning\\Department of Statistics, 
Texas A\&M University\\
\texttt{patning@tamu.edu}}
\date{\small\href{https://github.com/patning/ART}{\textcolor{black}{\faGithub\enspace\nolinkurl{github.com/patning/ART}}}}
\begin{document}
\maketitle
\begin{abstract}
\normalsize
Counterfactual World Models (CWMs) extend world models from predicting
outcomes under chosen actions to inferring what would have happened under
an alternative action in the same observed event, holding the underlying
disturbance realization fixed. When actions change the magnitude or
orientation of that disturbance's effect, accurate counterfactual prediction requires adapting the
observed factual residual to the alternative action. We introduce Adaptive
Residual Transport (ART), which separates covariance scale and shape to
select constant, gain, rotation, or combined disturbance geometry from
factual data, then calibrates the residual correction. ART transports the
physical disturbance while accounting separately for shared prediction
error and readout noise, aligning the correction with action-dependent
dynamics and weighting the observed residual by its reliability.
Under explicit shared-error assumptions, we derive the
population-optimal linear residual correction, which motivates ART.
In the mechanism study, using a supervised two-dimensional endpoint
readout, thirty independently generated datasets span four disturbance
mechanisms. Relative to matched after-readout CWM correction, ART reduces
pooled physical normalized mean squared error
by 56.9\% under anisotropic rotation and 34.2\% under positive gain, with
improvements in all ten rotation fits and all five gain fits. An appearance study
with forty fits in ten paired seed blocks confirms reductions of 60.0\%
for rotation and 50.8\% for combined gain/rotation with persistent appearance.
Descriptive planning success increases by 13.5 and 12.1 percentage points
in these two settings. Exploratory component ablations support the roles of
learned geometry and residual calibration in the observed gains.
\end{abstract}

\section{Introduction and related work}\label{sec:introduction}
\begin{figure}[!t]
\centering
\includegraphics[width=\linewidth]{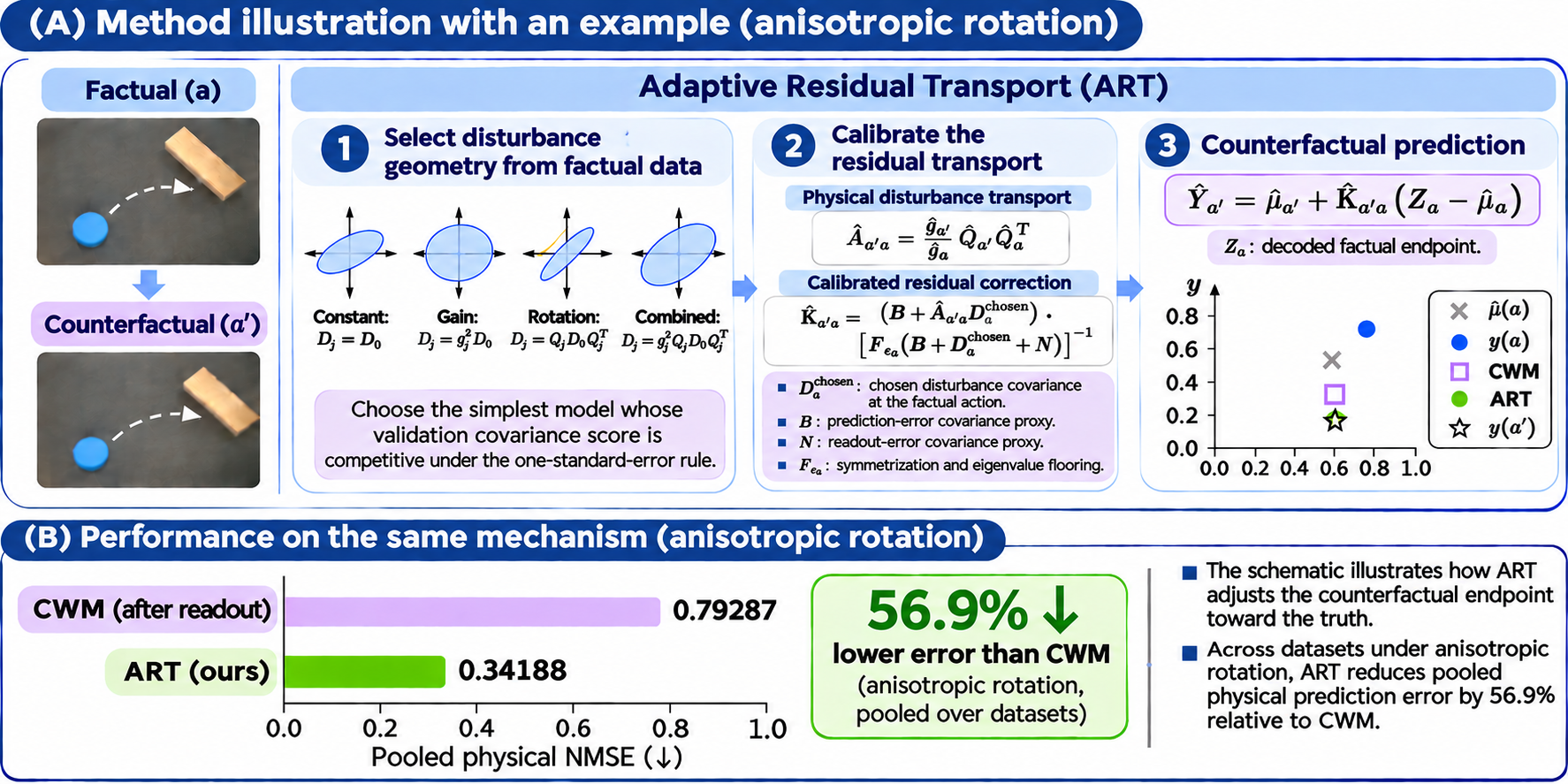}
\vspace{-0.4cm}
\caption{Conceptual illustration of ART under anisotropic rotation.
(A) Factual and alternative actions, denoted $a$ and $a'$ in the graphic,
motivate geometry selection, residual calibration, and endpoint prediction.
(B) Pooled physical NMSE is 0.79287 for
CWM and 0.34188 for ART, giving a 56.9\% reduction in the ten rotation datasets in the mechanism study
(Table~\ref{tab:current-primary}). The CWM-minus-ART difference is 0.45099,
with nominal Bonferroni-adjusted interval $[0.42377,0.48089]$
(Table~\ref{tab:primary-family}).}
\label{fig:art-introduction}
\end{figure}

\paragraph{World models and predictive representations.}
World models learn how an environment evolves and responds to actions,
supporting planning from images and policy learning through imagined
experience \citep{worldmodels,planet,dreamer}. Prediction need not reproduce
every observation detail: MuZero learns quantities useful for planning
without reconstructing the environment \citep{muzero}. The prediction target
determines which aspects of the world a model must represent.
Joint-embedding predictive architectures (JEPAs) make this choice explicit
by predicting target representations from context representations, rather
than requiring reconstruction in observation space \citep{lecun2022,ijepa}.
This lets prediction concentrate on retained information without modeling
every unpredictable texture or pixel. I-JEPA applies this principle to
images, V-JEPA to video, and V-JEPA~2 to action-conditioned prediction and
robot planning \citep{ijepa,vjepa,vjepa2}. Reusable features also allow a
frozen encoder to support a separately trained dynamics model, as in
DINO-WM \citep{dinowm}. These advantages motivate our feature prediction.

\paragraph{Counterfactual prediction and ART.}
What would another action have produced under the same realized disturbance?
Factual prediction accuracy alone does not determine this association.
Counterfactual World Models (CWM) reuse the observed factual residual
\citep{cwm}, but actions can change disturbance amplitude or direction.
A decoded residual also contains prediction and readout error; transporting
these components as physical disturbance can increase prediction error.
To address this problem, we introduce Adaptive Residual Transport (ART), a residual correction for
counterfactual world-model predictions in decoded two-dimensional physical
coordinates. ART separates corrected covariance scale from normalized shape,
fits sixteen constant, positive-gain, rotation, and combined models, and
selects their complexity using factual validation. Prediction-error and
readout-noise proxies then weight the factual residual.
Figure~\ref{fig:art-introduction} illustrates the procedure and
its effect under anisotropic rotation.

\paragraph{Contributions.}
Our contributions are threefold:
\begin{itemize}[leftmargin=*,topsep=3pt,itemsep=3pt,parsep=0pt]
\item \textbf{Adaptive residual correction.} We construct a structured
covariance family that separates scale from shape, select its complexity
using disjoint factual validation, and integrate the selected geometry
with calibrated residual prediction.
\item \textbf{Population analysis and frame identification.} Under explicit
shared-error assumptions, we characterize the optimal linear residual
rule and conditions for resolving relative frames, while distinguishing
covariance fit from identification of a same-event coupling.
\item \textbf{Matched evaluation and component ablations.} We compare ART
with CWM in a thirty-dataset mechanism experiment and a separate
appearance-sensitivity experiment with ten paired seed blocks. ART ablations, calibration sensitivity, and stress
tests assess performance across mechanisms and data budgets. All methods
share fitted visual models and a supervised factual-endpoint readout.
\end{itemize}

\paragraph{Relation to prior work.}
CWM's Eqs.~(6)--(7) define its feature and physical-readout corrections;
Sections~3.2 and 4.1 discuss action--disturbance interactions and gain faults
\citep{cwm}. We adapt pinned code \citep{cwmcode} with a new renderer,
feature aggregation, and query design.
Transport-based counterfactual models \citep{delara}, bijective causal
models \citep{bijective}, and counterfactual cocycles \citep{cocycles} clarify
the structural requirements behind distributional couplings
\citep{bongers}.
Linear estimation \citep{kalman}, covariance scoring \citep{dawid,gneiting},
and the one-standard-error preference \citep{esl} are established ingredients;
DINOv2 supplies the frozen representation \citep{dinov2}. Supplementary Section~\ref{app:literature} expands these connections
including residual correction in control.

\section{Prediction problem and population characterization}\label{sec:population}
\paragraph{Shared prediction setting.}
We write $\R$ and $\mathbb Z$ for the real numbers and integers.
Vectors are columns; $I$ is the two-dimensional identity, $\top$ denotes
transpose, and $\norm{\cdot}$ is the Euclidean norm. We write $\E$, $\Cov$,
$\tr$, $\det$, and $\diag$ for expectation, covariance, trace, determinant,
and a diagonal matrix; $\succ0$ denotes symmetric positive definiteness. Matrix square
roots are principal symmetric roots.
In our controlled visual setting, let $a=(u_a,q_a)$ be the factual (source) action
and $b=(u_b,q_b)$ the counterfactual (target) action,
where $u\in\R^2$ is applied force and $q\in[-1,1]$ controls disturbance
gain/orientation. For an action label $j$, let $Y_j\in\R^2$ be the physical
endpoint and $o_j$ its rendered image. The factual image $o_a$ is observed;
$Y_b$ is the same-event counterfactual target, as in CWM \citep{cwm}.
Let $\mathcal H$ be the two-frame pre-action visual history, $f$ the frozen
image encoder, $z=f(o)$ the features of an image $o$, $m_z(\mathcal H,j)$ the
predicted endpoint features, and $\rho$ the supervised feature-to-position
readout. Both methods use the same fitted encoder, predictor, and readout.
\paragraph{Common readout calibration in our comparison.}
For a separate calibration subset of 500 factual image/endpoint
pairs $(o_i,Y_i)$, define the estimated readout bias
$\widehat\beta\in\R^2$ and bias-corrected readout by
\begin{equation}
 \widehat\beta=\frac1{500}\sum_{i=1}^{500}[\rho(f(o_i))-Y_i]
 \qquad\text{and}\qquad
 \widetilde\rho(z)=\rho(z)-\widehat\beta.
 \label{eq:readout-bias}
\end{equation}
Define the decoded endpoint prediction $\widehat\mu_j$ under action $j$,
decoded factual endpoint $Z_a$, and factual readout error $\nu_a=Z_a-Y_a$ by
$\widehat\mu_j=\widetilde\rho(m_z(\mathcal H,j))$ and
$Z_a=\widetilde\rho(f(o_a))=Y_a+\nu_a$. This bias correction is part of
our common experimental interface. Its constant shift cancels in $r_a$ below.
\paragraph{CWM baseline and ART extension.}
With observed factual residual $r_a$ and residual-correction matrix
$K_{ba}\in\R^{2\times2}$, both methods take the form
\begin{equation}
 \widehat Y_b=\widehat\mu_b+K_{ba}r_a\qquad\text{and}\qquad
 r_a=Z_a-\widehat\mu_a.\label{eq:prediction}
\end{equation}
CWM after readout uses $K_{ba}=I$, directly adding the observed residual
to the alternative-action prediction. ART instead estimates $K_{ba}$
from factual data to account for action-dependent disturbance geometry
and prediction/readout error (Section~\ref{sec:art-main}).
Feature-space CWM instead returns
$\widetilde\rho(f(o_a)+m_z(\mathcal H,b)-m_z(\mathcal H,a))$.
Nonlinear decoding makes these two CWM corrections different. Our method comparison uses the after-readout form.

\paragraph{Gain/rotation model: origin and physical motivation.}
We adopt a controlled planar model of the action--disturbance interactions
studied by CWM, whose gain-fault experiments and scaled-rotation construction
provide direct precedents \citep[Section~4.1 and Appendix~E.5]{cwm}.
Action-dependent noise amplitude is also motivated by signal-dependent
motor noise \citep{harriswolpert}, while body-to-world transformations motivate
orientation-dependent effects \citep{fossen}. Supplementary Section~\ref{app:structural-derivations}
details these connections.
For population analysis, let $\mu_j$ be the noiseless endpoint component,
$w_j$ the disturbance contribution to that endpoint, and $\xi\in\R^2$ a centered latent disturbance with
covariance $\Lambda$, shared across actions for one event. Let $g_j>0$ be
its scale and $Q_j\in\SO(2)$ its planar rotation, where $\SO(2)$ is the
group of orientation-preserving orthogonal $2\times2$ matrices. The model
and its physical disturbance map $A_{ba}$ are
\begin{equation}
 Y_j=\mu_j+w_j,\quad w_j=g_jQ_j\xi\quad\text{and}\quad
 A_{ba}=(g_b/g_a)Q_bQ_a^\top.\label{eq:structure}
\end{equation}
The disturbance covariance is $D_j=\Cov(w_j)=g_j^2Q_j\Lambda Q_j^\top$,
and $A_{ba}$ maps $w_a$ to $w_b$. We use $R(\theta)$ for counterclockwise planar rotation
through angle $\theta$ in radians. The simulator's $\mu_j$ is its noiseless source-state
component, not a conditional expectation with observed history fixed.
Expectations hold fitted models and the action pair fixed and average over
histories, disturbances, and observation nuisance. Thus
the prediction error relative to the noiseless endpoint,
$e_j=\mu_j-\widehat\mu_j$, can be random. The counterfactual residual to be
predicted is $t_b=Y_b-\widehat\mu_b=e_b+A_{ba}w_a$; the observed factual
residual is $r_a=e_a+w_a+\nu_a$.

\paragraph{Population justification for ART's residual map.}
The following least-squares identity gives ART's population residual map
under shared prediction error. 
\begin{proposition}[Linear prediction and excess risk]\label{prop:linear}
For square-integrable residuals $r_a,t_b$, let $M=\E[r_ar_a^\top]\succ0$ be
the second-moment matrix of the factual residual and $H=\E[t_br_a^\top]$
the cross-moment matrix of the counterfactual and factual residuals, in that
order. These moments use the residuals without mean subtraction.
For linear predictors $Kr_a$ of $t_b$ with no intercept, define
$\mathcal R(K)=\E\norm{t_b-Kr_a}^2$; the unique minimizer is
\begin{equation}
 K_{\rm lin}=\operatorname*{arg\,min}_{K\in\R^{2\times2}}\mathcal R(K)
 =HM^{-1}.
 \label{eq:linear-optimum}
\end{equation}
For every $K\in\R^{2\times2}$,
\begin{equation}
 \mathcal R(K)-\mathcal R(K_{\rm lin})=
 \tr\{(K-K_{\rm lin})M(K-K_{\rm lin})^\top\}.\label{eq:excess}
\end{equation}
If $e_a=e_b=e$ and $e,w_a,\nu_a$ are centered and mutually uncorrelated,
with covariance matrices $B=\Cov(e)$, $D_a=\Cov(w_a)$, and
$N=\Cov(\nu_a)$, then this optimal rule, denoted
$K^*_{ba}$ under these additional assumptions, is
\begin{equation}
 K^*_{ba}=(B+A_{ba}D_a)(B+D_a+N)^{-1}.\label{eq:calibrated}
\end{equation}
\end{proposition}
The full proof is given in
Supplementary Section~\ref{app:proof-linear}.
Proposition~\ref{prop:linear} identifies the best linear correction of the
observed factual residual. Its excess-risk identity measures the cost of
using a different correction matrix, weighted by the factual residual
second moments. Under the shared-error assumptions, \eqref{eq:calibrated}
combines an estimate of shared prediction error with a transported
disturbance estimate, accounting for readout uncertainty. This population
rule motivates ART's fitted correction.

\section{Adaptive Residual Transport}\label{sec:art-main}
ART learns how the factual residual should change under a new action.
The residual $r_a=e_a+w_a+\nu_a$ mixes prediction error, disturbance, and
readout error, whereas the shared-error model requires the correction
$t_b=e_a+A_{ba}w_a$. If an action doubles disturbance magnitude, only the
disturbance component should double. Thus $A_{ba}$ transports physical
disturbance, while $K_{ba}$ predicts the entire counterfactual residual.
Figure~\ref{fig:cwm-art-comparison} illustrates this distinction.
Algorithm~\ref{alg:ART} in Supplementary Section~\ref{sec:method} gives the complete
fitting and prediction procedure.

\begin{figure}[!t]
\centering
\includegraphics[width=\linewidth]{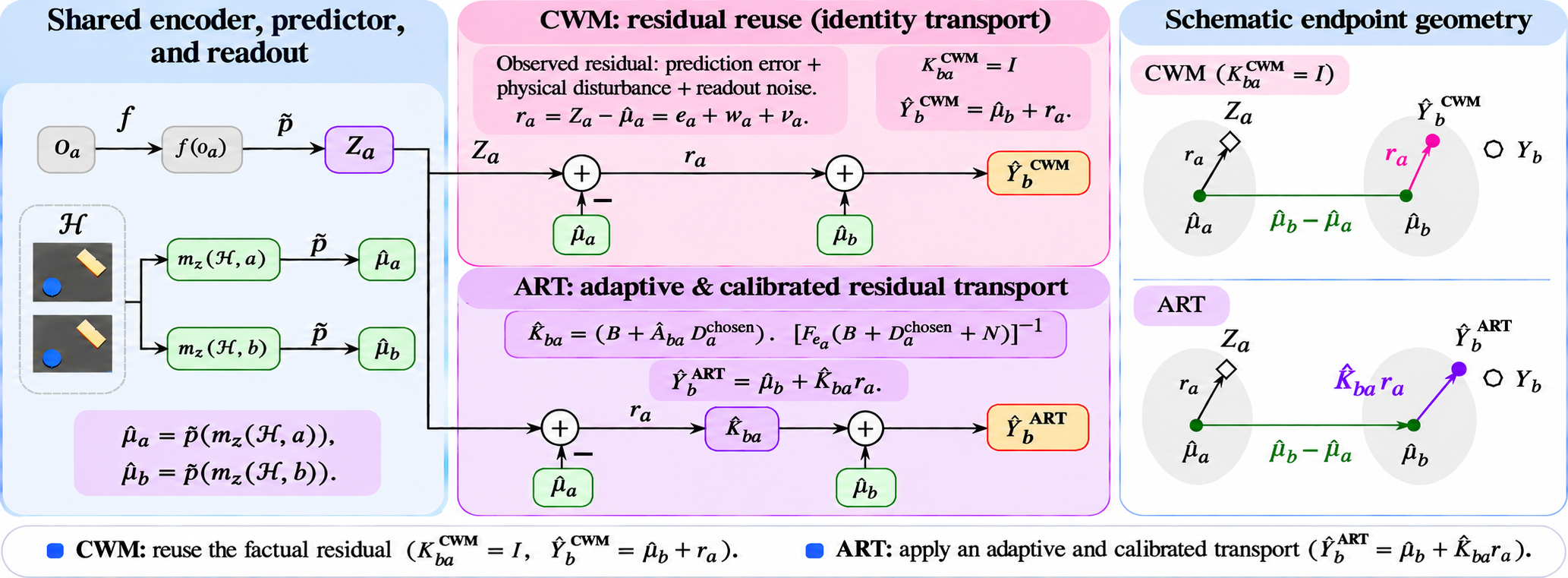}
\vspace{-0.4cm}
\caption{CWM and ART at the common decoded-endpoint interface.
Both methods share the encoder, predictor, and calibrated readout.
The factual residual $r_a=Z_a-\widehat\mu_a$ combines prediction error,
physical disturbance, and readout error. CWM adds $r_a$ to the target-action
prediction $\widehat\mu_b$; ART adds $\widehat K_{ba}r_a$, with
$\widehat K_{ba}$ given by Eq.~\eqref{eq:icwm-map}.
The right-hand panel illustrates the endpoint geometry schematically.}
\label{fig:cwm-art-comparison}
\end{figure}

\subsection{Factual fitting and counterfactual prediction}
The supported controls form a grid $q_1<\cdots<q_G$; stratum $j$ pools
force and history, and subscripts $a,b$ denote evaluation at $q_a,q_b$.
With the visual predictor and readout fixed, ART estimates covariance
proxies $B,N$ for shared prediction error and readout error, respectively,
and subtracts them from factual residual covariances. These fitted proxies
play the roles of the population matrices in Proposition~\ref{prop:linear}.
The corrected covariances supply trace and axis estimates. Smoothing their
log trace and orientation gives sixteen candidates spanning constant,
gain, rotation, and combined geometry. Constant and gain-only candidates
retain a full, potentially anisotropic shape. On disjoint factual validation
events, ART chooses the simplest candidate whose mean score difference
from the best candidate is at most the estimated standard error of that
paired difference. Supplementary Sections~\ref{app:method-calibration}--\ref{app:method-selection}
gives the proxy construction, polynomial fits, and selection rules.

A bootstrap diagnostic flags neighboring grid intervals where axis
uncertainty and the allowed rotation make orientation continuation ambiguous.
If the selected model contains rotation and the query path crosses a flagged
interval, ART uses the candidate with the same gain degree and zero rotation
degree (Supplementary Section~\ref{sec:guard}). Let
$D_a^{\rm chosen}$ be the chosen candidate's disturbance covariance at the
source action, and let $\widehat g_j>0,\widehat Q_j\in\SO(2)$ be its fitted
gain and frame. Absent gain or rotation gives $\widehat g_j=1$ or
$\widehat Q_j=I$, respectively. For the positive source-action numerical
floor $\epsilon_a$, let $\mathcal F_{\epsilon_a}$ symmetrize a matrix and
raise its eigenvalues to at least $\epsilon_a$. The physical map and
regularized factual residual covariance are
\[
 \widehat A_{ba}=(\widehat g_b/\widehat g_a)\widehat Q_b\widehat Q_a^\top
 \qquad\text{and}\qquad
 S_a^{\rm chosen}=\mathcal F_{\epsilon_a}(B+D_a^{\rm chosen}+N).
\]
Substituting these estimates into \eqref{eq:calibrated} gives
\begin{equation}
 \widehat K_{ba}=(B+\widehat A_{ba}D_a^{\rm chosen})
 (S_a^{\rm chosen})^{-1}.
 \label{eq:icwm-map}
\end{equation}
Its two contributions are
\[
 \widehat K_{ba}r_a=
 \underbrace{B(S_a^{\rm chosen})^{-1}r_a}_{\text{estimated shared prediction error}}
 +\underbrace{\widehat A_{ba}D_a^{\rm chosen}(S_a^{\rm chosen})^{-1}r_a}
 _{\text{transported disturbance estimate}}.
\]
Readout uncertainty enters $S_a^{\rm chosen}$ to weight the observed residual.
The prediction is $\widehat Y_b=\widehat\mu_b+\widehat K_{ba}r_a$.

\subsection{Covariance and frame identification}\label{sec:identification}
ART selects its disturbance model by fitting factual residual covariances,
then uses the corrected disturbance covariances to estimate transport
between actions. We first justify the covariance score at the population
level and explain how training-based centering affects its target. We then
examine when covariance scale and orientation identify relative gain and
rotation under the structural model in Section~\ref{sec:population}.

\begin{proposition}[Covariance score]\label{prop:score}
Let $x\in\R^2$ satisfy $\E x=0$ and $\E\norm{x}^2<\infty$, with
$C=\Cov(x)\succ0$, and define
$\mathcal L(S)=\tfrac12\E[\log\det S+x^\top S^{-1}x]$ for $S\succ0$;
then
\begin{equation}
 \mathcal L(S)\ge\mathcal L(C)\quad(S\succ0)
 \qquad\text{and}\qquad
 \mathcal L(S)=\mathcal L(C)\ \Longleftrightarrow\ S=C.
 \label{eq:covariance-score-optimum}
\end{equation}
\end{proposition}
The score therefore targets the true covariance of centered residuals,
using only second moments and requiring no Gaussian distribution. This
justifies its use to compare factual covariance models. The proof of
Proposition~\ref{prop:score} is given in Supplementary Section~\ref{app:proof-score}.
To apply the result to ART's validation score, fix all fitted training
information and one action stratum. Let $r_{\rm val}$ have conditional
mean $m_r$ and covariance $C_r\succ0$, and let $\bar r_{\rm train}$ be the
fixed training-residual mean. Define the mean mismatch
$\delta_m=m_r-\bar r_{\rm train}$ and the training-centered validation
residual $x=r_{\rm val}-\bar r_{\rm train}$. The unrestricted conditional
score minimizer, denoted $S_{\rm opt}$, is
\begin{equation}
 S_{\rm opt}=C_r+\delta_m\delta_m^\top.
 \label{eq:validation-score-target}
\end{equation}
Thus a mismatch between the training and validation means contributes an
additional positive-semidefinite term to the score's target. ART compares
its restricted covariance candidates against this target after training-mean
subtraction.

\paragraph{When adaptation can help.}
Under the shared-error assumptions of Proposition~\ref{prop:linear},
additive geometry $A_{ba}=I$ gives
$K^*_{ba}=(B+D_a)(B+D_a+N)^{-1}$ and
\begin{equation}
 \mathcal R(I)-\mathcal R(K^*_{ba})
 =\tr\{N(B+D_a+N)^{-1}N\}\ge0.
 \label{eq:additive-risk-reduction}
\end{equation}
This population gain comes from accounting for readout noise even when
physical geometry is unchanged. It vanishes when $N=0$, in which case
identity reuse is optimal among the stated linear predictors.

For positive gains $g_j>0$ and a common positive-definite shape matrix
$D_0$, the disturbance covariances identify the relative scale through
\begin{equation}
 D_j=g_j^2D_0\qquad\text{and}\qquad
 \frac{g_b}{g_a}=\sqrt{\frac{\tr D_b}{\tr D_a}}.
 \label{eq:gain-identification}
\end{equation}
The trace measures total disturbance variance, so its ratio determines
how much the disturbance amplitude changes between actions. This recovery
uses correct separation of prediction and readout uncertainty and the
common-shape assumption (Supplementary Section~\ref{app:structural-derivations}).

Distinct normalized eigenvalues identify axes, not oriented vectors.
For the gain/rotation model
$D_j=g_j^2Q_j\Lambda Q_j^\top$, with positive gains and a shared
positive-definite $\Lambda$ having distinct eigenvalues, exact corrected covariances
and a resolved axial lift identify relative signed frames up to a common
convention that cancels in $Q_bQ_a^\top$. Let $L$ bound the true angular
change per unit $q$, let $\eta_j$ bound the axis-estimation error, and
write $\Delta q_j=q_{j+1}-q_j$. The condition
\[
 L\Delta q_j+\eta_j+\eta_{j+1}<\pi/2
\]
makes each nearest-neighbor lift unique, with relative angle error at most
$\eta_a+\eta_b$ (Lemma~\ref{lem:axial}, Supplementary Section~\ref{app:proof-axial}).
In practical terms, the action grid must resolve orientation changes
relative to the uncertainty in each estimated axis. The spherical case
below shows why informative orientation is needed.

\begin{proposition}[Spherical hidden rotation]\label{prop:spherical}
There exist two models $k\in\{0,1\}$ with nondegenerate spherical
disturbances independent of observed history, assigned factual action, and
rendering nuisance, whose full factual observation laws $P_{\rm fact}^{(k)}$,
joint distributions $P_{ab}^{(k)}$ of same-event endpoints $(Y_a,Y_b)$, and
physical disturbance maps $A_{ba}^{(k)}$ satisfy
\[
 P_{\rm fact}^{(0)}=P_{\rm fact}^{(1)},\qquad
 A_{ba}^{(0)}\ne A_{ba}^{(1)}\quad\text{and}\quad
 P_{ab}^{(0)}\ne P_{ab}^{(1)}.
\]
\end{proposition}
Two mechanisms can therefore agree on every factual observation
distribution while assigning different joint outcomes to the same event
under alternative actions. In these examples, even exact knowledge of the
factual distribution leaves the hidden rotation and counterfactual coupling
ambiguous. The proof of Proposition~\ref{prop:spherical} is given in
Supplementary Section~\ref{app:proof-spherical}. The same invariance holds for the
spherical uniform disk in our control under the same independence assumptions. 

\section{Experiments}\label{sec:experiment}\label{sec:results}
We compare ART and matched after-readout CWM in two visual studies and a
nonvisual state-space study. The mechanism study has thirty independent
datasets across four disturbance mechanisms; the appearance study has four settings
in ten paired seed blocks, giving forty fitted visual pipelines. Ablations
and calibration diagnostics reuse the mechanism-study datasets. The
state-space study has eighty settings with five seeds each.

\paragraph{Shared evaluation.}
Within each visual dataset, ART and CWM share a frozen DINOv2-small encoder,
fitted feature predictor, supervised endpoint readout, and test queries.
All fitting and selection use factual data. Each of 2,048 test events has
sixteen alternative actions sharing its latent disturbance. Primary queries
change $q$ while keeping force $u$ fixed; secondary queries change force or
both controls. For dataset, event, and alternative indices $s,i,k$, let
$b_{sik}$ be the target action and $Y_{sik},\widehat Y_{sik}$ the true and
predicted endpoints. Pooled physical normalized mean squared error (NMSE)
is $\sum_{s,i,k}\norm{\widehat Y_{sik}-Y_{sik}}^2/
\sum_{s,i,k}\tr\Cov(w_{b_{sik}})$, where $w_{b_{sik}}$ is the
physical disturbance contribution to the endpoint under target action
$b_{sik}$ (Eq.~\eqref{eq:structure}); its covariance is taken over latent
disturbances with that action fixed.
Primary comparison intervals use a paired dataset/event hierarchical
bootstrap and the prespecified twelve-comparison Bonferroni adjustment
within each mechanism, metric, and intervention family. Supplementary Section~\ref{app:configuration}
gives the simulator, splits, training, and inference protocol.

\paragraph{Disturbance mechanisms.}
Under persistent appearance, ten rotation, ten additive, five gain, and
five spherical hidden-rotation datasets isolate changes in disturbance
orientation, amplitude, or both held fixed. The spherical control rotates
an isotropic disturbance. Table~\ref{tab:current-primary} reports all primary
errors. ART reduces error by 56.9\% under anisotropic rotation and 34.2\%
under positive gain, with all ten and all five fits favoring ART,
respectively. CWM-minus-ART differences are $0.45099$ and $0.040708$, with
adjusted intervals $[0.42377,0.48089]$ and $[0.037648,0.043485]$.
Additive error is 0.47\% higher, with interval
$[-0.001180,0.00042318]$ spanning zero. Spherical NMSE is $0.76276$ versus
CWM's $0.79002$. All eight secondary mechanism/intervention contrasts have
positive adjusted intervals within their separate families
(Supplementary Section~\ref{app:results}); Figure~\ref{fig:paired-effects} shows dataset variation.

\begin{table}[!htb]
\centering\normalsize\setlength{\tabcolsep}{3pt}
\begin{tabular}{@{}lrr@{\hspace{14pt}}lrr@{}}\toprule
\multicolumn{3}{c}{\emph{Mechanism study}} &
\multicolumn{3}{c}{\emph{Appearance study}}\\
\cmidrule(r){1-3}\cmidrule(l){4-6}
Mechanism (datasets) & CWM & ART & Setting / appearance & CWM & ART\\\midrule
Anisotropic rotation (10) & 0.79287 & 0.34188 & Rotation / persistent & 0.79567 & 0.31830\\
Additive disturbance (10) & 0.060585 & 0.060872 & Gain + rotation / persistent & 0.81639 & 0.40135\\
Positive gain (5) & 0.11920 & 0.07849 & Rotation / changing & 0.79527 & 0.78838\\
Spherical hidden rotation (5) & 0.79002 & 0.76276 & Gain + rotation / changing & 0.81593 & 0.80414\\\bottomrule
\end{tabular}
\vspace{-0.1cm}
\caption{Primary $q$-only physical NMSE (lower is better). Left: independent dataset counts are in parentheses. Right: ten paired seed blocks per setting. ART and CWM share fitted visual models and queries within each setting.}
\label{tab:current-primary}\label{tab:followup-primary}
\end{table}

\begin{figure}[!b]
\centering\includegraphics[width=0.9\linewidth]{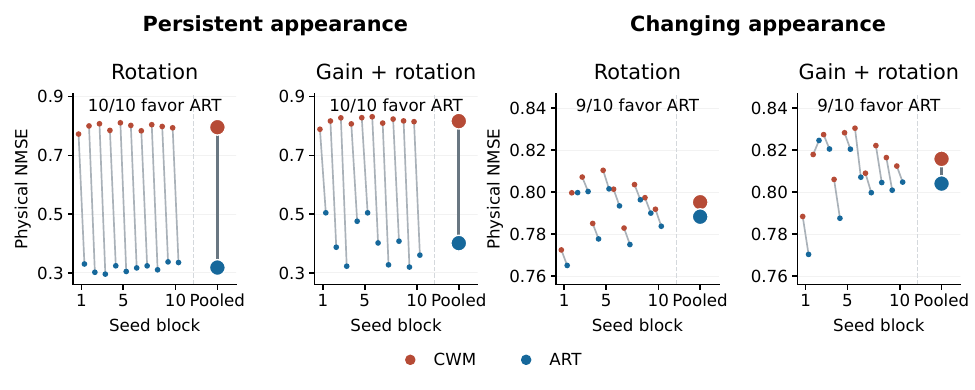}
\vspace{-0.6cm}
\caption{Appearance sensitivity: small dots show primary NMSE for all ten seed
blocks in each setting; connected ART/CWM dots are offset horizontally within
each block to separate near ties.
Large dots show pooled NMSE. Vertical scales
differ between appearance conditions. Each setting trains its own visual
models.}
\label{fig:art-appearance}
\end{figure}

\paragraph{Appearance sensitivity.}
The appearance study crosses rotation or gain/rotation with persistent or
independently changing appearance across frames. Physical events and targets
are paired across appearance conditions; each setting trains its own models.
ART reduces CWM error by 60.0\% and 50.8\% under persistent appearance, with
all ten blocks favoring ART. Changing appearance reduces
these gains to 0.87\% and 1.44\% (Figure~\ref{fig:art-appearance}), with nine
blocks favoring ART in each setting. All four adjusted intervals are positive
in both bootstrap streams. Supplementary Section~\ref{app:followup-visual} reports paired
appearance contrasts and secondary interventions.

\begin{figure}[!t]\centering
	\includegraphics[width=0.9\linewidth]{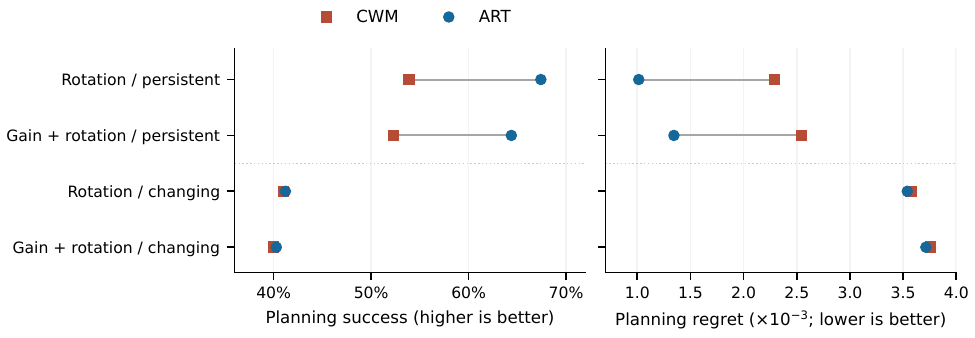}
	\vspace{-0.1cm}
	\caption{ART and CWM planning in the appearance study. Each point
		pools 20,480 planning events across ten seed blocks within one setting.
		Success is the fraction of goals reached within radius 0.05; regret is excess
		squared goal distance relative to the realized candidate-set oracle.
		Segments connect the two methods evaluated on identical candidate sets.
		Points are descriptive estimates aggregated over fitted seed blocks.}
	\label{fig:planning-followup}\end{figure}

\paragraph{Planning performance.}
To assess whether prediction improvements support better action selection,
ART and CWM choose among the same sixteen joint-action candidates for each
sampled goal. Success means reaching within $0.05$ of the goal. Across
20,480 planning events in ten paired seed blocks per setting, ART improves
success by 13.5 percentage points for rotation and 12.1 for gain/rotation
under persistent appearance (Figure~\ref{fig:planning-followup}). Under
changing appearance, the gains shrink to 0.21 and 0.30 points. Regret---the
excess squared goal distance relative to the realized candidate-set
oracle---shows the same pattern. These are descriptive outcomes on fixed
candidate sets (Table~\ref{tab:planning-followup}).

\begin{figure}[t!]\centering
\includegraphics[width=\linewidth]{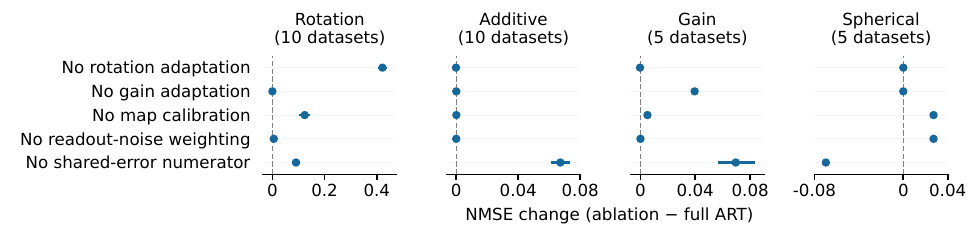}
\vspace{-0.4cm}
\caption{Primary $q$-only ablations. Positive changes favor full ART.
Bars: unadjusted pointwise 95\% paired dataset-bootstrap intervals
(5,000 resamples). Scales differ; test sets are reused.}
\label{fig:components-compact}
\end{figure}

\Needspace{26\baselineskip}
\begin{wrapfigure}{r}{0.37\textwidth}
\vspace{-\intextsep}
\centering
\includegraphics[width=\linewidth]{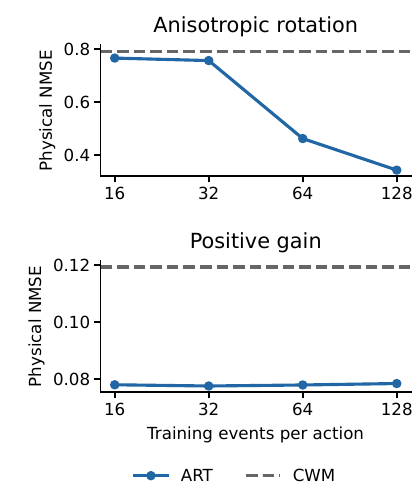}
\setlength{\abovecaptionskip}{3pt}
\vspace{-0.4cm}
\caption{Covariance-training budget ablation on the mechanism-study datasets, with neural models and validation data fixed. Each point pools one mechanism's datasets; dashed lines show CWM.}
\vspace{-0.7cm}
\label{fig:ablation-budget-v8}
\end{wrapfigure}
\paragraph{Components and factual data.}
Figure~\ref{fig:components-compact} shows five core ablations across four
mechanisms, with neural models and queries fixed. Removing rotation or gain
adaptation largely removes ART's corresponding advantage. Map calibration
helps most under rotation; removing the shared-error numerator benefits the
spherical control but harms the other mechanisms. These exploratory
comparisons reuse test sets (full ablations in Supplementary
Section~\ref{app:comparators}, Figure~\ref{fig:component-effects-v8}).

Data-budget ablations
refit the full transport procedure while fixing neural training.
 Reducing covariance-training events per action from
128 to 64, 32, and 16 raises rotation NMSE from $0.34188$ to $0.46149$,
$0.75720$, and $0.76665$ (Figure~\ref{fig:ablation-budget-v8}). Reducing validation to eight events per action raises
rotation NMSE to $0.38651$. All seventeen
component/data conditions and three query types are reported in
Tables~\ref{tab:ablation-primary}--\ref{tab:ablation-u-only}
(Supplementary Section~\ref{app:comparators}).
The reported ART comparisons retain the reference calibration;
Supplementary Section~\ref{app:followup-calibration} reports exploratory sensitivity
analyses of the prediction/readout covariance proxies.

\begin{figure}[t!]
\centering\includegraphics[width=0.9\linewidth,trim=0 0.12in 0 0.4in,clip]{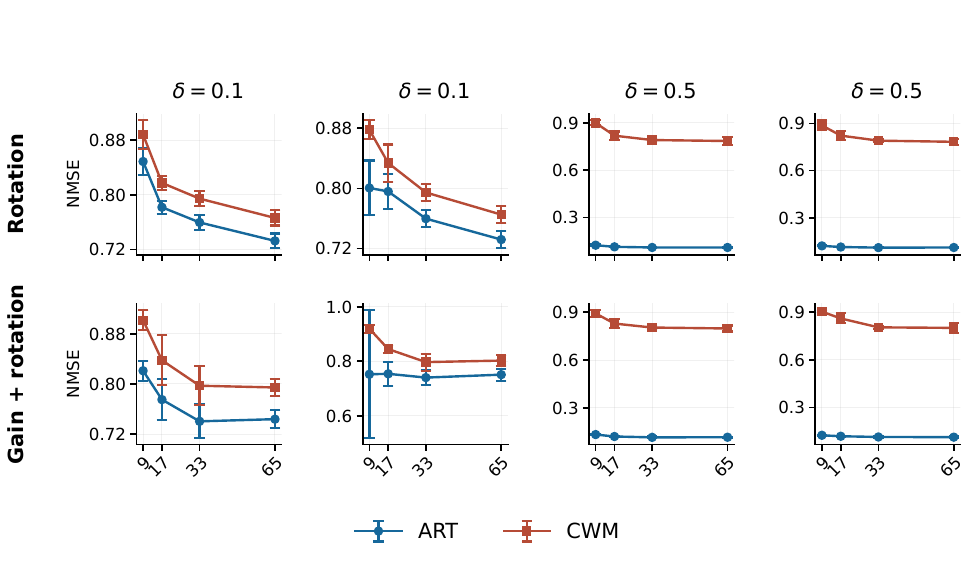}
\vspace{-0.1cm}
\caption{Nonvisual grid-resolution study. Rows show rotation and gain/rotation;
columns 1--2 use $\delta=0.1$ and columns 3--4 use $\delta=0.5$.
Within each pair, the left column uses 128 training events per action and
the right uses approximately 4,224 total. Points are mean NMSEs and error bars
are sample standard deviations across five seeds. Vertical scales differ.
All four grid sizes are shown; the two budget designs share the 33-action
fit, giving 28 distinct settings. Validation totals are controlled separately.
Both methods use the same residual samples, with known error covariances
supplied to ART.}
\label{fig:art-grid-resolution}
\end{figure}

\paragraph{Nonvisual identification and fallback.}
The 400 state-space fits directly sample shared-error residuals with known
$B=0.1I$ and $N=0.05I$, varying anisotropy, data, grid resolution, and angular
winding. With latent disturbance covariance $\Cov(\xi)=\diag(1.5,0.5)$, 33 actions,
and 128 training events per action under $\theta(q)=0.8q+0.3\sin(\pi q)$,
ART's mean NMSE
is $0.10959$ versus CWM's $0.79002$; the spherical control gives $0.76415$
versus $0.79891$. Figure~\ref{fig:art-grid-resolution} varies grid resolution
under two training budgets, with latent anisotropy specified by
$\Cov(\xi)=\diag(1+\delta,1-\delta)$. ART has lower mean NMSE in all 28
distinct settings plotted. At $\delta=0.5$, reductions relative to CWM range
from 85.1\% to 86.4\%; at $\delta=0.1$, they range from 4.3\% to 18.2\%.
These descriptive results support an advantage across the tested grids and
budgets, with larger gains when covariance orientation is more informative.
Fallback raises mean NMSE in twenty
of the eighty settings, lowers it in one, and leaves 59 unchanged.
In the visual appearance study it helps changing appearance
but hurts persistent gain/rotation.
Figure~\ref{fig:art-fallback} and Supplementary Section~\ref{app:followup-stress} detail
these ablations and the sample-size, grid, and winding tests.

\section{Conclusion}
ART learns action-dependent disturbance geometry
from factual residual covariances and combines it with calibrated residual
prediction. The population analysis characterizes the optimal linear
correction under explicit shared-error assumptions, while the identification
results distinguish covariance fitting from recovery of the same-event
coupling.
In controlled visual experiments, ART improves over matched after-readout
CWM under anisotropic rotation and positive gain. With persistent appearance,
the appearance study yields NMSE reductions of 60.0\% for rotation and 50.8\%
for gain/rotation. In descriptive planning comparisons over shared candidate
sets, success improves by 13.5 and 12.1 percentage points, respectively.
Component ablations support the roles of fitted geometry
and residual calibration, while the data-budget and grid-resolution studies
show how limited factual data and weak anisotropy constrain the gains.
These findings concern controlled planar mechanisms and supervised endpoint
readouts. Gains shrink substantially when appearance changes, and the
empirical fallback can increase error. Spherical disturbances can leave the
counterfactual coupling unidentified even with exact knowledge of factual
distributions.

\clearpage
% Bibliography from references.bib
\begingroup
\hypersetup{allcolors=black}
\color{black}
\bibliographystyle{plainnat}
\bibliography{references}
\endgroup

\clearpage
\begingroup
\hypersetup{allcolors=black}
\color{black}
\tableofcontents
\endgroup
\clearpage
\appendix
% Prefer page-top figures in the supplement; top-align dedicated float pages too.
\makeatletter
\setlength{\@fptop}{0pt}
\makeatother
\section*{Supplementary material}
The supplementary material extends the related-work discussion and provides
the methods, proofs, and full experimental results supporting the main text.
Section~\ref{app:literature} reviews related work and positions ART.
Section~\ref{sec:method} details ART fitting and prediction, and
Section~\ref{app:theory} gives the mathematical derivations.
Section~\ref{app:configuration} specifies the visual simulator, data splits,
training, evaluation, and planning protocols. Sections~\ref{app:comparators}
and~\ref{app:results} expand the component/data ablations and mechanism-study
results. Section~\ref{sec:followup} expands the appearance and nonvisual
state-space studies, including the planning and grid-resolution results
shown in the main text, and reports calibration sensitivity.
The two visual studies use distinct datasets; estimates are pooled within each
mechanism or appearance setting, not across studies.
\section{Extended literature review and positioning}
\label{app:literature}

This section expands the connections summarized in
Section~\ref{sec:introduction} and positions ART within the literature on
feature-predictive world models, same-event counterfactual inference, and
disturbance correction. ART studies how the residual observed under one
action should be transformed when predicting the outcome under an
alternative action for the same event.

\subsection{World models and predictive targets}

Learned world models provide internal dynamics for anticipating action
outcomes and learning behavior from predicted experience.
\citet{worldmodels} combine compressed visual representations with
recurrent dynamics to support policy learning. PlaNet learns latent
dynamics from pixels and plans over action sequences \citep{planet},
while Dreamer learns behavior by propagating value gradients through
imagined latent trajectories \citep{dreamer}. These approaches demonstrate
the usefulness of prediction in compact state spaces, including settings
in which observation reconstruction contributes to representation
learning. MuZero trains its learned model to predict reward, policy, and
value for planning \citep{muzero}. Together, these methods illustrate how
the predictive target---observations, latent states, or decision-relevant
quantities---shapes the information a model is encouraged to preserve.

ART addresses a same-event counterfactual query: given the realized
outcome of an action, predict the endpoint under an alternative action
while holding the event's exogenous circumstances fixed. Answering this
query requires a coupling that associates factual and alternative
outcomes through those shared circumstances. Accurate forecasting or
planning alone does not establish that association.

\subsection{Predictive representations: benefits and limitations}

The architecture proposed by \citet{lecun2022} motivates prediction in
abstract representations as an alternative to modeling all details of
sensory observations. I-JEPA predicts representations of target image
regions from a context region \citep{ijepa}.
LeJEPA combines a JEPA predictive loss with sketched isotropic Gaussian
regularization to prevent representation collapse without stop-gradient
operations or teacher--student networks \citep{lejepa}.
V-JEPA learns video
representations by predicting missing spatiotemporal features
\citep{vjepa}. V-JEPA~2 extends this approach through large-scale video
learning, with its action-conditioned variant, V-JEPA~2-AC, supporting
robotic planning \citep{vjepa2}. AdaJEPA uses observed transitions for
self-supervised test-time updates to a latent world model before
replanning within closed-loop model predictive control
\citep{adajepa}.

The benefit most relevant to ART is the separation of predictive content
from observation synthesis. If a representation preserves the physical
information required by the task while discarding nuisance appearance,
predicting that representation avoids the additional requirement to
synthesize the discarded details. A frozen encoder can also decouple
dynamics fitting from representation learning. DINO-WM illustrates this
approach by predicting future DINOv2 patch features conditioned on
actions and planning toward visual goals without requiring image
reconstruction for its planning objective \citep{dinowm}.

The effectiveness of feature prediction nevertheless depends on the
downstream predictor, the geometry of the latent space, and the
information retained by the representation. ViBR-WM combines visual
features with Bayesian regression and reports lower mean overall
physical-target forecasting error than Temporal Straightening (TS)
\citep{temporalstraightening} on each of its four evaluated tasks
\citep{vibrwm}. Control-Geometry Straightening (CGS) aligns similarities
between actions with similarities between latent displacements and
reports improvements in sampling-based planning over LeWorldModel
(LeWM) \citep{lewm} and its TS-regularized variant, with gains that depend on the
environment and planner \citep{cgs}. \citet{contentgeometry} identify a
content--geometry tradeoff: sliced variance regularization
(SVReg), which penalizes insufficient variance along random latent projections,
can improve latent geometry while discarding slowly changing task-relevant
factors. Their Slow SVReg variant combines a slowness penalty
with a gated residual predictor to encourage retention of these factors
and improves planning in the evaluated settings.

\subsection{Encoder pretraining and downstream prediction}

An encoder's pretraining objective is distinct from the prediction
objective of a downstream world model. DINOv2 learns reusable visual
features through self-supervised training \citep{dinov2}, whereas MAE
learns by reconstructing masked image patches \citep{mae}. Both can
supply features for a downstream dynamics model that predicts
embeddings. CWM evaluates feature-predictive world models using both
DINOv2 and MAE encoders \citep{cwm}.

Our visual model uses a frozen DINOv2 encoder, a factual feature
predictor, and a supervised physical readout. We describe this as a
JEPA-style prediction interface because prediction takes place in
feature space, while the encoder is pretrained independently of the
dynamics model. The compared visual residual rules use this common
representation interface. Our factual-only fitting protocol excludes
paired counterfactual supervision; it includes the physical labels
used to fit the supervised readout.

\subsection{Same-event counterfactuals and residual reuse}

Structural causal models distinguish observation, intervention, and
counterfactual prediction under shared exogenous circumstances
\citep{pearl,peters,bongers}. Deep structural causal models combine
flexible mechanisms with exogenous-noise inference to answer
counterfactual queries within an assumed causal structure
\citep{deepscm}. Counterfactually-guided policy search uses logged
experience to construct alternative trajectories for policy learning
\citep{cfgps}. CoPhy studies physical interventions from visual
observations and provides paired original and intervened simulated
sequences with shared confounders \citep{cophy}. Transport-based
counterfactual models, bijective causal models, and counterfactual
cocycles impose further structural restrictions to specify couplings
between outcomes \citep{delara,bijective,cocycles}.

CWM is the closest prior work on same-event residual reuse
\citep{cwm}. It establishes that factual transition laws alone leave
the counterfactual coupling undetermined, derives exact residual reuse
in additive worlds, and proves short-time bounds under separate action
and disturbance channels. It also analyzes failures of direct reuse,
including action-dependent gain. ART studies a fitted transformation
of the factual residual within a specified family of rules. Its
relationship to CWM therefore concerns how the residual is used under
a change of action and the assumptions that justify that use.

\subsection{Connections to control and ART's contribution}

The use of observed discrepancies to compensate for unmodeled effects
has a long history in control. Offset-free model predictive control
augments its models with disturbance descriptions to address persistent
mismatch \citep{muske,pannocchia}. This provides a useful connection to
residual correction. However, successful disturbance compensation in
feedback control does not by itself determine how the same exogenous
disturbance affects an outcome under a different action.

ART's linear residual prediction is related to classical linear
estimation \citep{kalman}. Its covariance-based scoring connects to
probabilistic forecast evaluation \citep{dawid,gneiting}, while its
preference for simpler candidates draws on statistical model-selection
principles \citep{esl}.

ART combines these ingredients in a residual rule that treats positive
scale and covariance shape separately and selects among a fixed family
using held-out factual data. Its analysis accounts separately for
transported disturbance, prediction error shared across actions, and
readout noise. Factual validation selects within the specified family;
the counterfactual interpretation and population guarantees remain
conditional on the stated structural and shared-error assumptions.

The matched rotation and positive-gain studies evaluate the benefits
of these residual transformations within the mechanisms considered.
The representation determines which task-relevant information is
available for prediction, while ART specifies how the observed
residual is used when predicting an outcome under a different action.

\clearpage
% BEGIN INLINED: method.tex
\section{Adaptive Residual Transport}\label{sec:method}
This section expands Section~\ref{sec:art-main} and specifies the reference
visual-study fit. Reduced-data ablations vary the residual sample counts,
and the nonvisual study supplies known error covariances.
The estimator receives a supported action grid $q_1<\cdots<q_G$, factual
residuals from disjoint training and validation events at each grid point, and common
positive-semidefinite prediction-error and readout-error covariance proxies
$B_0,N_0$, respectively. Fitting does not use the simulator's mechanism
label, the realized latent disturbance $\xi$, the true disturbance
rotations $Q_j$, or counterfactual endpoints and prediction errors.

Algorithm~\ref{alg:ART} summarizes fitting on factual data and prediction
for each new query. The following subsections specify each step.

\begin{algorithm}[!ht]
\caption{ART: fit once on factual data, then predict for each query.}
	\label{alg:ART}
	\centering
	\begin{minipage}{0.96\linewidth}\small
		\textbf{Fitting inputs:} Fixed visual predictor and readout; factual
		predictor-training, calibration, covariance-training, and validation subsets;
		control grid; declared angular bound $L$.
		\begin{enumerate}[leftmargin=1.5em,itemsep=2pt,topsep=4pt]
			\item Estimate $B_0,N_0$ and the factual residual covariances $C_j$.
			Choose $\gamma$ and form $B,N,\widehat D_j$.
			\item Fit the sixteen constant, gain, rotation, and combined covariance
			candidates to $\widehat D_j$.
			\item Select a candidate by the factual validation score and paired
			one-standard-error rule. Compute the bootstrap frame diagnostic and
			freeze all fitted quantities.
		\end{enumerate}
		\textbf{Query inputs:} Actions $a,b$, decoded factual endpoint $Z_a$,
		and decoded predictions $\widehat\mu_a,\widehat\mu_b$.
		\begin{enumerate}[leftmargin=1.5em,itemsep=2pt,topsep=4pt,start=4]
			\item Compute $r_a=Z_a-\widehat\mu_a$.
			\item Use the selected candidate; if it contains rotation and the query
			crosses a flagged edge, choose its same-gain, zero-rotation alternative.
			\item Form $D_a^{\rm chosen},\widehat A_{ba},S_a^{\rm chosen}$ from that
			candidate and compute $\widehat K_{ba}$ by Eq.~\eqref{eq:icwm-map}.
			\item Return $\widehat Y_b=\widehat\mu_b+\widehat K_{ba}r_a$.
		\end{enumerate}
	\end{minipage}
\end{algorithm}

\paragraph{Rotation convention.}
For an angle $\theta$ in radians, the rotation and rotation group used
throughout the paper are
\begin{equation}
 R(\theta)=\begin{pmatrix}\cos\theta&-\sin\theta\\
 \sin\theta&\cos\theta\end{pmatrix}\qquad\text{and}\qquad
 \SO(2)=\{Q\in\R^{2\times2}:Q^\top Q=I,\ \det Q=1\}.
 \label{eq:rotation-definition}
\end{equation}
Thus $R(\theta)$ rotates column vectors counterclockwise and
$R(\theta)R(\psi)^\top=R(\theta-\psi)$ for any two angles $\theta,\psi$.

\subsection{Calibration and a common covariance correction}\label{app:method-calibration}
The dedicated factual endpoint calibration subset contains
$n_{\rm cal}=500$ image/endpoint pairs, denoted
$(o_i,Y_i)$, $i=1,\ldots,500$. Their uncorrected readout errors $d_i$,
estimated readout bias $\widehat\beta$, and sample readout-error covariance
matrix $N_0$ are
\begin{equation}
 d_i=\rho(f(o_i))-Y_i,\quad
 \widehat\beta=\frac1{500}\sum_{i=1}^{500}d_i\quad\text{and}\quad
 N_0=\frac1{499}\sum_{i=1}^{500}
 \bigl(d_i-\widehat\beta\bigr)\bigl(d_i-\widehat\beta\bigr)^\top.
 \label{eq:noise-calibration}
\end{equation}
This Bessel-corrected covariance is used without shrinkage or a positive
eigenvalue floor. The calibration proxies $N_0$ and $B_0$ are symmetrized,
and roundoff-level negative eigenvalues are set to zero.
Write $\widetilde\rho(z)=\rho(z)-\widehat\beta$ for the bias-corrected
readout. The same global $N_0$ models readout-error covariance for the
endpoint and for the pre-action positions. On all 15,776 predictor-training events, decode the endpoint $\widetilde y_i$
and current/previous positions $\widetilde p_i,\widetilde p_i^{-}$ with this same
readout, and set $\widetilde v_i=(\widetilde p_i-\widetilde p_i^{-})/h$
with $h=0.5$.
The auxiliary least-squares regression has response $\widetilde y_i$
and row vector $X_i=(1,\widetilde p_i^\top,\widetilde v_i^\top,u_i^\top)$.
For a coefficient matrix $W\in\R^{7\times2}$, let
\[
 \widehat W=\arg\min_W\sum_i\bigl\|\widetilde y_i^\top-X_iW\bigr\|^2.
\]
Among least-squares solutions, choose the one with smallest Frobenius norm,
$\norm{W}_F=(\sum_{k,l}W_{kl}^2)^{1/2}$.
Let $J\in\R^{2\times4}$ be the transpose of the four rows of $\widehat W$
associated with decoded current position and velocity.
The intercept and force coefficients are excluded from $J$; $q$ is
excluded only from this auxiliary regression. The auxiliary regression uses
image-decoded positions and their finite-difference velocity estimate.
The prediction-error covariance proxy is $B_0=JPJ^\top$, obtained by
propagating the decoded position/velocity error covariance $P$ through $J$, where
\begin{equation}
 P=\begin{bmatrix}N_0&N_0/h\\N_0/h&2N_0/h^2\end{bmatrix}.\label{eq:proxy}
\end{equation}
The block ordering is current-position error followed by
(current-position error minus previous-position error)$/h$.
This matrix assumes independent, equal-covariance errors in the previous
and current position readouts, with velocity estimated by their difference
divided by $h$. The auxiliary regression supplies $J$, which describes how
its predicted endpoint changes with decoded position and velocity.
Multiplying their assumed error covariance by $J$ and $J^\top$ gives the
endpoint-error covariance proxy $B_0$. This regression is used only to
construct that proxy.

The minimum-norm solution has an explicit singular-value form. Stack the
rows $X_i$ into $X$ and the response rows $\widetilde y_i^\top$ into
$\widetilde Y$. If $X=U_X\Sigma_XV_X^\top$ is a thin singular-value
decomposition with singular values $\sigma_k\ge0$, define
$\Sigma_X^+$ by replacing each positive diagonal entry by its reciprocal
and keeping zero entries zero. Then
\begin{equation}
 X^+=V_X\Sigma_X^+U_X^\top\qquad\text{and}\qquad \widehat W=X^+\widetilde Y.
 \label{eq:least-squares-definition}
\end{equation}
Here $X^+$ is the Moore--Penrose pseudoinverse.

With the encoder, predictor, readout, and calibration fixed, let $r_{ji}$ be
the factual residual from covariance-training event $i$ in grid stratum $j$ and
$n_{\rm tr}\ge2$ the number of such events per stratum, equal to 128 in the
reference visual fits. The within-stratum
sample mean and Bessel-corrected sample covariance of these residuals are
\[
 \bar r_j=\frac1{n_{\rm tr}}\sum_i r_{ji}\qquad\text{and}\qquad
 C_j=\frac1{n_{\rm tr}-1}\sum_i\bigl(r_{ji}-\bar r_j\bigr)\bigl(r_{ji}-\bar r_j\bigr)^\top.
\]
Both sums range over $i=1,\ldots,n_{\rm tr}$. These covariance-training
events are disjoint from the events used to fit, select, or calibrate the
predictor and readout. Their residuals are nevertheless computed using the
same fitted predictor, readout, and calibration quantities. Set
$\epsilon_j=\max\{5\times10^{-7}\tr C_j,10^{-15}\}$.
Choose the largest $\gamma\in\{0,\tfrac14,\tfrac12,\tfrac34,1\}$ for which
every eigenvalue of $C_j-\gamma(B_0+N_0)$ is at least $\epsilon_j$, at every
supported action. If none is feasible, set $\gamma=0$. Define
\begin{equation}
 B=\gamma B_0,\quad N=\gamma N_0\quad\text{and}\quad
 \widehat D_j=\mathcal F_{\epsilon_j}\Bigl\{C_j-\gamma\bigl(B_0+N_0\bigr)\Bigr\},\label{eq:correction}
\end{equation}
where $\mathcal F_\epsilon$ symmetrizes a matrix and floors its eigenvalues at
$\epsilon$. Explicitly, for a real square matrix $V$, let
\[
 V_{\rm sym}=\frac{V+V^\top}{2}
 =U_V\diag(\lambda_1,\ldots,\lambda_p)U_V^\top
\]
be an eigendecomposition with $U_V^\top U_V=I$ and $p$ the matrix dimension.
For $\epsilon\ge0$,
\begin{equation}
 \mathcal F_\epsilon(V)=
 U_V\diag\Bigl(\max\bigl\{\lambda_1,\epsilon\bigr\},\ldots,
 \max\bigl\{\lambda_p,\epsilon\bigr\}\Bigr)U_V^\top.
 \label{eq:spectral-floor-definition}
\end{equation}
At $\epsilon=0$ this is the positive-semidefinite projection of
$V_{\rm sym}$. For $\epsilon>0$, its inverse replaces each displayed
eigenvalue by its reciprocal. For symmetric $V\succ0$, principal matrix
powers have the explicit form
\begin{equation}
 V^s=U_V\diag(\lambda_1^s,\ldots,\lambda_p^s)U_V^\top,
 \qquad s\in\R.
 \label{eq:matrix-power-definition}
\end{equation}
In particular, $s=1/2$ gives the positive-definite square root and
$s=-1$ gives the inverse. In this fitting section, $B,N$ are the effective
prediction-error and readout-error covariance proxies in \eqref{eq:correction}.
In the population analysis they denote $\Cov(e)$ and $\Cov(\nu_a)$ under
the shared-error assumptions. Component ablations retain this covariance correction,
while reduced-data ablations refit it on their declared subsets.
Choosing $\gamma$ from the five specified values and applying the
eigenvalue floor are steps of the fitted procedure.

\subsection{Sixteen covariance candidates}\label{app:method-candidates}
Define the traces and pooled covariance quantities by
\[
 \tau_j=\tr\widehat D_j,\qquad
 \bar\tau=\frac1G\sum_j\tau_j,\qquad
 \bar D=\frac1G\sum_j\widehat D_j\qquad\text{and}\qquad
 \bar S=\frac1G\sum_j\frac{\widehat D_j}{\tau_j}.
\]
Let $\bar\Lambda$ be diagonal, with the mean larger eigenvalue of
$\widehat D_j/\tau_j$ first and the mean smaller eigenvalue second.
Writing those ordered eigenvalues as $\lambda_{j,1}\ge\lambda_{j,2}$,
this pooling is
\begin{equation}
 \bar\Lambda=\diag\left(G^{-1}\sum_{j=1}^G\lambda_{j,1},
 G^{-1}\sum_{j=1}^G\lambda_{j,2}\right).
 \label{eq:spectrum-pooling-definition}
\end{equation}

\paragraph{Polar angle and axial unwrapping.}
For real coordinates $(x,y)\ne(0,0)$, $\operatorname{atan2}(y,x)$ is the
polar angle with the quadrant determined by both coordinates. Using the
principal inverse tangent $\arctan:\R\to(-\pi/2,\pi/2)$, its real-valued
definition is
\begin{equation}
 \operatorname{atan2}(y,x)=
 \begin{cases}
  \arctan(y/x),&x>0,\\
  \arctan(y/x)+\pi,&x<0,\ y\ge0,\\
  \arctan(y/x)-\pi,&x<0,\ y<0,\\
  \pi/2,&x=0,\ y>0,\\
  -\pi/2,&x=0,\ y<0.
 \end{cases}
 \label{eq:atan2-definition}
\end{equation}
For example, $\operatorname{atan2}(1,-1)=3\pi/4$, whereas
$\arctan(1/(-1))=-\pi/4$. At the origin, the polar angle is undefined;
we use $\operatorname{atan2}(0,0)=0$ as a numerical convention.

Define the principal doubled phase
\[
 \alpha_j=\operatorname{atan2}\bigl(2\widehat D_{j,12},
 \widehat D_{j,11}-\widehat D_{j,22}\bigr).
\]
To see why it describes a covariance axis, put
$v(\theta)=(\cos\theta,\sin\theta)^\top$. Then
\begin{equation}
 v(\theta)^\top\widehat D_jv(\theta)
 =\frac{\widehat D_{j,11}+\widehat D_{j,22}}2
 +\frac{\widehat D_{j,11}-\widehat D_{j,22}}2\cos(2\theta)
 +\widehat D_{j,12}\sin(2\theta).
 \label{eq:axis-rayleigh-definition}
\end{equation}
For distinct eigenvalues this is maximized at
$2\theta=\alpha_j$ modulo $2\pi$, identifying an axis modulo $\pi$.
At repeated eigenvalues every direction maximizes it, so the assigned
angle is only a numerical convention.

For consecutive principal phases define
$\delta_j=\alpha_j-\alpha_{j-1}\in[-2\pi,2\pi]$ for $j=2,\ldots,G$.
The unwrapping rule preserves jumps of exactly $\pi$ in magnitude
and uses
\begin{equation}
 \omega(\delta)=\begin{cases}
  \delta-2\pi,&\delta>\pi,\\
  \delta,&|\delta|\le\pi,\\
  \delta+2\pi,&\delta<-\pi,
 \end{cases},\qquad
 \phi_1=\frac{\alpha_1}{2}\quad\text{and}\quad
 \phi_j=\frac12\left(\alpha_1+\sum_{l=2}^j\omega(\delta_l)\right).
 \label{eq:unwrap-definition}
\end{equation}
This removes the artificial $2\pi$ jumps in the doubled phase caused by
representing angles in a principal interval. It cannot distinguish
physical rotation paths that produce the same covariance axes at the
sampled controls.

\paragraph{Polynomial smoothing and positive scale.}
\begin{figure}[!tp]
	\centering\includegraphics[width=\linewidth]{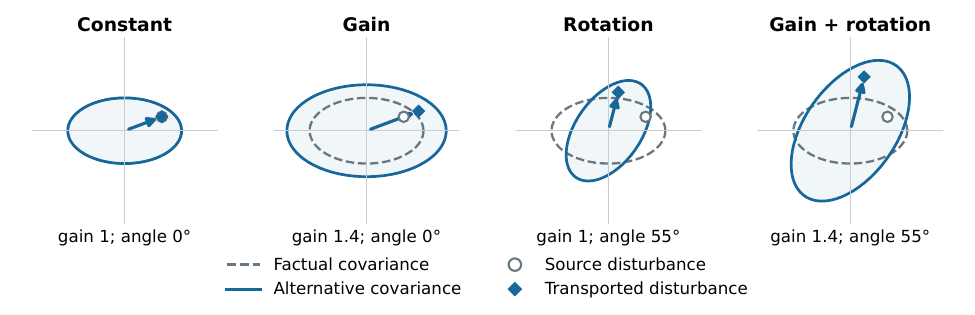}
	\vspace{-0.4cm}
	\caption{Schematic physical couplings represented by the four covariance
		branches. The factual disturbance covariance is $D_a=\diag(1.5,0.5)$ and
		$w_a=(0.8,0.3)^\top$; the indicated gain ratio and rotation map it to
		$w_b=A_{ba}w_a$. Ellipses are unit covariance contours on common, equal
		coordinate scales. Here $B=N=0$, so $K^*_{ba}=A_{ba}$.
		With prediction or readout error, the calibrated map generally differs.
		Overlapping contours in the constant case are intentional.}
	\label{fig:art-geometry}
\end{figure}

Let $T_k$ be the degree-$k$ Chebyshev polynomial of the first kind,
defined by $T_0=1$, $T_1(t)=t$, and the recurrence
$T_{k+1}(t)=2tT_k(t)-T_{k-1}(t)$.
For each degree $d\in\{1,3,5\}$, ordinary least squares in
$T_0(t),\ldots,T_d(t)$ uses the rescaled coordinate
$t(q)=2(q-q_1)/(q_G-q_1)-1$, includes an intercept,
and fits $\log\tau_j$ and $\phi_j$ separately. Explicitly, put
$t_j=2(q_j-q_1)/(q_G-q_1)-1$ and let the design matrix
$\mathsf T_d$ have entries $(\mathsf T_d)_{j,k+1}=T_k(t_j)$,
$j=1,\ldots,G$, $k=0,\ldots,d$. For response vector
$z=(z_1,\ldots,z_G)^\top$, define coefficients $\widehat b_d(z)$ and
fitted function $p_d(q;z)$ by
\begin{equation}
 \widehat b_d(z)=\bigl(\mathsf T_d^\top\mathsf T_d\bigr)^{-1}\mathsf T_d^\top z
 \qquad\text{and}\qquad p_d(q;z)=\sum_{k=0}^d\bigl[\widehat b_d(z)\bigr]_{k+1}T_k(t(q)).
 \label{eq:polynomial-fit-definition}
\end{equation}
For distinct supported controls and $G\ge d+1$, this design has full column
rank. The complete candidate family therefore requires $G\ge6$.
The fitted log trace is $f_d(q)=p_d(q;(\log\tau_j)_{j=1}^G)$,
and the fitted angle is $\widehat\phi_j^{(d)}=p_d(q_j;(\phi_l)_{l=1}^G)$.
Set
\[
 \widehat\tau_j^{(d)}=
 \bar\tau\,\frac{G\exp(f_d(q_j))}
 {\sum_{l=1}^G\exp(f_d(q_l))}.
\]
This normalization enforces $G^{-1}\sum_j\widehat\tau_j^{(d)}=\bar\tau$.
Degree zero means constant trace or absent rotation, respectively.
For gain and rotation degrees $(d_g,d_r)\in\{0,1,3,5\}^2$, set
$\widehat\tau_j=\bar\tau$ if $d_g=0$ and
$\widehat\tau_j=\widehat\tau_j^{(d_g)}$ otherwise. Define
\[
 \widehat g_j=\sqrt{\frac{\widehat\tau_j}{\bar\tau}}\qquad\text{and}\qquad
 \widehat Q_j=\begin{cases}
 R(\widehat\phi_j^{(d_r)}),&d_r>0,\\
 I,&d_r=0.
 \end{cases}
\]
The candidate covariance of the disturbance contribution $w_j$ is
\begin{equation}
 D_j^{(d_g,d_r)}=
 \begin{cases}
 \bar D,&d_g=d_r=0,\\
 \widehat\tau_j^{(d_g)}\bar S,&d_g>0,\ d_r=0,\\
 \widehat\tau_j\widehat Q_j\bar\Lambda\widehat Q_j^\top,&d_r>0,
 \end{cases}\label{eq:candidates}
\end{equation}
The constant candidate averages the corrected covariance matrices.
Gain-only candidates average their trace-normalized matrices, then
multiply that common shape by the fitted trace at each action.
Rotation candidates instead average the ordered eigenvalues after trace
normalization and combine this common spectrum with fitted orientations.
Thus constant and gain-only candidates may remain anisotropic, while
gain variation is retained in the action-dependent trace.
Figure~\ref{fig:art-geometry} illustrates the four physical structures.

\subsection{Factual selection on disjoint validation events}\label{app:method-selection}
For candidate $c=(d_g,d_r)$, write $D_j^{(c)}=D_j^{(d_g,d_r)}$ and
define its regularized covariance model for the factual residual at $q_j$
as $S_j^{(c)}=\mathcal F_{\epsilon_j}(B+D_j^{(c)}+N)$.
Let $r_{ji}^{\rm val}$ be validation
event $i$'s factual residual at $q_j$ and $x_{ji}=r_{ji}^{\rm val}-\bar r_j$
its training-centered version. Its score is
\begin{equation}
 \ell_{ji}(c)=\tfrac12\Bigl\{\log\det S_j^{(c)}+x_{ji}^\top\bigl(S_j^{(c)}\bigr)^{-1}x_{ji}\Bigr\}.
 \label{eq:score}
\end{equation}
The same regularized matrix is used in the inverse and log determinant.
Equal numbers $n\ge2$ of validation events per action give equally weighted action
strata. Define the mean score by
$\bar\ell_c=(Gn)^{-1}\sum_{j=1}^G\sum_{i=1}^n\ell_{ji}(c)$.
Let $c_\star$ minimize it, resolving exact ties by
the complexity order below. For candidate $c$, define paired score differences
$\Delta_{ji}^{(c)}$, their overall mean $\bar\Delta_c$, and its estimated
standard error $\widehat{\rm se}_c$; let $s_{j,c}^2$ be the sample variance
of these differences within action $j$, using divisor $n-1$:
\begin{equation}
 \Delta_{ji}^{(c)}=\ell_{ji}(c)-\ell_{ji}(c_\star),\quad
 \bar\Delta_c=\frac1{Gn}\sum_{j,i}\Delta_{ji}^{(c)}\quad\text{and}\quad
 \widehat{\rm se}_c=\left(G^{-2}\sum_{j=1}^{G}s_{j,c}^2/n\right)^{1/2}.
 \label{eq:onese}
\end{equation}
Here $\sum_{j,i}$ ranges over $j=1,\ldots,G$ and $i=1,\ldots,n$.
For clarity, the within-action mean difference $\bar\Delta_{j,c}$ and
sample variance in \eqref{eq:onese} are
\begin{equation}
 \bar\Delta_{j,c}=\frac1n\sum_{i=1}^n\Delta_{ji}^{(c)}\qquad\text{and}\qquad
 s_{j,c}^2=\frac1{n-1}\sum_{i=1}^n
 \bigl(\Delta_{ji}^{(c)}-\bar\Delta_{j,c}\bigr)^2.
 \label{eq:selection-variance-definition}
\end{equation}
Candidate $c$ is eligible when $\bar\Delta_c\le\widehat{\rm se}_c$,
allowing for numerical roundoff.
Among eligible candidates, choose the smallest
prespecified complexity score $3+d_g+d_r$.
Ties prefer absence of rotation, then absence of gain, then smaller maximum
degree $\max(d_g,d_r)$, and finally smaller gain degree $d_g$.
The score $3+d_g+d_r$ ranks models by a nominal parameter count.
If the covariance eigenvalues coincide, changing the rotation parameters
does not change the covariance, so this count need not equal the number of
identifiable parameters. After selection, ART retains the candidate fitted
on the covariance-training data.
This paired, stratified adaptation of the one-standard-error principle
\citep{esl} controls the complexity of the fitted factual residual covariance.

\subsection{Empirical frame guard and final prediction}\label{sec:guard}
The corrected disturbance covariance estimates $\widehat D_j$ supply
the bootstrap diagnostic of axis stability along a query's action-grid path.
Independently resample training residuals with replacement within each action
100 times. Hold the frozen encoder, fitted predictor and readout,
$B_0,N_0$, action grid, and sample counts fixed. Each replicate recomputes
one common $\gamma$ from its complete collection of action groups and refits
the raw corrected axes. Denote a replicate's axis angle by $\phi_j^*$.
Relative to the full-sample axis estimate $\phi_j$,
define the axial distance using the following equivalent formulas for any
two real angles $\theta,\psi$:
\begin{equation}
 d_\rho(\theta,\psi)=\min_{k\in\mathbb Z}|\theta-\psi+k\pi|
 =\frac12\left|\operatorname{atan2}\big(\sin(2(\theta-\psi)),
 \cos(2(\theta-\psi))\big)\right|\in[0,\pi/2].
 \label{eq:axial-distance-definition}
\end{equation}
The bootstrap distances are $d_\rho(\phi_j^*,\phi_j)$.
Let $d_{j,(k)}$ be the $k$th smallest of the 100 bootstrap distances at
action $j$. Linear interpolation gives the empirical 95th percentile
$\widehat\eta_j=0.95d_{j,(95)}+0.05d_{j,(96)}$.
The axial-distance formula in Eq.~\eqref{eq:axial-distance-definition}
assigns distance $\pi/2$ to perpendicular axes, including branch-cut ties.
For the declared angular
bound $L$ on angular change per unit $q$ ($L=2$ in the visual studies),
mark edge $(j,j+1)$ unresolved when
\begin{equation}
 L(q_{j+1}-q_j)+\widehat\eta_j+\widehat\eta_{j+1}\ge\pi/2.\label{eq:guard}
\end{equation}
The nonvisual winding experiments compare $L=13$ with deliberately
misspecified $L=2$ (Section~\ref{app:followup-stress}).
If $q_a=q_{j_a}$ and $q_b=q_{j_b}$, its grid path consists of edges
$(j,j+1)$ with $\min(j_a,j_b)\le j<\max(j_a,j_b)$. The path is empty
when $q_a=q_b$, including force-only queries. A query is unresolved if
this path crosses any flagged edge. If the selected
model contains rotation and the query is unresolved, use the candidate with
the same gain degree and zero rotation degree, including that candidate's
fitted disturbance covariance at $q_a$. Otherwise use the selected candidate. Write
$D_a^{\rm chosen}$ for that fitted disturbance covariance. Construct
$\widehat A_{ba}=(\widehat g_b/\widehat g_a)\widehat Q_b\widehat Q_a^\top$
using that chosen candidate's gains and frames, and form the fitted matrix
for predicting the counterfactual residual $t_b$ from the factual residual $r_a$:
\begin{equation}
 \widehat K_{ba}=\Bigl(B+\widehat A_{ba}D_a^{\rm chosen}\Bigr)
 \Bigl[\mathcal F_{\epsilon_a}\bigl(B+D_a^{\rm chosen}+N\bigr)\Bigr]^{-1}.
 \label{eq:fittedK}
\end{equation}
The source-action floor $\epsilon_a$ from $C_a$ is used,
and $\mathcal F$ symmetrizes before eigendecomposition. Return
\eqref{eq:prediction} with this matrix.

\clearpage
\section{Additional mathematical details}\label{app:theory}
We first recall the model and quantities used throughout the proofs. Fix
a factual action $a$, a target action $b$, and the fitted predictor and
readout. For an evaluation event with observed pre-action history
$\mathcal H$, let $\widehat\mu_j$ be the decoded endpoint prediction under
action $j$, and let $Z_a$ be the calibrated readout of the observed factual
endpoint. The physical endpoint is $Y_j=\mu_j+w_j$, where $\mu_j$ is the
noiseless endpoint component. Define the prediction error
$e_j=\mu_j-\widehat\mu_j$ and factual readout error $\nu_a=Z_a-Y_a$.
The disturbance is $w_j=g_jQ_j\xi$, where $g_j>0$, $Q_j\in\SO(2)$ is a
planar rotation, and the centered latent vector $\xi\in\R^2$, with
covariance $\Lambda$, is shared across actions for the same event.
The physical map $A_{ba}=(g_b/g_a)Q_bQ_a^\top$ therefore satisfies
$w_b=A_{ba}w_a$. The factual and counterfactual residuals are
\[
 r_a=Z_a-\widehat\mu_a=e_a+w_a+\nu_a
 \qquad\text{and}\qquad t_b=Y_b-\widehat\mu_b=e_b+A_{ba}w_a.
\]
Residual vectors are in $\R^2$, and correction matrices are $2\times2$.
We use the Euclidean vector norm, write $I$ for the identity and
$R(\theta)$ for counterclockwise rotation through $\theta$ radians, and
take matrix square roots to be the principal symmetric roots.
Expectations average over evaluation histories, disturbances, and
observation nuisance with the fitted functions and action pair fixed,
unless conditioning is specified explicitly. Their outputs and the
errors $e_j$ can therefore vary across events. We write
$D_j=\Cov(w_j)=g_j^2Q_j\Lambda Q_j^\top$ and $N=\Cov(\nu_a)$.
Where the shared-error assumption $e_a=e_b=e$ is explicitly imposed, let
$B=\Cov(e)$. These are true population covariances;
Section~\ref{app:method-calibration} uses $B,N$ for fitted proxies instead.

\subsection{Linear prediction and excess risk}\label{app:proof-linear}
The proof connects the optimal linear correction to residual second
moments and then separates shared prediction error, physical disturbance,
and readout noise under the additional structural assumptions.
\begin{linearrestatement}[Linear prediction and excess risk]
For square-integrable residuals $r_a,t_b$, let $M=\E[r_ar_a^\top]\succ0$ be
the second-moment matrix of the factual residual and $H=\E[t_br_a^\top]$
the cross-moment matrix of the counterfactual and factual residuals, in that
order. These moments use the residuals without mean subtraction.
For linear predictors $Kr_a$ of $t_b$ with no intercept, define
$\mathcal R(K)=\E\norm{t_b-Kr_a}^2$; the unique minimizer is
\[
 K_{\rm lin}=\operatorname*{arg\,min}_{K\in\R^{2\times2}}\mathcal R(K)
 =HM^{-1}.
\]
For every $K\in\R^{2\times2}$,
\[
 \mathcal R(K)-\mathcal R(K_{\rm lin})=
 \tr\Bigl\{\bigl(K-K_{\rm lin}\bigr)M\bigl(K-K_{\rm lin}\bigr)^\top\Bigr\}.
\]
If $e_a=e_b=e$ and $e,w_a,\nu_a$ are centered and mutually uncorrelated,
with covariance matrices $B=\Cov(e)$, $D_a=\Cov(w_a)$, and
$N=\Cov(\nu_a)$, then this optimal rule, denoted
$K^*_{ba}$ under these additional assumptions, is
\[
 K^*_{ba}=\Bigl(B+A_{ba}D_a\Bigr)\Bigl(B+D_a+N\Bigr)^{-1}.
\]
\end{linearrestatement}
\begin{proof}
Hold the fitted predictor and readout fixed, together with factual action
$a$ and target action $b$. Over new evaluation events, write
$r=r_a=Z_a-\widehat\mu_a$ for the decoded factual residual and
$t=t_b=Y_b-\widehat\mu_b$ for the physical counterfactual residual.
All expectations below average over these events. Set $c=\E\norm{t}^2$.
To distinguish second moments from
covariances, define $\Cov(t,r)=\E[(t-\E[t])(r-\E[r])^\top]$.
Then
\begin{equation}
 M=\Cov(r)+\E[r]\E[r]^\top
 \qquad\text{and}\qquad
 H=\Cov(t,r)+\E[t]\E[r]^\top.
 \label{eq:residual-moments-covariances}
\end{equation}
These moments equal the corresponding covariance matrices when both
residuals have zero mean. Square integrability makes
all products below integrable by Cauchy--Schwarz. Expanding the squared norm
and using the cyclic property of the trace gives
\begin{equation}
 \mathcal R(K)=c-2\E\Bigl[t^\top Kr\Bigr]+\E\Bigl[r^\top K^\top Kr\Bigr]
 =c-2\tr(KH^\top)+\tr(KMK^\top).
 \label{eq:proof-risk-expansion}
\end{equation}
Because $M\succ0$ is invertible, define $K_0=HM^{-1}$. The counterfactual
residual-prediction error $t-K_0r$ has zero cross-moment matrix with the
factual residual $r$:
\begin{equation}
 \E\Bigl[\bigl(t-K_0r\bigr)r^\top\Bigr]=H-K_0M=H-HM^{-1}M=0.
 \label{eq:proof-normal-equation}
\end{equation}
For any competing matrix $K$, set $\Delta=K-K_0$. Substituting
$t-Kr=(t-K_0r)-\Delta r$ and applying
\eqref{eq:proof-normal-equation} removes the cross term:
\begin{equation}
 \mathcal R(K)-\mathcal R(K_0)
 =\E\norm{\Delta r}^2-2\tr\!\left(\Delta\E[r(t-K_0r)^\top]\right)
 =\tr(\Delta M\Delta^\top).
 \label{eq:proof-risk-gap}
\end{equation}
For a matrix $X$, let $\norm{X}_F^2=\tr(XX^\top)$ denote its squared
Frobenius norm. The positive-definite square root $M^{1/2}$ is invertible, so
\begin{equation}
 \tr(\Delta M\Delta^\top)=\norm{\Delta M^{1/2}}_F^2\ge0
 \qquad\text{and}\qquad
 \norm{\Delta M^{1/2}}_F^2=0\ \Longleftrightarrow\ \Delta=0.
 \label{eq:proof-risk-unique}
\end{equation}
This proves both optimality and uniqueness, with $K_0=K_{\rm lin}$.

Under the additional shared-error assumptions, centering and mutual
uncorrelatedness imply
$\E[ew_a^\top]=\E[e\nu_a^\top]=\E[w_a\nu_a^\top]=0$,
together with their transposes. Expanding the factual residual's second-moment matrix $M$ and
the counterfactual--factual residual cross-moment matrix $H$ therefore gives
\begin{equation}
 M=\E\Bigl[\bigl(e+w_a+\nu_a\bigr)\bigl(e+w_a+\nu_a\bigr)^\top\Bigr]=B+D_a+N\quad\text{and}\quad
 H=\E\Bigl[\bigl(e+A_{ba}w_a\bigr)\bigl(e+w_a+\nu_a\bigr)^\top\Bigr]=B+A_{ba}D_a.
 \label{eq:proof-shared-moments}
\end{equation}
Inserting these moments in $HM^{-1}$ yields the stated formula for
$K^*_{ba}$.
This last reduction uses the shared-error assumptions.
\end{proof}

\subsection{Covariance scoring and training centering}\label{app:proof-score}
The score depends on the residual distribution through its second moments.
The proof identifies its covariance target for centered residuals.
\begin{scorerestatement}[Covariance score]
Let $x\in\R^2$ satisfy $\E x=0$ and $\E\norm{x}^2<\infty$, with
$C=\Cov(x)\succ0$, and define, for $S\succ0$,
\[
 \mathcal L(S)=\tfrac12\E\Bigl[\log\det S+x^\top S^{-1}x\Bigr].
\]
Then
\[
 \mathcal L(S)\ge\mathcal L(C)\quad(S\succ0)
 \qquad\text{and}\qquad
 \mathcal L(S)=\mathcal L(C)\ \Longleftrightarrow\ S=C.
\]
\end{scorerestatement}
\begin{proof}
For fixed $S\succ0$, the population score is
$\mathcal L(S)=\tfrac12\E[\log\det S+x^\top S^{-1}x]$.
Since $\E x=0$, the second-moment matrix of $x$ equals its covariance
matrix: $\E[xx^\top]=C$. The quadratic term and the score at this covariance satisfy
\begin{equation}
 \E\Bigl[x^\top S^{-1}x\Bigr]=\tr(S^{-1}C)\qquad\text{and}\qquad
 2\mathcal L(C)=\log\det C+2.
 \label{eq:proof-score-trace}
\end{equation}
Let $T=S^{-1/2}CS^{-1/2}\succ0$, and let $\lambda_1,\lambda_2>0$ be
its eigenvalues. Cyclicity of trace and multiplicativity of determinant give
\begin{equation}
 \tr(S^{-1}C)=\tr T=\lambda_1+\lambda_2\qquad\text{and}\qquad
 \log\det T=\log\det C-\log\det S
 =\log\lambda_1+\log\lambda_2.
 \label{eq:proof-score-spectrum}
\end{equation}
Consequently, the score gap reduces to two scalar terms:
\begin{equation}
 2\Bigl\{\mathcal L(S)-\mathcal L(C)\Bigr\}
 =\tr T-\log\det T-2
 =\sum_{i=1}^2\bigl(\lambda_i-\log\lambda_i-1\bigr)\ge0.
 \label{eq:proof-score-gap}
\end{equation}
Indeed, $\psi(z)=z-\log z-1$ on $z>0$ has derivative $\psi'(z)=1-z^{-1}$,
which is negative below one and positive above one, with $\psi(1)=0$.
Thus equality in \eqref{eq:proof-score-gap} forces both eigenvalues to one.
The spectral theorem for the symmetric matrix $T$ then gives
\begin{equation}
 \mathcal L(S)=\mathcal L(C)
 \ \Longrightarrow\ T=I
 \ \Longrightarrow\ C=S^{1/2}IS^{1/2}=S.
 \label{eq:proof-score-equality}
\end{equation}
Conversely, $S=C$ attains equality. Only the second-moment matrix of $x$ enters the
argument, so no Gaussian assumption is used.
\end{proof}

\Needspace{20\baselineskip}
\begin{corollary}[Covariance scoring after training-mean subtraction]\label{cor:training-centered-score}
Let $\mathcal T$ denote the information used to fit the predictor, readout, calibration, and
covariance candidates before scoring validation events. Within a fixed
action stratum, let $r_{\rm val}\in\R^2$ be a factual validation residual with
finite conditional second moment. Define
$m_r=\E[r_{\rm val}\mid\mathcal T]$,
$C_r=\Cov(r_{\rm val}\mid\mathcal T)$, and
$\bar r_{\rm train}$ as the sample mean of the factual training residuals,
assumed finite and measurable with respect to $\mathcal T$.
Suppose $C_r\succ0$ almost surely. Over symmetric positive-definite
matrices $S$ measurable with respect to $\mathcal T$, the conditional score
\[
 \mathcal L_{\mathcal T}(S)=\tfrac12\E\Bigl[\log\det S+
 \bigl(r_{\rm val}-\bar r_{\rm train}\bigr)^\top S^{-1}
 \bigl(r_{\rm val}-\bar r_{\rm train}\bigr)\Bigm|\mathcal T\Bigr]
\]
has, almost surely, the unique minimizer
\[
 S_{\rm opt}=C_r+\bigl(m_r-\bar r_{\rm train}\bigr)\bigl(m_r-\bar r_{\rm train}\bigr)^\top.
\]
\end{corollary}
\begin{proof}
Set $x=r_{\rm val}-\bar r_{\rm train}$,
$\widetilde r=r_{\rm val}-m_r$, and $\delta_m=m_r-\bar r_{\rm train}$.
Then $x=\widetilde r+\delta_m$ and $\E[\widetilde r\mid\mathcal T]=0$,
so both cross terms vanish:
\begin{equation}
 \E[xx^\top\mid\mathcal T]
 =C_r+\E[\widetilde r\mid\mathcal T]\delta_m^\top
   +\delta_m\E[\widetilde r\mid\mathcal T]^\top+\delta_m\delta_m^\top
 =C_r+\delta_m\delta_m^\top.
 \label{eq:proof-centered-moment}
\end{equation}
Write $C_*=C_r+\delta_m\delta_m^\top\succ0$. The conditional expectation
of the quadratic term $x^\top S^{-1}x$ is $\tr(S^{-1}C_*)$.
If $\lambda_1,\lambda_2>0$ are the eigenvalues of
$S^{-1/2}C_*S^{-1/2}$, the trace and log determinant give
\[
 2\Bigl\{\mathcal L_{\mathcal T}(S)-\mathcal L_{\mathcal T}(C_*)\Bigr\}
 =\sum_{i=1}^2\bigl(\lambda_i-\log\lambda_i-1\bigr)\ge0.
\]
For $z>0$, $z-\log z-1$ vanishes only at $z=1$; hence equality requires
$S^{-1/2}C_*S^{-1/2}=I$, or $S=C_*$. This proves uniqueness.
\end{proof}
The term $\delta_m\delta_m^\top$ accounts for the difference between the
conditional validation mean and the fitted training mean. Matching these
means removes the additional term.

\subsection{Structural consequences and covariance ambiguity}\label{app:structural-derivations}
\paragraph{Connection to CWM and physical modeling.}
CWM studies how a shared exogenous disturbance has different effects under
different actions, including command-dependent actuator gain faults
\citep[Section~4.1 and Appendix~D]{cwm}. Its Appendix~E.5 also constructs
a smooth dynamical system whose planar disturbance map is proportional to
$I+\omega J_0$, where $\omega\in\R$ depends on the action, source state,
and transition duration, and $J_0$ is a clockwise quarter-turn.
The identities
\begin{equation}
 J_0=\begin{pmatrix}0&1\\-1&0\end{pmatrix}
 \qquad\text{and}\qquad
 I+\omega J_0=\sqrt{1+\omega^2}\,R(-\arctan\omega)
 \label{eq:cwm-scaled-rotation}
\end{equation}
show that this construction has exactly a positive-scale/rotation
factorization. CWM uses it to analyze identification, whereas we use this
family to study estimation of a residual map from factual data.

There are also physical reasons to study each factor.
\cite{harriswolpert} model motor-command noise whose variance increases
with command magnitude, motivating action-dependent disturbance amplitude.
\cite{fossen} describes the rotation between body and world coordinates in
vehicle kinematics. For a planar transition with a fixed orientation and
a scalar response gain, a disturbance expressed in body coordinates
therefore produces a scaled, rotated displacement in world coordinates.
Combining these mechanisms into $w_j=g_jQ_j\xi$ is our controlled modeling
choice: the common draw $\xi$ specifies the same event, $g_j$ its response
amplitude, and $Q_j$ its orientation under action $j$.
The exact gain/rotation factorization and common covariance shape define
the controlled mechanisms used to assess ART's estimation and prediction
performance in our matched visual experiments.

\Needspace{16\baselineskip}
\begin{corollary}[Additive calibration gain]\label{cor:additive-calibration-gain}
Let $e,w_a,\nu_a\in\R^2$ be centered, square-integrable, and mutually
uncorrelated, with covariances $B,D_a,N$, respectively, and assume
$M=B+D_a+N\succ0$. Under shared prediction error and identity disturbance
transport $A_{ba}=I$, set $r_a=e+w_a+\nu_a$ and $t_b=e+w_a$.
For the squared-error risk $\mathcal R(K)=\E\norm{t_b-Kr_a}^2$ over
$K\in\R^{2\times2}$, the unique minimizer is
$K^*_{ba}=(B+D_a)M^{-1}$, and its improvement over the identity correction is
\[
 \mathcal R(I)-\mathcal R(K^*_{ba})=\tr(NM^{-1}N)\ge0,
\]
with equality exactly when $N=0$.
\end{corollary}
\begin{proof}
Since $B+D_a=M-N$, the proposed correction satisfies
\begin{equation}
 K^*_{ba}=(M-N)M^{-1}=I-NM^{-1}
 \qquad\text{and}\qquad I-K^*_{ba}=NM^{-1}.
 \label{eq:proof-additive-map}
\end{equation}
Since $\E[t_br_a^\top]=B+D_a=M-N$, the error $t_b-K^*_{ba}r_a$ has
zero cross moment with $r_a$. For any correction $K$, expanding the
squared errors therefore gives the nonnegative risk difference
$\E\norm{(K-K^*_{ba})r_a}^2$. Because $M\succ0$, this difference
vanishes only when $K=K^*_{ba}$, proving uniqueness. Setting $K=I$ and
using the symmetry of $M$ and $N$ gives
\begin{equation}
 \mathcal R(I)-\mathcal R(K^*_{ba})
 =\tr\Bigl\{\bigl(NM^{-1}\bigr)M\bigl(NM^{-1}\bigr)^\top\Bigr\}
 =\tr(NM^{-1}N)=\norm{NM^{-1/2}}_F^2\ge0.
 \label{eq:proof-additive-gain}
\end{equation}
The gain is zero when $N=0$ and strictly positive when $N\ne0$, because
$M^{-1/2}$ is invertible.
\end{proof}
This population improvement comes entirely from
accounting for readout noise: action-independent disturbance geometry can
still benefit from a calibrated residual correction.

\Needspace{24\baselineskip}
\begin{proposition}[Positive gains and relative frames]\label{prop:relative-gains-frames}
Under the common-shape model $D_j=g_j^2D_0$ with $D_0\succ0$ and
$g_j>0$, the covariances identify the gain ratio for any action pair $(a,b)$:
\[
 \frac{g_b}{g_a}=\sqrt{\frac{\tr D_b}{\tr D_a}}.
\]
For frame identification, consider the more general model
$D_j=g_j^2Q_j\Lambda Q_j^\top$ on an ordered grid $q_1<\cdots<q_G$,
where $g_j>0$, $Q_j=R(\theta_j)$, and $\Lambda\succ0$ has distinct
eigenvalues. Suppose the true unwrapped angles satisfy, for some $L\ge0$,
\[
 |\theta_{j+1}-\theta_j|\le L(q_{j+1}-q_j)<\pi/2
 \qquad(j=1,\ldots,G-1).
\]
Let $V_j\in\SO(2)$ be eigenframes of the exact covariances $D_j$, with
columns ordered by decreasing eigenvalue. Resolve their signs by choosing
the initial leading-eigenvector direction arbitrarily and, at each
successive grid point, choosing its angle modulo $\pi$ closest to the
preceding chosen angle. Then, for every query pair $(a,b)$ on the grid,
\[
 Q_bQ_a^\top=V_bV_a^\top\qquad\text{and}\qquad
 A_{ba}=\sqrt{\frac{\tr D_b}{\tr D_a}}\,V_bV_a^\top,
\]
where $A_{ba}=(g_b/g_a)Q_bQ_a^\top$. Thus these covariances identify
both the relative gain and the physical disturbance map under the stated
grid condition.
\end{proposition}
\begin{proof}
For $D_j=g_j^2D_0$ with $D_0\succ0$ and $g_j>0$, let
$\tau_0=\tr D_0>0$. The ratio follows directly from
\begin{equation}
 \tr D_j=g_j^2\tau_0\qquad\text{and}\qquad
 \sqrt{\frac{\tr D_b}{\tr D_a}}
 =\sqrt{\frac{g_b^2\tau_0}{g_a^2\tau_0}}=\frac{g_b}{g_a}.
 \label{eq:proof-positive-gain}
\end{equation}
To see precisely what is required for frame recovery, use the more general
model $D_j=g_j^2Q_j\Lambda Q_j^\top$ with distinct ordered eigenvalues
of $\Lambda$. Choose $V\in\SO(2)$ whose columns are orthonormal eigenvectors
of $\Lambda$, ordered from larger to smaller eigenvalue. Requiring
determinant $+1$ leaves only the simultaneous sign change $V\mapsto -V$.
Each covariance therefore has eigenframe $Q_jV$ up to multiplication by
$\sigma_j\in\{I,-I\}$. Each true angular increment has absolute value
less than $\pi/2$. Any other increment compatible with the observed axes
differs by a nonzero integer multiple of $\pi$ and has larger absolute
value. Choosing each successive axis direction closest to the previous
one therefore recovers these increments. The resulting frames have one
common sign matrix $\sigma$.
For these eigenframes $V_j=Q_jV\sigma$,
\begin{equation}
 V_bV_a^\top=Q_bV\sigma\sigma^\top V^\top Q_a^\top=Q_bQ_a^\top
 \qquad\text{and}\qquad
 A_{ba}=\sqrt{\frac{\tr D_b}{\tr D_a}}\,V_bV_a^\top.
 \label{eq:proof-relative-frames}
\end{equation}
The square root of the trace ratio gives relative amplitude, while the consistently lifted
eigenframes give relative orientation; the shared frame convention cancels
between actions. The trace ratio remains valid because
$\tr(Q_j\Lambda Q_j^\top)=\tr\Lambda$.
\end{proof}
Distinct eigenvalues and the angular-change bound provide the information
needed for this recovery. With estimated
axes, Lemma~\ref{lem:axial} quantifies the relative-angle error under its
deterministic error bounds.

\paragraph{Composition and prediction.}
For any action $b$ used as an intermediate step from source action $a$ to
target action $c$, the gain and frame factors associated with $b$ cancel:
\begin{equation}
 A_{cb}A_{ba}
 =\frac{g_c}{g_b}Q_cQ_b^\top\frac{g_b}{g_a}Q_bQ_a^\top
 =\frac{g_c}{g_a}Q_cQ_a^\top=A_{ca}.
 \label{eq:proof-map-composition}
\end{equation}
Thus transporting a physical disturbance through an intermediate action
gives the same result as transporting it directly. In the centered,
mutually uncorrelated shared-error model with constant geometry,
$B=0$, $D_j=I$ at every action, and $N=I$, each calibrated map is
$K^*_{ba}=I/2$, whereas $K^*_{cb}K^*_{ba}=I/4\ne I/2=K^*_{ca}$.
Each prediction map also weights a noisy residual, so composing two such
maps applies that weighting twice. This distinguishes physical disturbance
transport from calibrated residual prediction.

\paragraph{Covariance and physical transport.}
Even when $D_b=A_{ba}D_aA_{ba}^\top$, the ratio of disturbance covariance matrices $D_bD_a^{-1}$
need not equal $A_{ba}$. For example, set $D_a=\diag(2,1)$ and
$A_{ba}=R(\pi/2)$, giving $D_b=\diag(1,2)$ and
$D_bD_a^{-1}=\diag(1/2,2)\ne R(\pi/2)=A_{ba}$.
The covariance ratio in this example scales coordinate directions, while
the physical map rotates the disturbance. ART constructs its physical
map from fitted relative gains and resolved frames. With $e_a=e_b=e$ and
centered, mutually uncorrelated $e,w_a,\nu_a$, its calibrated correction
estimates the population rule
\[
 K^*_{ba}=\Bigl(B+A_{ba}D_a\Bigr)\Bigl(B+D_a+N\Bigr)^{-1},
\]
where $B$ and $N$ are the shared prediction-error and readout-error
covariances. The numerator combines shared prediction error with the
transported disturbance; removing $B$ from it generally changes the
optimal linear rule.

\subsection{Spherical hidden rotation}\label{app:proof-spherical}
The construction below preserves every factual observation distribution
while changing the relation between factual and counterfactual endpoints.
It also gives a positive lower bound on the prediction error in at least
one of the two observationally indistinguishable models.
\begin{sphericalrestatement}[Spherical hidden rotation]
There exist two models $k\in\{0,1\}$ with nondegenerate spherical
disturbances independent of observed history, assigned factual action, and
rendering nuisance, whose full factual observation laws $P_{\rm fact}^{(k)}$,
joint distributions $P_{ab}^{(k)}$ of same-event endpoints $(Y_a,Y_b)$, and
physical disturbance maps $A_{ba}^{(k)}$ satisfy
\[
 P_{\rm fact}^{(0)}=P_{\rm fact}^{(1)},\qquad
 A_{ba}^{(0)}\ne A_{ba}^{(1)}\quad\text{and}\quad
 P_{ab}^{(0)}\ne P_{ab}^{(1)}.
\]
\end{sphericalrestatement}
\begin{proof}
Let $\mathcal H$ be the observed pre-action history, let $J_{\rm act}$ be the assigned
factual action, and let $\zeta$ collect rendering and observation nuisance.
Choose $\xi\in\R^2$ with distribution $\mathcal N(0,I)$ independently of
$(\mathcal H,J_{\rm act},\zeta)$, where $\mathcal N(m,\Sigma)$ denotes a
Gaussian distribution with mean $m$ and covariance $\Sigma$.
For any fixed rotation $Q$, the characteristic
function of $Q\xi$, evaluated at $s\in\R^2$ with $\mathrm i^2=-1$, is
\begin{equation}
 \E e^{\mathrm i s^\top Q\xi}
 =e^{-\norm{Q^\top s}^2/2}
 =e^{-\norm{s}^2/2}
 \qquad\text{and}\qquad Q\xi\overset d=\xi.
 \label{eq:proof-gaussian-invariance}
\end{equation}
Here $\overset d=$ denotes equality in distribution. In this construction,
$P_{\rm fact}^{(k)}$ is the joint law of the observed history, assigned
action, and factual endpoint image in model $k$, with any observed nuisance
included; $P_{ab}^{(k)}$ is the law of the physical pair $(Y_a,Y_b)$ for the
fixed query actions. The argument also holds if physical factual endpoints
are observed in addition to images.
Fix the joint law of history, assigned action, and nuisance. For this
construction choose the same constant mean functions
$\mu_j(\mathcal H)=\mu_j$ and positive gains $g_j$ in both worlds.
Write $\operatorname{Law}(\cdot\mid\cdot)$ for conditional distribution.
For any measurable rotation field $j\mapsto Q_j$, the endpoint has law
\begin{equation}
 \operatorname{Law}(Y_{J_{\rm act}}\mid\mathcal H,J_{\rm act},\zeta)
 =\mathcal N(\mu_{J_{\rm act}}(\mathcal H),g_{J_{\rm act}}^2I)
 \qquad\text{and}\qquad Y_{J_{\rm act}}=\mu_{J_{\rm act}}(\mathcal H)+g_{J_{\rm act}}Q_{J_{\rm act}}\xi.
 \label{eq:proof-factual-law}
\end{equation}
It is independent of the rotation field. Integrating this conditional law
against the fixed law of $(\mathcal H,J_{\rm act},\zeta)$ gives the same full joint
factual law for every such field. Applying the same measurable renderer and
encoder preserves that equality. Independent factual training events can
therefore have the same joint observed distribution in the two worlds.

To exhibit distinct same-event targets, let $q_j\in[-1,1]$ denote the
scalar control coordinate of action $j$. Take a fixed query pair with
$q_a\ne q_b$ and choose an angle $\alpha\notin2\pi\mathbb Z$.
Set $U=R(\alpha)$ and construct the two smooth rotation fields
\begin{equation}
 Q_j^{(0)}=I,\qquad
 Q_j^{(1)}=R\!\left(\alpha\frac{q_j-q_a}{q_b-q_a}\right),\qquad
 Q_a^{(0)}=Q_a^{(1)}=I\quad\text{and}\quad Q_b^{(1)}=U.
 \label{eq:proof-two-rotation-fields}
\end{equation}
These fields give $A_{ba}^{(0)}=(g_b/g_a)I$ and
$A_{ba}^{(1)}=(g_b/g_a)U$. Writing $\Cov_k$ for covariance under model $k$,
the same-event endpoint cross-covariances are
\begin{equation}
 \Cov_0(Y_b,Y_a)=g_ag_b I\qquad\text{and}\qquad
 \Cov_1(Y_b,Y_a)=g_ag_b U.
 \label{eq:proof-distinct-couplings}
\end{equation}
Since $U\ne I$ and the gains are positive, both the physical maps and
joint endpoint distributions differ.
To compare prediction errors with identical observed training data,
construct the two worlds on a common probability space. For each factual
training event, set
\[
 \xi^{(1)}=(Q_{J_{\rm act}}^{(1)})^\top Q_{J_{\rm act}}^{(0)}\xi^{(0)}.
\]
Although this rotation depends on the assigned action, the conditional
distribution of $\xi^{(1)}$ remains $\mathcal N(0,I)$ for every history,
action, and nuisance realization. Thus it retains the required independence.
The equality $Q_{J_{\rm act}}^{(1)}\xi^{(1)}=Q_{J_{\rm act}}^{(0)}\xi^{(0)}$
makes the observed training endpoints identical.
Use independent latent draws across training events.
Use the same $\xi$, history, and nuisance in the factual query event in
both worlds. Their observed factual endpoints are equal pointwise, while
their counterfactual endpoints after subtracting $\mu_b(\mathcal H)$ are
$r=g_b\xi$ and $Ur$. Here $r$ denotes the true disturbance contribution
at the counterfactual action. Any predictor
based on the common observations gives the same centered prediction
$p=\widehat Y_b-\mu_b(\mathcal H)$ in the coupled worlds; a randomized
predictor can share its independent random seed. Define the midpoint
$m=(r+Ur)/2$ and displacement $d=(r-Ur)/2$.
Expanding $p-r=(p-m)-d$ and $p-Ur=(p-m)+d$ cancels the cross terms:
\begin{equation}
 \tfrac12\Bigl(\norm{p-r}^2+\norm{p-Ur}^2\Bigr)
 =\norm{p-m}^2+\norm{d}^2
 =\norm{p-(r+Ur)/2}^2+\tfrac14\norm{(I-U)r}^2
 \ge\tfrac14\norm{(I-U)r}^2.
 \label{eq:proof-two-world-gap}
\end{equation}
Since $\E[rr^\top]=g_b^2I$, taking expectations yields the explicit
positive lower bound
\begin{equation}
 \tfrac14\E\norm{(I-U)r}^2
 =\frac{g_b^2}{4}\norm{I-U}_F^2
 =g_b^2(1-\cos\alpha)>0.
 \label{eq:proof-spherical-positive-gap}
\end{equation}
Thus at least one world has expected squared error at least this bound,
although every factual observation law is the same. The construction
already gives nonidentifiability if the factual physical endpoint is
observed perfectly.
\end{proof}
The same construction applies to any centered rotationally invariant
disturbance with finite covariance $\sigma^2 I$, $\sigma^2>0$. Rotating
the disturbance preserves its law, and the midpoint calculation gives
the lower bound $\sigma^2g_b^2(1-\cos\alpha)$. In particular, the uniform
distribution on a centered disk has this invariance, establishing the
connection to the spherical control in the experiments.

\subsection{Axial lifting and relative-angle error}\label{app:proof-axial}
A covariance axis specifies a line, so choosing compatible directions
across actions requires resolving its sign ambiguity. The next lemma gives
a sufficient grid-resolution condition and bounds the resulting error in
relative orientation.
\begin{lemma}[A deterministic axial-lift condition]\label{lem:axial}
Let $q_1<\cdots<q_G$ be an ordered grid of scalar control values,
$\theta_j$ the true unwrapped angles, and $L$ a bound on their angular
change per unit $q$:
$|\theta_{j+1}-\theta_j|\le L(q_{j+1}-q_j)$.
Suppose axial estimates admit representatives $\widetilde\theta_j$ whose
angular errors $\varepsilon_j$ satisfy
$\widetilde\theta_j=\theta_j+\varepsilon_j$ and $|\varepsilon_j|\le\eta_j$,
where $\eta_j\ge0$ are deterministic error bounds. Construct the unwrapped
estimates $\widehat\theta_j$ by choosing any representative of the first
estimated axis and then, at each successive grid point, the representative
modulo $\pi$ closest to the preceding chosen angle. If
\[
 L(q_{j+1}-q_j)+\eta_j+\eta_{j+1}<\pi/2
 \qquad (j=1,\ldots,G-1),
\]
then
\begin{equation}
 \exists k_0\in\mathbb Z:\quad
 \widehat\theta_j=\widetilde\theta_j+k_0\pi\quad(j=1,\ldots,G),
 \label{eq:axial-lift-recovery}
\end{equation}
with the following bound for every query pair $(a,b)$ on the grid:
\begin{equation}
 \Bigl|\bigl(\widehat\theta_b-\widehat\theta_a\bigr)-\bigl(\theta_b-\theta_a\bigr)\Bigr|
 \le\eta_a+\eta_b.
 \label{eq:axial-relative-bound}
\end{equation}
\end{lemma}
\begin{proof}
Write $\Delta q_j=q_{j+1}-q_j$ and let
$d_j=\widetilde\theta_{j+1}-\widetilde\theta_j$ be the increment of the
assumed accurate representatives. The triangle inequality gives
\begin{equation}
 |d_j|
 \le|\theta_{j+1}-\theta_j|+|\varepsilon_{j+1}|+|\varepsilon_j|
 \le L\Delta q_j+\eta_j+\eta_{j+1}<\pi/2.
 \label{eq:proof-lift-increment}
\end{equation}
Any alternative increment with the same axial observations has the form
$d_j+k\pi$, $k\in\mathbb Z$. For every nonzero $k$, the reverse triangle
inequality gives
\begin{equation}
 |d_j+k\pi|\ge |k|\pi-|d_j|\ge\pi-|d_j|>\pi/2>|d_j|.
 \label{eq:proof-lift-nearest}
\end{equation}
Hence $d_j$ is the unique increment of smallest absolute value. Let
$\widehat\theta_j$ denote the nearest-neighbor unwrapped estimates and
choose their initial lift as $\widehat\theta_1=\widetilde\theta_1+k_0\pi$
for an arbitrary integer $k_0$. If this relation holds at node $j$,
\eqref{eq:proof-lift-nearest} forces the next increment to be $d_j$, so
induction gives
\begin{equation}
 \widehat\theta_j=\widetilde\theta_j+k_0\pi
 =\theta_j+\varepsilon_j+k_0\pi,\qquad j=1,\ldots,G.
 \label{eq:proof-lift-induction}
\end{equation}
For any query endpoints $a,b$ on this grid, the common lift cancels:
\begin{equation}
 \Bigl|\bigl(\widehat\theta_b-\widehat\theta_a\bigr)-\bigl(\theta_b-\theta_a\bigr)\Bigr|
 =|\varepsilon_b-\varepsilon_a|
 \le|\varepsilon_b|+|\varepsilon_a|\le\eta_a+\eta_b.
 \label{eq:proof-lift-relative}
\end{equation}
The strict inequality is needed: increments $\pi/2$ and $-\pi/2$ are
congruent modulo $\pi$ and have the same absolute value.
\end{proof}
When the grid is sufficiently fine relative to the allowed rotation and
axis-estimation error, the axes determine a consistent orientation path.
The remaining common sign convention cancels in relative rotations, whose
error is bounded by the uncertainties at the two query endpoints. The
lemma uses deterministic error bounds; ART's bootstrap estimates provide
an empirical diagnostic of the corresponding uncertainty. The empirical
95th-percentile values $\widehat\eta_j$ are not deterministic bounds or
a simultaneous coverage guarantee for all grid points.

\subsection{Moment perturbations and prediction risk}\label{app:proof-perturbation}
The next bound connects errors in estimated residual moments to the
accuracy of the resulting correction matrix and its prediction risk.
\begin{lemma}[Moment perturbations and prediction risk]\label{lem:moment-perturbation}
Write $\norm{\cdot}_2$ and $\norm{\cdot}_F$ for the spectral and Frobenius
matrix norms, and $\lambda_{\min}$ for the smallest eigenvalue of a symmetric
matrix. For a real matrix $X=(X_{ij})$, the spectral norm is
$\norm{X}_2=\sqrt{\lambda_{\max}(X^\top X)}$, where $\lambda_{\max}$ is the
largest eigenvalue, and the Frobenius norm is
$\norm{X}_F=(\sum_{i,j}X_{ij}^2)^{1/2}$.
For square-integrable factual and counterfactual residuals
$r_a,t_b\in\R^2$, define
\[
 M=\E[r_ar_a^\top],\qquad H=\E[t_br_a^\top]
 \qquad\text{and}\qquad \mathcal R(K)=\E\norm{t_b-Kr_a}^2.
\]
Let $\widehat H,\widehat M$ estimate these cross- and second-moment
matrices, respectively, and write $K_{\rm lin}=HM^{-1}$ for the optimal
linear correction.
Treat the fitted matrices as fixed. For random fitted estimates, the
claims hold for each realization satisfying the assumptions: $H,M$ and
$\mathcal R$ then refer to a fresh evaluation pair conditional on the
fitted information. Let $m,\widehat m$ be positive eigenvalue
lower bounds. Define $\widehat K=\widehat H\widehat M^{-1}$ and assume
$\lambda_{\min}(M)\ge m>0$, $\widehat M=\widehat M^\top\succ0$, and
$\lambda_{\min}(\widehat M)\ge\widehat m>0$. Then
\begin{equation}
 \norm{\widehat K-K_{\rm lin}}_F
 \le\frac{\norm{\widehat H-H}_F}{\widehat m}
 +\frac{\norm{H}_2\norm{\widehat M-M}_F}{m\widehat m}\qquad\text{and}\qquad
 \mathcal R(\widehat K)-\mathcal R(K_{\rm lin})
 \le\norm{M}_2\norm{\widehat K-K_{\rm lin}}_F^2.
 \label{eq:moment-risk-bounds}
\end{equation}
\end{lemma}
\begin{proof}
The factual residual moment matrices $M$ and $\widehat M$ are invertible.
Keeping the order of multiplication,
expand the inverse difference as
\begin{equation}
 M^{-1}(M-\widehat M)\widehat M^{-1}
 =M^{-1}M\widehat M^{-1}-M^{-1}\widehat M\widehat M^{-1}
 =\widehat M^{-1}-M^{-1}.
 \label{eq:proof-inverse-difference}
\end{equation}
Set $\Delta H=\widehat H-H$, $\Delta M=\widehat M-M$, and
$\Delta K=\widehat K-K_{\rm lin}$. Adding and subtracting
$H\widehat M^{-1}$ and using \eqref{eq:proof-inverse-difference} yields
\begin{equation}
 \Delta K=\Delta H\widehat M^{-1}+H(\widehat M^{-1}-M^{-1})
 =\Delta H\widehat M^{-1}-HM^{-1}\Delta M\widehat M^{-1}.
 \label{eq:proof-perturbation-identity}
\end{equation}
The eigenvalue assumptions imply
$\norm{M^{-1}}_2\le1/m$ and $\norm{\widehat M^{-1}}_2\le1/\widehat m$.
For compatible matrices $X,Y$, summing the Euclidean norm bound over
columns gives $\norm{XY}_F\le\norm{X}_2\norm{Y}_F$; transposing gives
$\norm{YX}_F\le\norm{Y}_F\norm{X}_2$.
Applying these inequalities and spectral-norm submultiplicativity gives
\begin{equation}
 \norm{\Delta K}_F
 \le\norm{\Delta H}_F\norm{\widehat M^{-1}}_2
 +\norm{H}_2\norm{M^{-1}}_2\norm{\Delta M}_F\norm{\widehat M^{-1}}_2
 \le\frac{\norm{\Delta H}_F}{\widehat m}
 +\frac{\norm{H}_2\norm{\Delta M}_F}{m\widehat m}.
 \label{eq:proof-perturbation-bound}
\end{equation}
Finally, $K_{\rm lin}M=H$ gives the normal equation
\[
 \E\Bigl[\bigl(t_b-K_{\rm lin}r_a\bigr)r_a^\top\Bigr]
 =H-K_{\rm lin}M=0.
\]
It removes the cross term when expanding the risk at
$\widehat K=K_{\rm lin}+\Delta K$. Let $d_i\in\R^2$ be the transpose
of row $i$ of $\Delta K$. The Rayleigh bound
$d_i^\top Md_i\le\norm{M}_2\norm{d_i}^2$ then gives
\begin{equation}
 \mathcal R(\widehat K)-\mathcal R(K_{\rm lin})
 =\sum_{i=1}^2d_i^\top Md_i
 \le\norm{M}_2\sum_{i=1}^2\norm{d_i}^2
 =\norm{M}_2\norm{\Delta K}_F^2.
 \label{eq:proof-perturbation-risk}
\end{equation}
These calculations require no commutativity between $M$, $\widehat M$,
and the cross-moment matrices.
\end{proof}
The first bound separates errors in the factual residual second moment
from errors in the counterfactual--factual cross moment. Small eigenvalues
in the factual residual moment matrices amplify these errors through the
inverse. The second bound shows that excess prediction risk is at most
quadratic in the correction-matrix error.
The bound describes how errors in the supplied moment matrices affect the
correction and its risk. It does not show that factual data uniquely
determine $H$, or that an estimator of $H$ converges to its population value
as the sample grows. Under the shared-error model, ART
approximates $H=B+A_{ba}D_a$ through fitted geometry and calibration.

\Needspace{27\baselineskip}
\subsection{Exact diagnostic error decomposition}\label{app:proof-diagnostic}
\begin{lemma}[Exact diagnostic error decomposition]\label{lem:diagnostic-decomposition}
For fixed actions $a,b$, let the physical endpoints be
$Y_j=\mu_j+w_j\in\R^2$, with $w_b=A_{ba}w_a$ for
$A_{ba}\in\R^{2\times2}$. Let $\widehat\mu_j$ be the fitted endpoint
predictions and $Z_a$ the factual endpoint readout. Define prediction
errors $e_j=\mu_j-\widehat\mu_j$, readout error $\nu_a=Z_a-Y_a$, and
residuals
\[
 r_a=Z_a-\widehat\mu_a=e_a+w_a+\nu_a
 \qquad\text{and}\qquad t_b=Y_b-\widehat\mu_b=e_b+A_{ba}w_a.
\]
For any correction matrix $K_{ba}\in\R^{2\times2}$, the endpoint prediction is
$\widehat Y_b=\widehat\mu_b+K_{ba}r_a$. Define the prediction-error,
disturbance-transport, and readout-noise components by
\[
 \varepsilon_u=e_b-K_{ba}e_a,\qquad
 \varepsilon_v=(A_{ba}-K_{ba})w_a\qquad\text{and}\qquad
 \varepsilon_z=-K_{ba}\nu_a.
\]
With $\langle x,y\rangle=x^\top y$, the following identity holds pointwise:
\begin{equation}
 \norm{t_b-K_{ba}r_a}^2
 =\norm{\varepsilon_u}^2+\norm{\varepsilon_v}^2+\norm{\varepsilon_z}^2
 +2\langle\varepsilon_u,\varepsilon_v\rangle
 +2\langle\varepsilon_u,\varepsilon_z\rangle
 +2\langle\varepsilon_v,\varepsilon_z\rangle.
 \label{eq:proof-diagnostic-six-terms}
\end{equation}
It requires neither shared prediction error nor independence of the
components. It also holds after averaging over a finite sample, and after
taking expectations when the three components are square-integrable.
\end{lemma}
\begin{proof}
Write $K=K_{ba}$ and $A=A_{ba}$ within this proof. The readout definition
gives $Z_a=Y_a+\nu_a=\mu_a+w_a+\nu_a$. Substituting this expression
into $r_a=Z_a-\widehat\mu_a$, and using $w_b=Aw_a$, yields
\begin{equation}
 \begin{aligned}
 Y_b-\widehat Y_b
 &=Y_b-\widehat\mu_b-Kr_a=t_b-Kr_a
 =(\mu_b-\widehat\mu_b)+w_b
   -K\Bigl((\mu_a-\widehat\mu_a)+w_a+\nu_a\Bigr)\\
 &=e_b+Aw_a-K(e_a+w_a+\nu_a)
 =(e_b-Ke_a)+(A-K)w_a-K\nu_a
 =\varepsilon_u+\varepsilon_v+\varepsilon_z.
 \end{aligned}
 \label{eq:proof-diagnostic-residual}
\end{equation}
The squared Euclidean norm is the inner product of this sum with itself.
Distributing both factors gives three squared norms and six cross products:
\[
 \norm{\varepsilon_u+\varepsilon_v+\varepsilon_z}^2
 =\norm{\varepsilon_u}^2+\norm{\varepsilon_v}^2+\norm{\varepsilon_z}^2
       +\varepsilon_u^\top\varepsilon_v+\varepsilon_v^\top\varepsilon_u
       +\varepsilon_u^\top\varepsilon_z+\varepsilon_z^\top\varepsilon_u
       +\varepsilon_v^\top\varepsilon_z+\varepsilon_z^\top\varepsilon_v.
\]
Each cross product is a real scalar, so
$\varepsilon_p^\top\varepsilon_q=\varepsilon_q^\top\varepsilon_p$.
Combining each pair therefore gives twice the corresponding inner
product, proving Eq.~\eqref{eq:proof-diagnostic-six-terms} pointwise.
These steps hold for arbitrary component vectors, including cases with
$e_a\ne e_b$ or dependent components.

For a sample of $n\ge1$ evaluation events, use an additional index $i$
for the endpoint predictions and component errors in event $i$.
Summing the pointwise identity and dividing by $n$ gives
\[
 \begin{aligned}
 \frac1n\sum_{i=1}^n\norm{Y_{b,i}-\widehat Y_{b,i}}^2
 &=\frac1n\sum_{i=1}^n
   \Bigl(\norm{\varepsilon_{u,i}}^2+\norm{\varepsilon_{v,i}}^2
         +\norm{\varepsilon_{z,i}}^2\Bigr)\\
 &\quad+\frac2n\sum_{i=1}^n
   \Bigl(\langle\varepsilon_{u,i},\varepsilon_{v,i}\rangle
         +\langle\varepsilon_{u,i},\varepsilon_{z,i}\rangle
         +\langle\varepsilon_{v,i},\varepsilon_{z,i}\rangle\Bigr).
 \end{aligned}
\]
This is an exact finite-sample equality, regardless of dependence between
events or differences in their distributions.

Finally, suppose $\E\norm{\varepsilon_p}^2<\infty$ for
$p\in\{u,v,z\}$. The triangle inequality and the scalar
Cauchy--Schwarz inequality imply
\[
 \norm{Y_b-\widehat Y_b}^2
 \le\Bigl(\norm{\varepsilon_u}+\norm{\varepsilon_v}
                  +\norm{\varepsilon_z}\Bigr)^2
 \le3\Bigl(\norm{\varepsilon_u}^2+\norm{\varepsilon_v}^2
                  +\norm{\varepsilon_z}^2\Bigr),
\]
so the squared endpoint error is integrable. For any two component labels
$p,q\in\{u,v,z\}$, Cauchy--Schwarz also gives
\[
 \E\bigl|\langle\varepsilon_p,\varepsilon_q\rangle\bigr|
 \le\E\Bigl[\norm{\varepsilon_p}\norm{\varepsilon_q}\Bigr]
 \le\Bigl(\E\norm{\varepsilon_p}^2\Bigr)^{1/2}
      \Bigl(\E\norm{\varepsilon_q}^2\Bigr)^{1/2}<\infty.
\]
All six terms are thus integrable, and linearity of expectation yields
\[
 \E\norm{Y_b-\widehat Y_b}^2
 =\E\norm{\varepsilon_u}^2+\E\norm{\varepsilon_v}^2
   +\E\norm{\varepsilon_z}^2
       +2\E\langle\varepsilon_u,\varepsilon_v\rangle
       +2\E\langle\varepsilon_u,\varepsilon_z\rangle
       +2\E\langle\varepsilon_v,\varepsilon_z\rangle.
\]
The assumptions do not force any of the three cross moments to vanish.
\end{proof}
The subscripts $u,v,z$ are diagnostic labels, not the force, velocity, or
feature variables.
The component errors can reinforce or offset one another, so their
squared magnitudes alone do not determine total prediction error.
The three cross terms measure these interactions, and the evaluator
retains all six terms.
These quantities use simulator information only for error diagnosis after
factual-data fitting.

\clearpage
\section{Configurations, split ledger and planning}\label{app:configuration}\label{app:experiment}
This section gives the shared visual-study protocol underlying
Section~\ref{sec:experiment}. Appearance-specific changes are described in
Section~\ref{sec:followup}; the nonvisual residual experiment has its own
sampling design there.
\subsection{Physical simulator}\label{app:simulator}
The mechanism study uses the following simulator; the appearance study changes
the gain/rotation combination and temporal appearance as specified in
Section~\ref{sec:followup}.
Let $p,v\in\R^2$ denote initial position and velocity, $\kappa$ the drag
coefficient, and $h$ the transition duration (also the history-frame spacing).
Let $g(q)>0$ and $\theta(q)$ be the gain and angle laws, with $Q(q)=R(\theta(q))$.
For force $u$ and control $q$, the endpoint $Y$ and the velocity/force response
coefficients $c_v,c_p$ are
\begin{equation}
 Y=p+c_vv+c_pu+0.35c_p g(q)Q(q)\xi,\quad
 c_v=(1-e^{-\kappa h})/\kappa\quad\text{and}\quad c_p=(h-c_v)/\kappa,
 \label{eq:simulator}
\end{equation}
We use
$\kappa=0.3$, $h=0.5$, independent uniform $p,v,u$ on
$[-0.35,0.35]^2$, $[-0.3,0.3]^2$, $[-0.7,0.7]^2$, respectively,
and 33 equally spaced $q\in[-1,1]$. The disturbance $\xi$, sampled independently
of state and action, is uniform on a rescaled radius-two disk and
has covariance $\diag(1.5,0.5)$, or $I$ in the spherical control.
In \eqref{eq:structure}, $\mu_j=p+c_vv+c_pu_j$ and
$g_j=0.35c_p g(q_j)$, so endpoint disturbance covariance includes $(0.35c_p)^2$.
Rotation and spherical controls use
$\theta(q)=0.8q+0.3\sin(\pi q)$ and unit gain; additive uses constant
orientation and unit gain; positive gain uses constant orientation and
$g(q)=e^{0.3q}$. These simulator laws are used to generate and evaluate events.

\subsection{Shared neural models}
Two rendered frames provide the pre-action history. The current-frame
token includes the applied force coordinates $u_x,u_y$ and control $q$.
The previous action is unobserved, so its three input coordinates are set
to zero before normalization. The global classification (CLS) token and a $4\times4$
pooled patch grid supply 6,528 feature coordinates per image.
The frozen encoder is DINOv2-small \citep{dinov2}.
The renderer draws a disk of radius $0.04$ with a fixed horizontal
mark in the viewport $[-1.5,1.5]^2$. Each appearance independently samples
the disk's RGB channels as uniform integers from 70 to 189 and the
background's channels from 205 to 239. A faint background grid has a
uniform integer offset from 0 to 31 pixels, shared by its horizontal and
vertical lines, which are spaced 32 pixels apart on a $512\times512$
rendering grid. Lanczos downsampling produces the $128\times128$ RGB image.
Persistent appearance reuses these colors and the grid offset across an
event's frames; changing appearance resamples them as specified in
Section~\ref{sec:followup}. Image preprocessing resizes the
shorter edge to 256 with bicubic interpolation, center-crops $224\times224$,
rescales by $1/255$, and normalizes RGB by means $(.485,.456,.406)$ and standard
deviations $(.229,.224,.225)$. Sixteen spatially averaged 384-dimensional patch
tokens concatenate with the 384-dimensional CLS token, without method-specific
feature fitting.

Each predictor token concatenates image features and action coordinates.
For each coordinate, we estimate its mean and sample standard deviation
from the current-frame tokens in the predictor-training split. The same
normalization is applied to both history tokens, with standard deviations
floored at $10^{-4}$.
The prediction target is the future feature vector minus the current
feature vector. We divide this displacement by one scalar: the square root
of its mean coordinate-wise sample variance, floored at $10^{-4}$.
We do not subtract the displacement's mean. At inference, we multiply the
network output by this same scalar and add it to the current feature vector.
The predictor has two Transformer blocks of width 1024, each with four
attention heads and a width-1024 GELU multilayer perceptron. Layer
normalization precedes each attention and multilayer-perceptron sublayer.
Linear projections include biases, and dropout is zero. Sinusoidal position
embeddings alternate sine and cosine coordinates; the current token has
position index zero and the previous token has index one.
The readout has three 1024-wide ReLU hidden layers, a linear two-coordinate
output, and zero dropout. Its feature inputs and endpoint labels are
normalized coordinate-wise using means and population standard deviations
from its training data, again with a $10^{-4}$ scale floor. Output
normalization is inverted to return positions in physical coordinates.
Table~\ref{tab:training-hyperparameters} lists the training schedules and
optimizer settings for the predictor and physical readout.

\begin{table}[!htb]\centering\small
\begin{tabular}{lrr}\toprule
Setting & Predictor & Physical readout\\\midrule
Updates & 20,000 & 30,000\\
Batch size & 256 & 256\\
Initial learning rate & $3\times10^{-4}$ & $3\times10^{-4}$\\
AdamW weight decay & 0.3 & $10^{-4}$\\
Validation interval & 100 & 500\\\bottomrule
\end{tabular}
\vspace{-0.1cm}
\caption{Predictor and readout training hyperparameters. Both models use coordinate-averaged
MSE in normalized coordinates, AdamW moment-decay rates
$(\beta_1,\beta_2)=(.9,.999)$ and denominator stabilizer $\epsilon_{\rm Adam}=10^{-8}$,
all-parameter weight decay, gradient-norm clipping at 10, and cosine decay to
zero over the allotted updates, without warmup.}\label{tab:training-hyperparameters}
\end{table}

Neural fitting and extracted features use single precision; residual-map
fitting and physical evaluation use double precision. Training uses
deterministic operations and seeded shuffled samples.
The weights with the lowest scheduled validation mean squared error (MSE) are selected, with
ties favoring the earlier training update. Both neural models in all
thirty mechanism-study datasets complete the full training schedules.

\subsection{Event roles and effective validation sizes}
Both visual studies share the split sizes and event roles below. The
balanced validation counts and selected-checkpoint range in this subsection
describe the thirty-dataset mechanism study.
Each dataset has 15,776 predictor-training, 4,224 covariance-training (128 per
$q$), 5,000 validation, and 2,048 test events. The first 5,000 predictor-training
endpoints provide physical readout labels. Four disjoint validation roles
contain 500 readout-selection, 500 bias/noise-calibration, 2,000
predictor-selection, and 2,000 covariance-selection events. All major splits
and validation roles are disjoint. Residuals from different events are
computed using the same fitted predictor, readout, and calibration.
Balanced covariance validation retains the first $n$ events
per action, with $n=37$--$49$ across datasets.
Table~\ref{tab:covariance-retention} gives the retained per-action counts
and discarded event totals for each fitted dataset. Each run completes
20,000 predictor and 30,000 readout updates; factual validation selects
predictor checkpoints at updates 400--600. All thirty prespecified
evaluation datasets are included; model development used separate datasets.

All 15,776 predictor-training events also fit the auxiliary decoded-state
regression. Within validation, only readout selection and bias/noise
calibration receive physical labels for fitting or selection.
The remaining physical labels and simulator variables are evaluation-only.
Covariance-training events do not train any neural or auxiliary component.

\begin{table}[!htb]\centering\small
\begin{tabular}{p{.35\linewidth}p{.55\linewidth}}\toprule
Seed range & Retained $n$ per action, in increasing seed order; discarded total\\\midrule
Rotation 61000--61009 & $46,47,39,46,46,47,49,45,47,45$;\newline $482,449,713,482,482,449,383,515,449,515$.\\
Additive 62000--62009 & $47,41,37,40,49,46,45,46,49,46$;\newline $449,647,779,680,383,482,515,482,383,482$.\\
Gain 63000--63004 & $48,42,44,47,43$; $416,614,548,449,581$.\\
Spherical hidden rotation 64000--64004 & $44,39,43,47,44$; $548,713,581,449,548$.\\\bottomrule
\end{tabular}
\vspace{-0.1cm}
\caption{Covariance-model selection uses $n$ events at each of the 33
controls, for $33n$ factual validation events in total. The remaining
$2000-33n$ events are discarded. Retention follows the original event order
within each control and depends only on action counts, not residual values.}\label{tab:covariance-retention}
\end{table}

\subsection{Alternative actions and planning}
For $q$-only and joint interventions, sixteen distinct target grid indices are
sampled uniformly without replacement from the 32 indices other than the
factual one. Independent forces are uniform on $[-.7,.7]^2$ for joint and
$u$-only queries; the latter retain factual $q$, while $q$-only queries retain
factual force. Candidate ordering is fixed within each event and shared
across methods. Force draws are continuous,
so equality with the factual force has probability zero. Target indices and alternative forces use independent
random streams.

Planning uses the same sixteen joint candidates, indexed by $k$.
Draw an independent goal-generating force
$U_g\sim\mathrm{Unif}([-.7,.7]^2)$, where $\mathrm{Unif}$
denotes the uniform distribution, and set the goal $y_{\rm goal}=p+c_vv+c_pU_g$.
For true and predicted candidate endpoints $Y_k,\widehat Y_k$, each rule selects
\[
 \widehat k=\arg\min_{k=1,\ldots,16}\norm{\widehat Y_k-y_{\rm goal}}^2,
\]
with ties resolved by the first index in the predefined candidate ordering.
Evaluation records realized distance $\norm{Y_{\widehat k}-y_{\rm goal}}$,
success when that distance is at most $.05$, and regret
\[
 \norm{Y_{\widehat k}-y_{\rm goal}}^2-\min_k\norm{Y_k-y_{\rm goal}}^2.
\]
Events receive equal weight; equal test sizes make pooled and equal-dataset
averages coincide. The realized oracle knows the shared realized disturbance
and every candidate outcome. The separate uninformed oracle knows physical
state and mechanism but not the realized disturbance or factual endpoint.
Writing $\mu_k,w_k$ for candidate $k$'s noiseless endpoint and disturbance,
it minimizes $\norm{\mu_k-y_{\rm goal}}^2+\tr\Cov(w_k)$.
These planning outcomes describe choices among the sixteen sampled
candidates.
% BEGIN INLINED: numerical_conventions.tex
\subsection{Statistical inference}\label{app:inference}
The paired hierarchical bootstrap resamples fitted datasets and then
whole test events within those datasets. All alternatives of a sampled
event are kept together, and the same resampling weights are used for
every compared method. Each replicate recomputes each method's NMSE as
summed squared error divided by summed disturbance variance, then forms
the paired method difference. Rotation and additive
primary analyses use two streams of 100,000 replicates; the positive-gain, spherical, and secondary mechanism-study analyses use
50,000. The appearance study uses two 100,000-replicate streams for each
primary comparison and paired appearance contrast, as specified in
Section~\ref{sec:followup}. Independent bootstrap streams assess the Monte
Carlo stability of the estimated intervals.
The reported CWM-minus-ART intervals use the prespecified twelve-comparison
Bonferroni adjustment within each mechanism-study mechanism or
appearance-study setting, metric, and intervention condition. The nominal
two-sided adjusted percentile intervals use
quantile probabilities $0.0020833$ and $0.9979167$ with linear interpolation.

\clearpage
\section{ART, CWM, and component ablations}\label{app:comparators}
Within each visual dataset, ART, after-readout CWM, and the listed
ART residual-map ablations predict
$\widehat\mu_b+K_{ba}(Z_a-\widehat\mu_a)$, using the same fitted predictor
and physical readout. CWM after readout uses $K_{ba}=I$, matching
Eq.~(7) of \cite{cwm}; ART uses the selected, calibrated, and guarded
map in Section~\ref{sec:method}. Table~\ref{tab:dictionary} defines the three
ablations used in both visual studies. The mechanism-study analysis
extends these comparisons to nine component ablations and data
budgets. The three ablations below change ART
components while retaining the common fitting data and queries.
Ablation point estimates are descriptive and use the same fitted models.
\begin{table}[!htb]\centering\small
\begin{tabular}{p{.34\linewidth}p{.59\linewidth}}\toprule
Rule & Definition\\\midrule
ART & Select covariance geometry by factual validation, calibrate the residual map, and apply fallback on flagged query paths.\\
CWM & Reuse the factual residual with $K_{ba}=I$.\\
ART without guard & Use the selected calibrated map without path fallback.\\
ART with fixed full geometry & Use the degree-$(5,5)$ candidate without model selection; retain calibration and switch to degree $(5,0)$ on flagged query paths.\\
ART without map calibration & Use $K_{ba}=\widehat A_{ba}$ from the selected geometry, including fallback. Fitting that geometry still subtracts the prediction/readout covariance proxies from factual residual covariances.\\\bottomrule
\end{tabular}
\vspace{-0.1cm}
\caption{The two compared methods and three ART component ablations.}\label{tab:dictionary}
\end{table}

% BEGIN ADDITIONAL ABLATIONS V8

\begin{figure}[!tp]\centering
	\includegraphics[width=\linewidth]{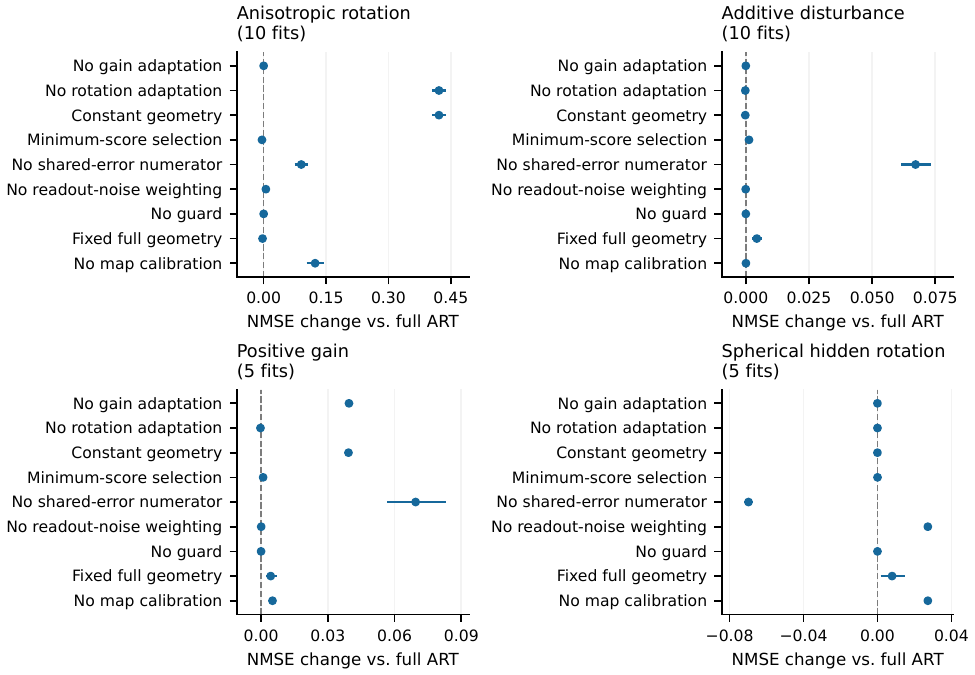}
	\vspace{-0.4cm}
	\caption{ART component ablations on primary $q$-only queries. Points are
		pooled ablation-minus-ART NMSE; positive values favor full ART. Lines are
		pointwise 95\% paired dataset-bootstrap intervals from 5,000 resamples,
		without multiplicity adjustment. All nine component variants and all four
		mechanisms are shown, with separate horizontal scales. The test sets are
		reused, so these comparisons are exploratory.}
	\label{fig:component-effects-v8}\end{figure}

This section provides the full results underlying ``Components and factual
data'' in Section~\ref{sec:experiment}. Figure~\ref{fig:components-compact}
shows five component contrasts in the main text;
Figure~\ref{fig:component-effects-v8} below retains all nine.
CWM varies the correction interface, encoder, factual fitting data, and
observation history to distinguish sources of counterfactual accuracy
\citep[Section~4.2 and Appendix~B.4]{cwm}. Following its matched-comparison
principle, we isolate ART's residual-adaptation components while holding the
neural predictor, readout, observations, and queries fixed. These experiments
reuse the thirty fitted datasets and test sets from the mechanism study. They are exploratory diagnostics performed after its primary
evaluation. The data-budget experiment varies
residual-fitting data while keeping neural-training data fixed.

The geometry ablations restrict factual one-standard-error selection to
zero gain degree, zero rotation degree, or constant geometry. Minimum-score
selection retains the same sixteen candidates and guard but removes the
one-standard-error preference. The shared-error ablation removes $B$ only
from the numerator of the final map; the readout-weighting ablation removes
$N$ only from its denominator. Both retain the fitted geometry, source
disturbance covariance, empirical guard, covariance nuisance subtraction,
and the source-action eigenvalue floor of the full-budget fit. Thus these are distinct from removing all
map calibration. Guard, fixed-full-geometry, and map-calibration
ablations are included as controls.

Covariance-training budgets $n_{\rm tr}$ are 16, 32, and 64 events per action, against the
full budget of 128. Validation budgets $n$ are 8, 16, and 32 events per action,
against the full-budget balanced counts of 37--49. Within each action,
events are randomly ordered once per sweep; taking progressively longer
prefixes ensures that every smaller subset is contained in the larger ones.
Covariance validation stays fixed during the training-budget sweep, and
covariance training stays fixed during the validation-budget sweep.
Each reduced-data variant refits covariance
correction, all candidates, selection, and the 100-resample guard with $L=2$.
Each dataset's variant maps are fitted before test evaluation.
Full-budget ART and CWM reproduce their predictions from the mechanism study. There are
17 conditions (ART, CWM, nine component ablations, and six reduced-data
conditions), 30 fitted datasets, and three query types, giving 1,530
dataset/condition/query evaluations. Tables~\ref{tab:ablation-primary},
\ref{tab:ablation-joint}, and~\ref{tab:ablation-u-only} report pooled
physical NMSEs for $q$-only, joint $(u,q)$, and $u$-only queries, respectively.

\paragraph{Component effects.}
For primary rotation queries, removing rotation increases NMSE from 0.34188
to 0.76342; removing gain in the gain setting increases it from 0.07849 to
0.11801. These matched deletions support the corresponding geometric
components. Removing the shared-error numerator worsens rotation, additive,
and gain NMSE, but improves the spherical control from 0.76276 to 0.69298.
Removing readout weighting raises rotation NMSE to 0.34721 and spherical NMSE to
0.79002. Minimum-score selection slightly improves the rotation point
estimate to 0.33783 while worsening additive and gain performance.
Figure~\ref{fig:component-effects-v8} displays all nine component contrasts,
including the unchanged errors when the guard is removed and
the spherical control's improvement when the shared-error
numerator is removed.

\paragraph{Factual sample requirements.}
Figure~\ref{fig:ablation-budget-v8} in the main text summarizes the
covariance-training sweep.
Reducing covariance-training events per action to 64, 32, and 16 raises
rotation NMSE to 0.46149, 0.75720, and 0.76665, respectively. This is a
property of the complete refitted procedure, including its guard and model
selection. The gain and additive controls do not show a monotone benefit
from increasing this budget. With eight validation events per action,
rotation NMSE is 0.38651, compared with 0.34188 at the full data budget.
Each fitted dataset contributes one nested sequence of subsets per budget
sweep. The results therefore describe sensitivity for those sampled
subsets, rather than averaging over repeated subset draws within a dataset.
\begingroup\small\setlength{\LTcapwidth}{\linewidth}
\begin{longtable}{lrrrr}
\toprule
Condition & Rotation & Additive & Gain & Spherical\\\midrule\endfirsthead
\toprule
Condition & Rotation & Additive & Gain & Spherical\\\midrule\endhead
\bottomrule
\noalign{\vspace{3pt}}
\caption[]{Continued on next page.}\\
\endfoot
\endlastfoot
ART & 0.34188 & 0.06087 & 0.07849 & 0.76276\\
CWM & 0.79287 & 0.06059 & 0.11920 & 0.79002\\
ART without gain adaptation & 0.34187 & 0.06086 & 0.11801 & 0.76276\\
ART without rotation adaptation & 0.76342 & 0.06067 & 0.07823 & 0.76276\\
ART with constant geometry & 0.76338 & 0.06065 & 0.11777 & 0.76276\\
ART with minimum-score selection & \textbf{0.33783} & 0.06212 & 0.07941 & 0.76280\\
ART without shared-error numerator & 0.43235 & 0.12806 & 0.14796 & \textbf{0.69298}\\
ART without readout-noise weighting & 0.34721 & 0.06082 & 0.07855 & 0.79002\\
ART without guard & 0.34188 & 0.06087 & 0.07849 & 0.76276\\
ART with fixed full geometry & 0.33915 & 0.06523 & 0.08283 & 0.77068\\
ART without map calibration & 0.46562 & 0.06092 & 0.08363 & 0.79002\\
ART, covariance training $n_{\rm tr}=16$ & 0.76665 & \textbf{0.06054} & 0.07805 & 0.76193\\
ART, covariance training $n_{\rm tr}=32$ & 0.75720 & 0.06062 & \textbf{0.07763} & 0.76243\\
ART, covariance training $n_{\rm tr}=64$ & 0.46149 & 0.06067 & 0.07798 & 0.76304\\
ART, covariance validation $n=8$ & 0.38651 & 0.06107 & 0.07828 & 0.76280\\
ART, covariance validation $n=16$ & 0.34868 & 0.06106 & 0.07826 & 0.76277\\
ART, covariance validation $n=32$ & 0.34181 & 0.06146 & 0.08686 & 0.76276\\*
\bottomrule
\noalign{\vspace{3pt}}
\caption{Primary $q$-only pooled physical NMSEs for the exploratory ART ablations. Lower is better. Bold marks column minima, including ties at the displayed precision. The mechanisms contain 10, 10, 5, and 5 independently fitted datasets, respectively.\label{tab:ablation-primary}}\\
\end{longtable}\endgroup
\begingroup\small\setlength{\LTcapwidth}{\linewidth}
\begin{longtable}{lrrrr}
\toprule
Condition & Rotation & Additive & Gain & Spherical\\\midrule\endfirsthead
\toprule
Condition & Rotation & Additive & Gain & Spherical\\\midrule\endhead
\bottomrule
\noalign{\vspace{3pt}}
\caption[]{Continued on next page.}\\
\endfoot
\endlastfoot
ART & 0.39736 & 0.14546 & 0.15425 & 0.83663\\
CWM & 0.87292 & 0.14890 & 0.19785 & 0.86649\\
ART without gain adaptation & 0.39735 & 0.14544 & 0.19322 & 0.83663\\
ART without rotation adaptation & 0.84046 & 0.14531 & 0.15400 & 0.83663\\
ART with constant geometry & 0.84042 & \textbf{0.14529} & 0.19301 & 0.83663\\
ART with minimum-score selection & \textbf{0.39308} & 0.14663 & 0.15513 & 0.83668\\
ART without shared-error numerator & 0.47308 & 0.19642 & 0.20782 & \textbf{0.75540}\\
ART without readout-noise weighting & 0.40508 & 0.14909 & 0.15803 & 0.86649\\
ART without guard & 0.39736 & 0.14546 & 0.15425 & 0.83663\\
ART with fixed full geometry & 0.39402 & 0.14966 & 0.15847 & 0.84443\\
ART without map calibration & 0.51781 & 0.14918 & 0.16413 & 0.86649\\
ART, covariance training $n_{\rm tr}=16$ & 0.84404 & 0.14539 & 0.15466 & 0.83571\\
ART, covariance training $n_{\rm tr}=32$ & 0.83370 & 0.14533 & \textbf{0.15363} & 0.83625\\
ART, covariance training $n_{\rm tr}=64$ & 0.52430 & \textbf{0.14529} & 0.15368 & 0.83692\\
ART, covariance validation $n=8$ & 0.44530 & 0.14569 & 0.15405 & 0.83668\\
ART, covariance validation $n=16$ & 0.40430 & 0.14571 & 0.15403 & 0.83666\\
ART, covariance validation $n=32$ & 0.39732 & 0.14605 & 0.16229 & 0.83663\\*
\bottomrule
\noalign{\vspace{3pt}}
\caption{Joint $(u,q)$ pooled physical NMSEs for the exploratory ART ablations. Lower is better. Bold marks column minima, including ties at the displayed precision. The mechanisms contain 10, 10, 5, and 5 independently fitted datasets, respectively.\label{tab:ablation-joint}}\\
\end{longtable}\endgroup
\begingroup\small\setlength{\LTcapwidth}{\linewidth}
\begin{longtable}{lrrrr}
\toprule
Condition & Rotation & Additive & Gain & Spherical\\\midrule\endfirsthead
\toprule
Condition & Rotation & Additive & Gain & Spherical\\\midrule\endhead
\bottomrule
\noalign{\vspace{3pt}}
\caption[]{Continued on next page.}\\
\endfoot
\endlastfoot
ART & 0.13861 & \textbf{0.14483} & 0.13097 & \textbf{0.13082}\\
CWM & 0.14193 & 0.14843 & 0.13402 & 0.13326\\
ART without gain adaptation & 0.13861 & \textbf{0.14483} & 0.13114 & \textbf{0.13082}\\
ART without rotation adaptation & 0.13898 & \textbf{0.14483} & 0.13097 & \textbf{0.13082}\\
ART with constant geometry & 0.13898 & \textbf{0.14483} & 0.13115 & \textbf{0.13082}\\
ART with minimum-score selection & 0.13861 & 0.14484 & 0.13097 & \textbf{0.13082}\\
ART without shared-error numerator & 0.18430 & 0.19588 & 0.18640 & 0.17065\\
ART without readout-noise weighting & 0.14193 & 0.14843 & 0.13402 & 0.13326\\
ART without guard & 0.13861 & \textbf{0.14483} & 0.13097 & \textbf{0.13082}\\
ART with fixed full geometry & 0.13861 & 0.14484 & 0.13097 & 0.13083\\
ART without map calibration & 0.14193 & 0.14843 & 0.13402 & 0.13326\\
ART, covariance training $n_{\rm tr}=16$ & 0.13888 & 0.14493 & 0.13116 & 0.13083\\
ART, covariance training $n_{\rm tr}=32$ & 0.13863 & 0.14487 & \textbf{0.13096} & \textbf{0.13082}\\
ART, covariance training $n_{\rm tr}=64$ & \textbf{0.13859} & 0.14484 & 0.13097 & \textbf{0.13082}\\
ART, covariance validation $n=8$ & 0.13866 & \textbf{0.14483} & 0.13097 & 0.13083\\
ART, covariance validation $n=16$ & 0.13862 & \textbf{0.14483} & 0.13097 & \textbf{0.13082}\\
ART, covariance validation $n=32$ & 0.13861 & \textbf{0.14483} & 0.13103 & \textbf{0.13082}\\*
\bottomrule
\noalign{\vspace{3pt}}
\caption{$u$-only pooled physical NMSEs for the exploratory ART ablations. Lower is better. Bold marks column minima, including ties at the displayed precision. The mechanisms contain 10, 10, 5, and 5 independently fitted datasets, respectively.\label{tab:ablation-u-only}}\\
\end{longtable}\endgroup

\paragraph{Joint and force-only queries.}
Tables~\ref{tab:ablation-joint} and~\ref{tab:ablation-u-only} show how the
component effects depend on which control changes. For joint queries,
removing rotation raises rotation-mechanism NMSE from 0.39736 to 0.84046,
and removing gain raises gain-mechanism NMSE from 0.15425 to 0.19322.
Geometry ablations differ little under $u$-only queries, where $q$ and
hence the physical disturbance geometry remain fixed. Removing the
shared-error numerator nevertheless increases all four $u$-only errors,
showing that residual calibration remains useful in this setting.

\begin{figure}[!tp]\centering
\includegraphics[width=\linewidth]{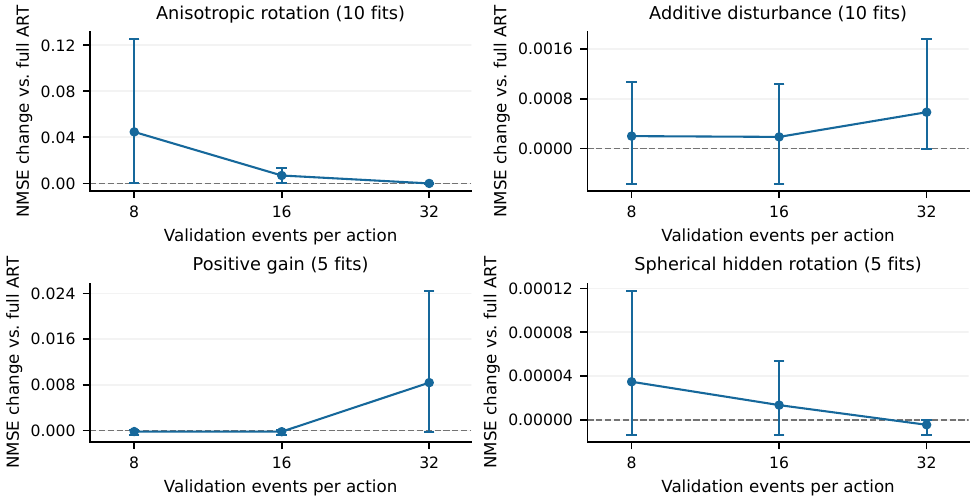}
\vspace{-0.4cm}
\caption{ART validation-budget sensitivity in all four mechanisms. Points
show reduced-budget minus full-budget pooled NMSE; positive values indicate
higher error after reducing validation data. Bars are pointwise 95\% paired
dataset-bootstrap intervals without multiplicity adjustment. Covariance
training data and neural fits stay fixed; the full selection procedure is
refitted for each subset. The dashed line is full-budget ART. Vertical
scales differ, and connecting lines only guide the eye.}
\label{fig:validation-budget-v8}\end{figure}

\paragraph{Validation sensitivity.}
Figure~\ref{fig:validation-budget-v8} separates validation-data sensitivity
from the covariance-training sweep in Figure~\ref{fig:ablation-budget-v8}.
The largest observed rotation penalty occurs at eight validation events per
action. In the gain setting, the 32-event variant has NMSE 0.08686 versus
0.07849 at the full budget, despite the smaller point estimates at eight
and sixteen events. Selection and refitting can therefore produce a
nonmonotone response within these nested subsets. The zero reference uses
each dataset's full-budget balanced validation count of 37--49 events per
action.

\paragraph{Paired uncertainty.}
For each mechanism and query type, 5,000 paired bootstrap samples resample
whole fitted datasets and recompute the ratio of summed squared endpoint
errors to summed true counterfactual disturbance covariance traces.
Table~\ref{tab:ablation-paired-contrasts} reports ablation-minus-ART
NMSE, with positive differences favoring full ART. They are pointwise 95\%
percentile intervals, without multiplicity adjustment, on reused test sets.
They describe variation across fitted datasets.
For rotation, the intervals for removing rotation and for both reduced
training budgets lie entirely above zero. The minimum-score selection
interval spans zero, so its small rotation point-estimate advantage is
uncertain across fitted datasets. Removing the shared-error numerator has
opposite effects in rotation and the spherical control, with intervals
above and below zero, respectively.
\begingroup\small
\begin{longtable}{llrr}\toprule
Mechanism & ART ablation & Difference & Pointwise 95\% interval\\\midrule
Rotation & without rotation adaptation & 0.42154 & [0.40566, 0.43913]\\
Gain & without gain adaptation & 0.03952 & [0.03879, 0.04025]\\
Rotation & without shared-error numerator & 0.09046 & [0.07433, 0.10592]\\
Spherical & without shared-error numerator & -0.06978 & [-0.07211, -0.06732]\\
Rotation & with minimum-score selection & -0.00405 & [-0.01045, 0.00043]\\
Additive & with minimum-score selection & 0.00125 & [0.00036, 0.00264]\\
Gain & with minimum-score selection & 0.00092 & [0.00032, 0.00168]\\
Rotation & ART, covariance training $n_{\rm tr}=64$ & 0.11961 & [0.06474, 0.17239]\\
Rotation & ART, covariance training $n_{\rm tr}=16$ & 0.42477 & [0.40712, 0.44323]\\*
\bottomrule
\noalign{\vspace{3pt}}
\caption{Selected primary paired contrasts explaining the component and sample-budget findings. Differences are ablation-minus-ART NMSE: larger values favor full ART, while negative values favor the ablation. All 17 conditions appear in the preceding tables.\label{tab:ablation-paired-contrasts}}\\
\end{longtable}\endgroup

\clearpage
\section{Disturbance-mechanism study: complete results and diagnostics}\label{app:results}
\begin{figure}[!tp]
\centering\includegraphics[width=0.75\linewidth]{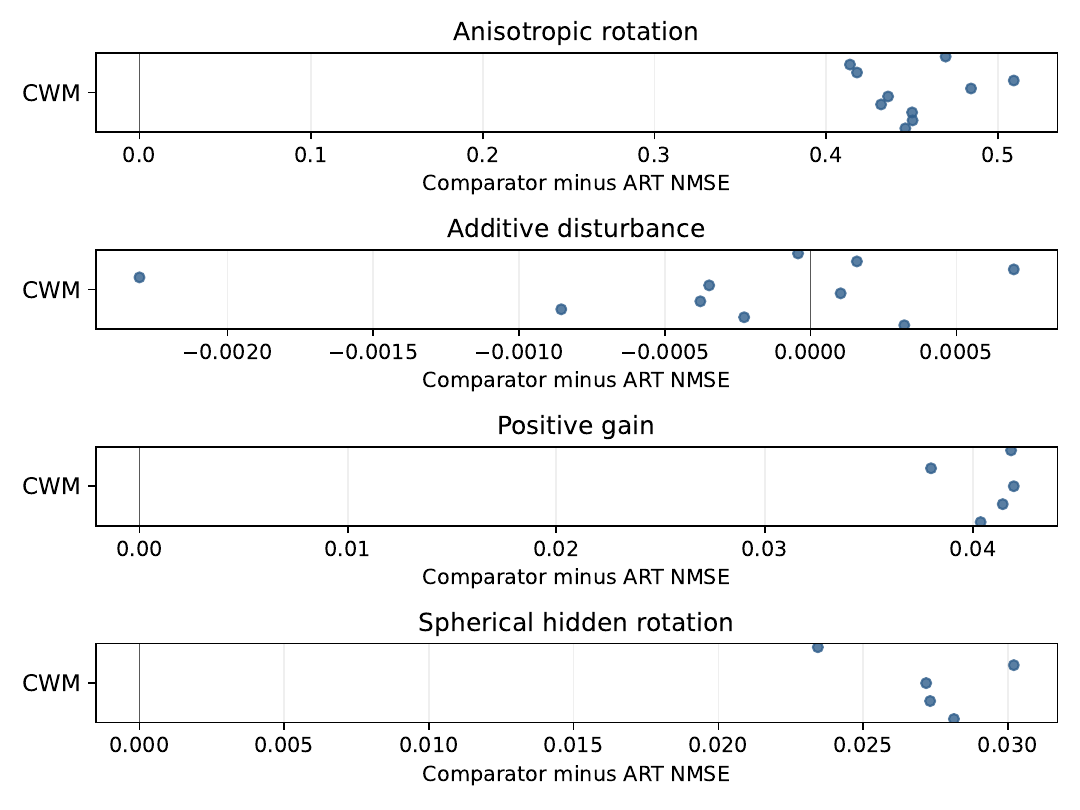}
\vspace{-0.4cm}
\caption{Paired dataset-level primary effects for CWM versus ART.
Positive CWM-minus-ART NMSE favors ART. Each dot
is one independently fitted dataset; vertical displacement separates dots
for readability. Horizontal scales differ. The dots show how the
method difference varies across independently fitted datasets.}
\label{fig:paired-effects}
\vspace{0.2cm}
\end{figure}

This section expands the thirty-dataset mechanism study summarized in
Section~\ref{sec:experiment} and Table~\ref{tab:current-primary}, with primary
and secondary prediction results, component ablations, diagnostics, and
descriptive planning outcomes.
Throughout these tables, $\Delta$ denotes CWM-minus-ART NMSE;
positive values favor ART. Figure~\ref{fig:paired-effects} summarizes the
paired dataset-level effects. This evaluation contrast is distinct from the
factual score differences $\Delta_{ji}^{(c)}$ used for selection.
% BEGIN INLINED: current_appendix.tex

\subsection{Primary prediction errors and paired comparisons}\label{app:primary-comparisons}
Table~\ref{tab:mechanism-primary} summarizes pooled physical NMSE for ART,
CWM, and three component ablations on the primary $q$-only queries.
Values pool datasets, test events, and alternative actions within each mechanism.
\Needspace{5\baselineskip}\begingroup\small\setlength{\LTcapwidth}{\linewidth}
\begin{longtable}{>{\raggedright\arraybackslash}p{.40\linewidth}rrrr}\toprule
Method & \shortstack{Anisotropic\\rotation} & Additive & Gain & \shortstack{Spherical hidden\\rotation}\\\midrule\endfirsthead
\toprule
Method & \shortstack{Anisotropic\\rotation} & Additive & Gain & \shortstack{Spherical hidden\\rotation}\\\midrule\endhead
\bottomrule
\noalign{\vspace{3pt}}
\caption[]{Continued on next page.}\\
\endfoot
\endlastfoot
ART & 0.34188 & 0.060872 & \textbf{0.07849} & \textbf{0.76276}\\
CWM after readout & 0.79287 & \textbf{0.060585} & 0.1192 & 0.79002\\
\midrule
ART with fixed full geometry & \textbf{0.33915} & 0.065231 & 0.082832 & 0.77068\\
ART without map calibration & 0.46562 & 0.060918 & 0.083626 & 0.79002\\
ART without guard & 0.34188 & 0.060872 & \textbf{0.07849} & \textbf{0.76276}\\*
\bottomrule
\noalign{\vspace{3pt}}
\caption{Pooled physical NMSE for the mechanism study's primary $q$-only queries. Lower is better. Bold marks the minimum among the listed methods in each column, including ties. Ablation estimates are descriptive. Method definitions appear in Section~\ref{app:comparators}.\label{tab:mechanism-primary}}\\
\end{longtable}\endgroup
Table~\ref{tab:primary-family} reports the corresponding CWM-minus-ART
NMSE differences, with positive values favoring ART. Nominal
Bonferroni-adjusted percentile bootstrap intervals apply separately to each
prespecified twelve-comparison family, metric, mechanism and condition.
The intervals lie above zero for rotation, gain, and spherical hidden
rotation, while the additive interval spans zero. Removing the guard leaves
all four point estimates in Table~\ref{tab:mechanism-primary} unchanged.
The table reports intervals from the first bootstrap run. For rotation
and additive disturbance, repeating the bootstrap with independent random
resampling of the same fitted datasets and test events checks interval
stability: the rotation interval remains above zero and the additive
interval still spans zero. Point estimates are computed from the original
data and are unchanged by this repeat calculation.
\Needspace{5\baselineskip}\begingroup\small\setlength{\LTcapwidth}{\linewidth}
\begin{longtable}{>{\raggedright\arraybackslash}p{.36\linewidth}rr}\toprule
Mechanism & CWM $-$ ART & Adjusted 95\% interval\\\midrule\endfirsthead
\toprule
Mechanism & CWM $-$ ART & Adjusted 95\% interval\\\midrule\endhead
\bottomrule
\noalign{\vspace{3pt}}
\caption[]{Continued on next page.}\\
\endfoot
\endlastfoot
Anisotropic rotation & 0.45099 & [0.42377, 0.48089]\\
Additive disturbance & -0.00028736 & [-0.00118, 0.00042318]\\
Positive gain & 0.040708 & [0.037648, 0.043485]\\
Spherical hidden rotation & 0.027255 & [0.024093, 0.029929]\\*
\bottomrule
\noalign{\vspace{3pt}}
\caption{Primary $q$-only NMSE differences between CWM after readout and ART. Larger positive differences indicate a greater ART advantage. Intervals are from the first bootstrap run and retain the prespecified twelve-comparison Bonferroni adjustment.\label{tab:primary-family}}\\
\end{longtable}\endgroup
\Needspace{5\baselineskip}

\subsection{Secondary conditions and factual selection}
Table~\ref{tab:mechanism-secondary} extends the comparison to joint
$(u,q)$ interventions and force-only interventions, which hold $q$ fixed.
ART has lower NMSE in all eight comparisons, and every adjusted
CWM-minus-ART interval lies above zero. The largest absolute reduction
occurs under joint interventions in the rotation mechanism. Force-only
improvements are smaller, consistent with retaining the factual
disturbance gain and orientation when $q$ is unchanged.

\Needspace{5\baselineskip}\begingroup\small\setlength{\LTcapwidth}{\linewidth}
\begin{longtable}{p{.34\linewidth}rrr}\toprule
Regime / condition & CWM & ART & $\Delta$ CWM interval\\\midrule\endfirsthead
\toprule
Regime / condition & CWM & ART & $\Delta$ CWM interval\\\midrule\endhead
\bottomrule
\noalign{\vspace{3pt}}
\caption[]{Continued on next page.}\\
\endfoot
\endlastfoot
Anisotropic rotation / joint & 0.87292 & \textbf{0.39736} & [0.44934, 0.50515]\\
Anisotropic rotation / u only & 0.14193 & \textbf{0.13861} & [0.0027201, 0.004013]\\
Additive disturbance / joint & 0.1489 & \textbf{0.14546} & [0.0023085, 0.0044161]\\
Additive disturbance / u only & 0.14843 & \textbf{0.14483} & [0.0028187, 0.0044169]\\
Positive gain / joint & 0.19785 & \textbf{0.15425} & [0.039979, 0.047108]\\
Positive gain / u only & 0.13402 & \textbf{0.13097} & [0.0020232, 0.0041939]\\
Spherical hidden rotation / joint & 0.86649 & \textbf{0.83663} & [0.026528, 0.032504]\\
Spherical hidden rotation / u only & 0.13326 & \textbf{0.13082} & [0.0013885, 0.0034378]\\*
\bottomrule
\noalign{\vspace{3pt}}
\caption{Secondary pooled physical NMSE and nominal adjusted bootstrap intervals. Lower NMSE is better, and bold marks the lower method value in each row. Positive CWM-minus-ART differences favor ART. The intervals use the prespecified twelve-comparison adjustment separately for each mechanism and condition.\label{tab:mechanism-secondary}}\\
\end{longtable}\endgroup
Table~\ref{tab:mechanism-branches} records which covariance families were
selected using factual validation. All ten rotation datasets select a
rotation-containing family, nine of ten additive datasets select constant
covariance, and all five gain datasets select a gain-containing family.
The spherical control selects constant covariance in four fits and gain
alone in one, consistent with its covariance providing no rotation signal.
Fallback is unused in all four mechanisms.
\begin{table}[H]
\centering\small
\begin{tabular}{p{.26\linewidth}rrrrr}\toprule
Regime & \shortstack{Constant\\covariance} & Gain & Rotation & Combined & \shortstack{ART\\fallback}\\\midrule
Anisotropic rotation & 0 & 0 & 9 & 1 & 0\\
Additive disturbance & 9 & 0 & 0 & 1 & 0\\
Positive gain & 0 & 4 & 0 & 1 & 0\\
Spherical hidden rotation & 4 & 1 & 0 & 0 & 0\\
\bottomrule
\end{tabular}
\vspace{-0.1cm}
\normalsize
\caption{Counts of independently fitted datasets selecting each covariance family using factual validation. Constant covariance means $d_g=d_r=0$, not $K=I$. The final column is the fraction of supported query pairs using fallback.}
\label{tab:mechanism-branches}
\end{table}
\Needspace{5\baselineskip}

\subsection{Physical prediction and error diagnostics}
For the pooled true endpoint mean $\bar Y$ within each mechanism and condition,
the coefficient of determination is
\[
 R^2=1-\frac{\sum_{s,i,k}\norm{\widehat Y_{sik}-Y_{sik}}^2}
 {\sum_{s,i,k}\norm{Y_{sik}-\bar Y}^2}.
\]
Table~\ref{tab:mechanism-r2} gives the same method ranking as primary NMSE:
ART improves on CWM in rotation, gain, and spherical hidden rotation,
while the additive scores are nearly identical and slightly favor CWM.
The values are close to one because this normalization includes variation
in the noiseless endpoint as well as disturbance variation.
\Needspace{5\baselineskip}\begingroup\small\setlength{\LTcapwidth}{\linewidth}
\begin{longtable}{p{.27\linewidth}rr}\toprule
Regime & CWM & ART\\\midrule\endfirsthead
\toprule
Regime & CWM & ART\\\midrule\endhead
\bottomrule
\noalign{\vspace{3pt}}
\caption[]{Continued on next page.}\\
\endfoot
\endlastfoot
Anisotropic rotation & 0.97313 & \textbf{0.98841}\\
Additive disturbance & \textbf{0.99795} & 0.99794\\
Positive gain & 0.99572 & \textbf{0.99718}\\
Spherical hidden rotation & 0.97354 & \textbf{0.97445}\\*
\bottomrule
\noalign{\vspace{3pt}}
\caption{Physical $R^2$ for the mechanism study's primary $q$-only condition. Larger is better, and bold marks the larger method value in each row. The denominator centers true counterfactual endpoints at their pooled mean within each mechanism and condition, including source-state variation. \label{tab:mechanism-r2}}\\
\end{longtable}\endgroup
\paragraph{Retrospective error accounting.} Using the components
$\varepsilon_u,\varepsilon_v,\varepsilon_z$ defined in Section~\ref{app:theory},
write $E_u,E_v,E_z$ for their mean squared norms and $C_{uv},C_{uz},C_{vz}$
for twice their corresponding mean inner products. Their sum is the empirical
MSE. Each primary $q$-only estimate averages its 2,048 events
and all sixteen alternatives with equal weight. Table~\ref{tab:error-decomposition}
then takes the arithmetic mean across fitted datasets within a mechanism;
because all query counts are 32,768, this equals pooling all queries. All three
cross terms are retained.
\begin{table}[H]
\centering\small
\begin{tabular}{>{\raggedright\arraybackslash}p{.19\linewidth}rrrrrrr}\toprule
Rule & $E_u$ & $E_v$ & $E_z$ & $C_{uv}$ & $C_{uz}$ & $C_{vz}$ & Total\\\midrule
\multicolumn{8}{l}{\textbf{Anisotropic rotation}}\\
CWM & 0.00124 & 2.56 & 0.207 & -0.000654 & -3.73e-05 & -0.0171 & 2.75\\
ART & 0.885 & 0.145 & 0.169 & 0.00213 & -0.0165 & 0.00201 & \textbf{1.19}\\
\addlinespace
\multicolumn{8}{l}{\textbf{Additive disturbance}}\\
CWM & 0.00169 & 0 & 0.208 & 0 & -6.35e-05 & 0 & \textbf{0.21}\\
ART & 0.00617 & 0.00586 & 0.189 & -3.45e-05 & 0.00769 & 0.00201 & 0.211\\
\addlinespace
\multicolumn{8}{l}{\textbf{Positive gain}}\\
CWM & 0.0017 & 0.239 & 0.203 & -0.000519 & 0.000218 & -0.00359 & 0.44\\
ART & 0.052 & 0.0419 & 0.191 & -0.000712 & 0.00165 & 0.00377 & \textbf{0.29}\\
\addlinespace
\multicolumn{8}{l}{\textbf{Spherical hidden rotation}}\\
CWM & 0.000953 & 2.56 & 0.206 & 0.000469 & 3.41e-05 & -0.0274 & 2.74\\
ART & 0.00353 & 2.47 & 0.191 & -0.000846 & 0.00587 & -0.024 & \textbf{2.65}\\
\addlinespace
\bottomrule
\end{tabular}
\vspace{-0.1cm}
\normalsize
\caption{Primary $q$-only physical squared-error decomposition, with every entry multiplied by $10^3$. Lower total MSE is better, and bold marks the lower total within each mechanism. Individual components and signed cross terms describe contributions to that total.}
\label{tab:error-decomposition}
\end{table}
Full-precision sums equal observed MSE; rounding may alter the displayed sum. These quantities are evaluator-only diagnostics.
The rotation benefit combines a much smaller disturbance-transport
contribution with a larger prediction-error contribution, illustrating why
the total and all cross terms matter. ART also lowers total error under
gain and spherical hidden rotation, while the additive totals remain close.

Table~\ref{tab:mechanism-numerics} shows that every fit retains the full
covariance subtraction, $\gamma=1$, and requires no eigenvalue flooring
at either reported stage. Corrected eigenvalue gaps are smaller in the
spherical control than in the anisotropic rotation fits, consistent with
weaker information about covariance orientation.
\Needspace{5\baselineskip}\begingroup\small\setlength{\LTcapwidth}{\linewidth}
\begin{longtable}{p{.35\linewidth}rrrrr}\toprule
Regime / seed & $(d_g,d_r)$ & $\gamma$ & Min. gap & \shortstack{Covariance\\floors} & \shortstack{Selected-map\\floors}\\\midrule\endfirsthead
\toprule
Regime / seed & $(d_g,d_r)$ & $\gamma$ & Min. gap & \shortstack{Covariance\\floors} & \shortstack{Selected-map\\floors}\\\midrule\endhead
\bottomrule
\noalign{\vspace{3pt}}
\caption[]{Continued on next page.}\\
\endfoot
\endlastfoot
Anisotropic rotation / 61000 & (0,3) & 1 & 0.00088995 & 0 & 0\\
Anisotropic rotation / 61001 & (1,5) & 1 & 0.0006474 & 0 & 0\\
Anisotropic rotation / 61002 & (0,1) & 1 & 0.0010052 & 0 & 0\\
Anisotropic rotation / 61003 & (0,5) & 1 & 0.00077845 & 0 & 0\\
Anisotropic rotation / 61004 & (0,5) & 1 & 0.00086267 & 0 & 0\\
Anisotropic rotation / 61005 & (0,3) & 1 & 0.00054893 & 0 & 0\\
Anisotropic rotation / 61006 & (0,5) & 1 & 0.0007808 & 0 & 0\\
Anisotropic rotation / 61007 & (0,1) & 1 & 0.00097558 & 0 & 0\\
Anisotropic rotation / 61008 & (0,1) & 1 & 0.00089773 & 0 & 0\\
Anisotropic rotation / 61009 & (0,3) & 1 & 0.00075693 & 0 & 0\\
Additive disturbance / 62000 & (0,0) & 1 & 0.0011724 & 0 & 0\\
Additive disturbance / 62001 & (0,0) & 1 & 0.0010613 & 0 & 0\\
Additive disturbance / 62002 & (0,0) & 1 & 0.001167 & 0 & 0\\
Additive disturbance / 62003 & (1,5) & 1 & 0.0009774 & 0 & 0\\
Additive disturbance / 62004 & (0,0) & 1 & 0.0011033 & 0 & 0\\
Additive disturbance / 62005 & (0,0) & 1 & 0.0011576 & 0 & 0\\
Additive disturbance / 62006 & (0,0) & 1 & 0.0010242 & 0 & 0\\
Additive disturbance / 62007 & (0,0) & 1 & 0.0010086 & 0 & 0\\
Additive disturbance / 62008 & (0,0) & 1 & 0.0010629 & 0 & 0\\
Additive disturbance / 62009 & (0,0) & 1 & 0.0013492 & 0 & 0\\
Positive gain / 63000 & (1,0) & 1 & 0.00098443 & 0 & 0\\
Positive gain / 63001 & (1,1) & 1 & 0.00082516 & 0 & 0\\
Positive gain / 63002 & (1,0) & 1 & 0.0011203 & 0 & 0\\
Positive gain / 63003 & (5,0) & 1 & 0.0010506 & 0 & 0\\
Positive gain / 63004 & (1,0) & 1 & 0.0011634 & 0 & 0\\
Spherical hidden rotation / 64000 & (1,0) & 1 & 0.00015237 & 0 & 0\\
Spherical hidden rotation / 64001 & (0,0) & 1 & 0.00012205 & 0 & 0\\
Spherical hidden rotation / 64002 & (0,0) & 1 & 2.2233e-05 & 0 & 0\\
Spherical hidden rotation / 64003 & (0,0) & 1 & 9.7518e-05 & 0 & 0\\
Spherical hidden rotation / 64004 & (0,0) & 1 & 7.476e-05 & 0 & 0\\*
\bottomrule
\noalign{\vspace{3pt}}
\caption{Per-dataset degrees, feasibility factors, and numerical diagnostics in the mechanism study. Min. gap is the minimum corrected eigenvalue gap on the supported action grid. Covariance floors count the covariance-correction stage; selected-map floors count eigenvalues floored in the selected factual residual covariance model $B+D_a+N$.\label{tab:mechanism-numerics}}\\
\end{longtable}\endgroup
\Needspace{5\baselineskip}\subsection{Mechanism-study planning}
Table~\ref{tab:mechanism-planning} gives mechanism-study outcomes under the shared
candidate-set planning protocol in Section~\ref{app:configuration}.
Figure~\ref{fig:planning-followup} in the main text reports the corresponding
appearance-study comparison on its own datasets.
ART has higher success and lower distance and regret in every mechanism.
The largest success gain is 12.6 percentage points under rotation, while
the additive and spherical gains are each below 0.4 percentage points.
\begin{table}[!htb]\centering\small
\begin{tabular}{p{.43\linewidth}rrr}\toprule
Regime / method & Success & Distance & Regret\\\midrule
Anisotropic rotation / CWM after readout & 0.53838 & 0.052083 & 0.0022841\\
Anisotropic rotation / ART & \textbf{0.66455} & \textbf{0.042909} & \textbf{0.0010832}\\
Additive disturbance / CWM after readout & 0.73906 & 0.038255 & 0.00031125\\
Additive disturbance / ART & \textbf{0.74043} & \textbf{0.038202} & \textbf{0.00030537}\\
Positive gain / CWM after readout & 0.71582 & 0.040039 & 0.0005331\\
Positive gain / ART & \textbf{0.7374} & \textbf{0.038417} & \textbf{0.0003592}\\
Spherical hidden rotation / CWM after readout & 0.50918 & 0.053152 & 0.0023265\\
Spherical hidden rotation / ART & \textbf{0.51289} & \textbf{0.052813} & \textbf{0.0022801}\\
\bottomrule\end{tabular}
\vspace{-0.1cm}
\caption{Descriptive mechanism-study joint-action planning outcomes on identical candidate sets within each dataset. Higher success and lower distance and regret are better. Bold marks the better method within each mechanism. Success uses radius 0.05, distance is mean realized goal distance, and regret is excess squared goal distance against the realized candidate-set oracle.\label{tab:mechanism-planning}}\end{table}

Both methods use the decoded endpoint interface and the observed factual
endpoint residual when choosing an alternative action. These are same-event
counterfactual decisions under the realized disturbance.

\clearpage
\section{Appearance sensitivity, calibration sensitivity, and state-space stress}\label{sec:followup}
\FollowupStatus\space
The appearance study uses the ART fitting and prediction procedure
in Section~\ref{sec:art-main}, with models and calibration quantities fitted
on its own forty visual datasets in ten paired seed blocks. These datasets
are distinct from the thirty mechanism-study datasets; only the calibration
diagnostics in this section reuse the latter. The nonvisual study directly
samples residuals in eighty settings with five seeds each.
% BEGIN INLINED: protocol_v7.tex
\paragraph{Combined mechanisms and temporal appearance.}
The appearance study crosses rotation alone versus positive gain plus rotation
with persistent versus independently changing appearance across frames.
Combined settings use $g(q)=e^{0.3q}$ and
$\theta(q)=0.8q+0.3\sin(\pi q)$; rotation-only settings retain unit gain. Ten
independent seed blocks (71000--71009) each provide all four settings, giving forty fitted
visual pipelines but ten paired replications. For persistent- and
changing-appearance datasets with the same seed and physical mechanism,
physical events, actions, targets, and future appearance are shared; previous and current
appearance change independently in the changing-appearance setting. All
counterfactual futures of an event share its factual future appearance.
Each setting trains its own factual predictor and readout with the mechanism
study's architecture and training budgets. The comparison includes both
fitting and evaluation under each appearance condition.
Each setting retains the prespecified twelve-comparison Bonferroni adjustment for the reported CWM-minus-ART comparison. Two
100,000-replicate primary streams are retained. Paired appearance analyses share
seed and event weights across settings and methods. Within each physical
mechanism, three reported contrasts measure changing-minus-persistent NMSE
for ART and CWM, together with ART degradation minus CWM degradation.
The intervals retain the prespecified five-contrast multiplicity adjustment.
These are changes in
normalized error.

\paragraph{Calibration sensitivity without neural retraining.}
The calibration study reuses factual features, selected covariance models,
and test queries from the thirty datasets in the mechanism study.
Let $c_B,c_N$ multiply that dataset's fitted prediction-error and readout-noise
proxies, respectively; the reference calibration has $c_B=c_N=1$.
For each dataset, twelve combinations
$c_B\in\{0,0.5,1,2\}$ and $c_N\in\{0.5,1,2\}$ are examined under three
interpretations: changing uncertainty weights with geometry and $\gamma$ fixed;
scaling the input proxies and recomputing $\gamma$ and geometry; and holding
$\gamma$ fixed while refitting geometry only when the perturbed sample
covariance meets the per-action eigenvalue floors from that dataset's reference fit. These distinctions separate changes in
weighting, geometry, and effective subtraction strength.

Infeasible perturbed fixed-$\gamma$ refits receive no prediction. At the
reference setting $(c_B,c_N)=(1,1)$, each diagnostic mode reuses the ART map
fitted in the mechanism study, including its eigenvalue flooring.
The feasibility of the covariance subtraction before flooring is reported
separately.
Weighting-only settings retain the fitted disturbance covariance $D_a$.
Their residual covariance $B+D_a+N$ can therefore remain positive definite
even when subtracting the perturbed prediction/readout covariance from the
empirical residual covariance would violate the eigenvalue floor. We record
prediction availability separately from this covariance-subtraction check.
All thirty-six maps or infeasibility records are
computed before test scoring. All cells are evaluated under the three intervention
conditions; the tables and response curves below report the primary $q$-only
condition. These sensitivity analyses reuse test data from the mechanism study
and are treated as exploratory diagnostics.

\paragraph{Identification, samples, and grid resolution.}
Eighty distinct state-space cells, each with five independent seeds, vary
anisotropy, covariance sample size, action-grid resolution, and winding.
The direct residual experiment uses a shared prediction error $e$ and
factual-endpoint readout error $\nu=\nu_a$, and imposes
$r_a=e+g_aQ_a\xi+\nu$ and $t_b=e+g_bQ_b\xi$, with independent centered
components and known error covariance matrices $B=\Cov(e)=0.1I$ and
$N=\Cov(\nu)=0.05I$ supplied to ART and its calibrated ablations.
These matrices replace $B_0,N_0$ in the fitting procedure; the common
feasibility factor $\gamma$ in Eq.~\eqref{eq:correction} is still determined
from factual residual covariances.
It is not a learned visual predictor. Let $\delta\in[0,1)$ control latent
disturbance anisotropy through $\Cov(\xi)=\diag(1+\delta,1-\delta)$;
$\delta=0$ is spherical. Specifically, draw
$\xi=\diag(\sqrt{1+\delta},\sqrt{1-\delta})\xi_0$, where $\xi_0$ is
uniform on the centered radius-two disk and has covariance $I$.
Independently, draw $e\sim\mathcal N(0,0.1I)$ and
$\nu\sim\mathcal N(0,0.05I)$. The same $e$ and $\xi$ are shared by all
alternatives of an event; training, validation, and test events are independent.
The $G$ controls are equally spaced on $[-1,1]$. Here $g_j=1$ for constant
and rotation mechanisms, and $g_j=e^{0.3q_j}$ for gain/rotation; these
residual-level gains do not include the visual simulator's endpoint-response
factor $0.35c_p$. The constant mechanism has $Q_j=I$; the ordinary rotation
law is $\theta(q)=0.8q+0.3\sin(\pi q)$, with $Q_j=R(\theta(q_j))$.
Sample slices use 16, 64,
128, or 512 events per action. Grid slices use 9, 17, 33, or 65 actions, under
both fixed per-action sampling and an approximately fixed total budget of
4,224. Balanced sampling discards remainders, yielding 4,160--4,224 training
events. Sample-size slices use 128 validation events per action.
Grid-resolution and winding slices use $\lfloor4224/G\rfloor$ validation
events per action, including both grid-training budget designs.

Each fit is evaluated on 1,024 events. Source controls are uniform on the
grid, and each event has $n_{\rm alt}=\min(16,G-1)$ distinct target controls
sampled uniformly without replacement from the remaining grid points.
Thus the nine-control grid uses eight alternatives. For event $i$ with
source action $a_i$ and target action $b_{ik}$ for alternative $k$, define
the residual prediction $\widehat t_{ik}=K_{b_{ik}a_i}r_{a_i}$,
where $K=\widehat K$ for ART and $K=I$ for CWM. The per-fit NMSE is
\[
 \frac{\sum_{i=1}^{1024}\sum_{k=1}^{n_{\rm alt}}
       \norm{t_{b_{ik}}-\widehat t_{ik}}^2}
      {\sum_{i=1}^{1024}\sum_{k=1}^{n_{\rm alt}}2g_{b_{ik}}^2}.
\]
The denominator uses $\tr\Cov(w_b)=g_b^2\tr\Cov(\xi)=2g_b^2$,
excluding prediction-error and readout-error variance. Cell means and
sample standard deviations summarize the five fitted-seed NMSEs.

The winding law $\theta(q)=4\pi q$ is tested with valid bound $L=13$ and
deliberately invalid bound $L=2$. These cases distinguish finite-sample ambiguity,
coarse-grid aliasing, and assumption violation. Recorded outputs include
guarded versus unguarded error, selected branches, frame diagnostics, and
evaluator-only population risks. Means and sample standard deviations are
descriptive within each cell.

% END INLINED: protocol_v7.tex
% BEGIN INLINED: results_v7.tex
\subsection{Appearance study: results}\label{app:followup-visual}
Table~\ref{tab:appearance-primary-nmse} expands the appearance-study results in
Table~\ref{tab:current-primary} and Figure~\ref{fig:art-appearance}.
Within each setting, ten independently fitted visual pipelines correspond
to the ten seed blocks; blocks are paired across settings.
Errors are pooled separately within each setting.
Changing appearance refers to independent appearance across frames.
\Needspace{5\baselineskip}\begingroup\small\setlength{\LTcapwidth}{\linewidth}
\begin{longtable}{p{.43\linewidth}rr}\toprule
Setting & CWM & ART\\\midrule\endfirsthead
\toprule
Setting & CWM & ART\\\midrule\endhead
\bottomrule
\noalign{\vspace{3pt}}
\caption[]{Continued on next page.}\\
\endfoot
\endlastfoot
Rotation, persistent & 0.79567 & \textbf{0.3183}\\
Gain + rotation, persistent & 0.81639 & \textbf{0.40135}\\
Rotation, changing & 0.79527 & \textbf{0.78838}\\
Gain + rotation, changing & 0.81593 & \textbf{0.80414}\\*
\bottomrule
\noalign{\vspace{3pt}}
\caption{Primary $q$-only physical NMSE, separately within each setting. Every row has ten independent seed blocks. Lower is better. Bold marks the smaller NMSE in each row.\label{tab:appearance-primary-nmse}}\\
\end{longtable}\endgroup
\begin{figure}[!tp]\centering\includegraphics[width=\linewidth]{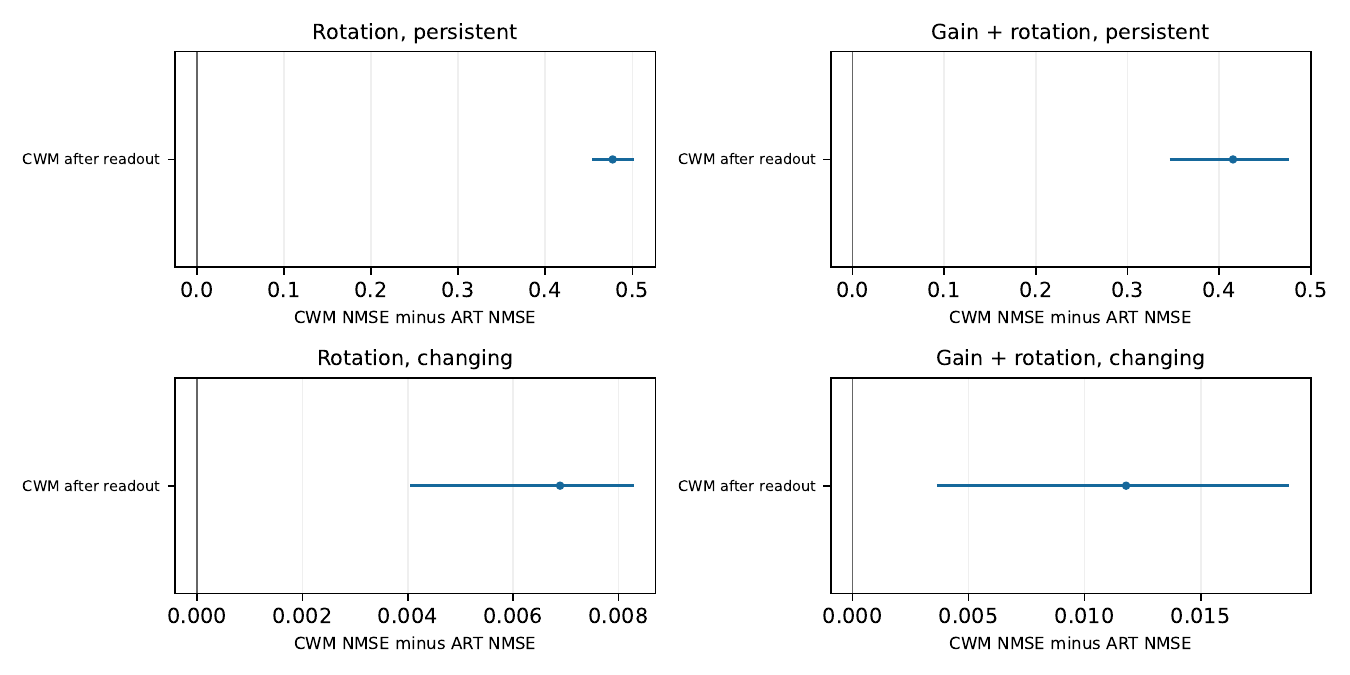}
\vspace{-0.4cm}
\caption{CWM-minus-ART intervals with the prespecified twelve-comparison Bonferroni adjustment, first prespecified stream. Positive differences favor ART.}\label{fig:appearance-intervals}\end{figure}

\paragraph{Appearance effects on the ART--CWM comparison.}
Figure~\ref{fig:appearance-intervals} displays the primary
CWM-minus-ART NMSE intervals for all four appearance settings.
The four primary CWM-minus-ART comparisons have positive nominal adjusted
intervals in both prespecified streams. Tables~\ref{tab:appearance-rotation-persistent-intervals}
and~\ref{tab:appearance-gain-rotation-persistent-intervals} report the
rotation and gain/rotation comparisons under persistent appearance,
respectively. Pooled error reductions relative to CWM are 59.995\% and
50.838\%, with all ten paired blocks favoring ART in each mechanism.
Tables~\ref{tab:appearance-rotation-changing-intervals}
and~\ref{tab:appearance-gain-rotation-changing-intervals} report the
corresponding comparisons under changing appearance.
The reductions shrink to 0.8664\% and 1.4445\%, respectively,
with nine of ten blocks favoring ART in each mechanism. Both prespecified
streams are retained as Monte Carlo checks on the same scientific data.

\Needspace{5\baselineskip}\begingroup\small\setlength{\LTcapwidth}{\linewidth}
\setlength{\tabcolsep}{4pt}
\begin{longtable}{@{}>{\raggedright\arraybackslash}p{.60\linewidth}rr@{}}\toprule
Rotation, persistent CWM comparison & Difference & Adjusted interval\\\midrule\endfirsthead
\toprule
Rotation, persistent CWM comparison & Difference & Adjusted interval\\\midrule\endhead
\bottomrule
\noalign{\vspace{3pt}}
\caption[]{Continued on next page.}\\
\endfoot
\endlastfoot
First bootstrap stream: CWM after readout & 0.47737 & [0.45384, 0.50153]\\
Second bootstrap stream: CWM after readout & 0.47737 & [0.45335, 0.50177]\\*
\bottomrule
\noalign{\vspace{3pt}}
\caption{CWM-minus-ART NMSE. Larger differences indicate a greater ART advantage, and positive values favor ART. Nominal Bonferroni-adjusted percentile bootstrap intervals target familywise 95\% coverage under the prespecified twelve-comparison adjustment within each setting, not across settings.}\label{tab:appearance-rotation-persistent-intervals}\\
\end{longtable}\endgroup
\Needspace{5\baselineskip}\begingroup\small\setlength{\LTcapwidth}{\linewidth}
\setlength{\tabcolsep}{4pt}
\begin{longtable}{@{}>{\raggedright\arraybackslash}p{.60\linewidth}rr@{}}\toprule
Gain + rotation, persistent CWM comparison & Difference & Adjusted interval\\\midrule\endfirsthead
\toprule
Gain + rotation, persistent CWM comparison & Difference & Adjusted interval\\\midrule\endhead
\bottomrule
\noalign{\vspace{3pt}}
\caption[]{Continued on next page.}\\
\endfoot
\endlastfoot
First bootstrap stream: CWM after readout & 0.41504 & [0.34581, 0.47632]\\
Second bootstrap stream: CWM after readout & 0.41504 & [0.34502, 0.47646]\\*
\bottomrule
\noalign{\vspace{3pt}}
\caption{CWM-minus-ART NMSE. Larger differences indicate a greater ART advantage, and positive values favor ART. Nominal Bonferroni-adjusted percentile bootstrap intervals target familywise 95\% coverage under the prespecified twelve-comparison adjustment within each setting, not across settings.}\label{tab:appearance-gain-rotation-persistent-intervals}\\
\end{longtable}\endgroup
\Needspace{5\baselineskip}\begingroup\small\setlength{\LTcapwidth}{\linewidth}
\setlength{\tabcolsep}{4pt}
\begin{longtable}{@{}>{\raggedright\arraybackslash}p{.60\linewidth}rr@{}}\toprule
Rotation, changing CWM comparison & Difference & Adjusted interval\\\midrule\endfirsthead
\toprule
Rotation, changing CWM comparison & Difference & Adjusted interval\\\midrule\endhead
\bottomrule
\noalign{\vspace{3pt}}
\caption[]{Continued on next page.}\\
\endfoot
\endlastfoot
First bootstrap stream: CWM after readout & 0.0068902 & [0.0040504, 0.008288]\\
Second bootstrap stream: CWM after readout & 0.0068902 & [0.0040866, 0.0082902]\\*
\bottomrule
\noalign{\vspace{3pt}}
\caption{CWM-minus-ART NMSE. Larger differences indicate a greater ART advantage, and positive values favor ART. Nominal Bonferroni-adjusted percentile bootstrap intervals target familywise 95\% coverage under the prespecified twelve-comparison adjustment within each setting, not across settings.}\label{tab:appearance-rotation-changing-intervals}\\
\end{longtable}\endgroup
\Needspace{5\baselineskip}\begingroup\small\setlength{\LTcapwidth}{\linewidth}
\setlength{\tabcolsep}{4pt}
\begin{longtable}{@{}>{\raggedright\arraybackslash}p{.60\linewidth}rr@{}}\toprule
Gain + rotation, changing CWM comparison & Difference & Adjusted interval\\\midrule\endfirsthead
\toprule
Gain + rotation, changing CWM comparison & Difference & Adjusted interval\\\midrule\endhead
\bottomrule
\noalign{\vspace{3pt}}
\caption[]{Continued on next page.}\\
\endfoot
\endlastfoot
First bootstrap stream: CWM after readout & 0.011786 & [0.0036283, 0.018815]\\
Second bootstrap stream: CWM after readout & 0.011786 & [0.0036705, 0.018752]\\*
\bottomrule
\noalign{\vspace{3pt}}
\caption{CWM-minus-ART NMSE. Larger differences indicate a greater ART advantage, and positive values favor ART. Nominal Bonferroni-adjusted percentile bootstrap intervals target familywise 95\% coverage under the prespecified twelve-comparison adjustment within each setting, not across settings.}\label{tab:appearance-gain-rotation-changing-intervals}\\
\end{longtable}\endgroup

\begin{figure}[!tp]
\centering\includegraphics[width=0.88\linewidth]{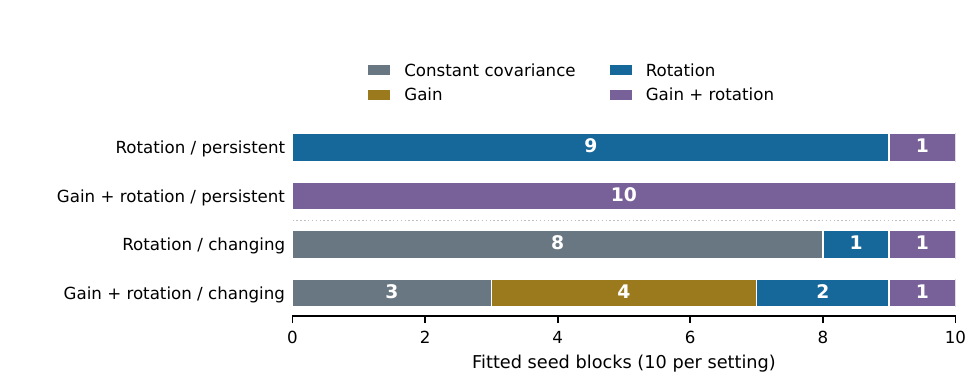}
\vspace{-0.4cm}
\caption{Selected covariance structures across ten paired seed blocks per
setting. Segment labels give fit counts. The
constant-covariance branch need not be isotropic and does not imply
$K=I$.}
\label{fig:art-branches}
\end{figure}

\paragraph{ART ablations and selected structures.}
Table~\ref{tab:followup-all-methods} reports ART and CWM alongside three ART component ablations. The columns correspond to the four appearance-study settings in
Table~\ref{tab:followup-primary}. In the column headings, P denotes persistent
appearance across frames, C denotes independently changing appearance across
frames, and GR denotes combined gain and rotation. Thus GR/P denotes gain
plus rotation with persistent appearance. The branch counts record how many fitted
pipelines selected each covariance structure using factual validation data.
A constant-covariance selection still uses ART's calibrated residual
correction, so it does not generally give $K_{ba}=I$.
\begin{table}[!htb]\centering\small
\begin{tabular}{p{.44\linewidth}rrrr}
\toprule
Method & Rotation/P & GR/P & Rotation/C & GR/C\\\midrule
ART & 0.3183 & 0.40135 & \textbf{0.78838} & \textbf{0.80414}\\
CWM after readout & 0.79567 & 0.81639 & 0.79527 & 0.81593\\
\midrule
ART with fixed full geometry & \textbf{0.3125} & 0.39821 & 0.81371 & 0.82216\\
ART without map calibration & 0.41397 & 0.51432 & 0.79622 & 0.81253\\
ART without guard & 0.3183 & \textbf{0.34309} & 1.1498 & 1.2837\\*
\bottomrule
\end{tabular}
\vspace{-0.1cm}
\caption{Primary $q$-only NMSEs in the appearance study for ART, CWM, and three ART component ablations. Lower is better. Bold marks the lowest NMSE among the listed methods in each column. P means persistent appearance, C changing appearance; gain + rotation is abbreviated GR.}\label{tab:followup-all-methods}
\end{table}
The lowest-error variant depends on appearance: fixed full geometry is
lowest for persistent rotation, removing the guard is lowest for persistent
gain/rotation, and full ART is lowest under both changing-appearance
settings.
\begin{table}[!htb]\centering\small
\begin{tabular}{lrrrr}\toprule
Setting & Constant & Gain & Rotation & Combined\\\midrule
Rotation, persistent & 0 & 0 & 9 & 1\\
Gain + rotation, persistent & 0 & 0 & 0 & 10\\
Rotation, changing & 8 & 0 & 1 & 1\\
Gain + rotation, changing & 3 & 4 & 2 & 1\\
\bottomrule\end{tabular}
\vspace{-0.1cm}
\caption{Factual covariance-branch selection in the ten paired seed blocks per setting in the appearance study. Entries count fitted pipelines selecting each structure.}\label{tab:appearance-branches}
\end{table}
Table~\ref{tab:appearance-branches} and Figure~\ref{fig:art-branches} show
that all twenty persistent-appearance fits select rotation or combined
geometry, compared with five of twenty under changing appearance.
The shift toward nonrotating models accompanies the smaller prediction
gains under changing appearance.

\paragraph{Visual fallback ablation.}
The fallback has mixed effects in the appearance study.
For persistent rotation, ART and its guard-free ablation are identical.
For persistent gain/rotation, fallback raises pooled NMSE from 0.34309 to
0.40135. Under changing appearance, it lowers NMSE from 1.1498 to 0.78838
for rotation and from 1.2837 to 0.80414 for gain/rotation.
These descriptive comparisons use the same selected covariance models.
\subsection{Paired appearance sensitivity}
Tables~\ref{tab:appearance-gain-rotation-harm} and~\ref{tab:appearance-rotation-harm}
report the paired appearance contrasts for gain plus rotation and rotation,
respectively, using both bootstrap streams.
For each method, ``harm'' is the increase in NMSE from persistent to
changing appearance; a negative value indicates an improvement.
The ART-minus-CWM harm contrast subtracts CWM's increase from ART's, so a
positive value means that changing appearance degrades ART more. In each
bootstrap replicate, the same sampled seed blocks and events are used for
both methods and appearance conditions, preserving their pairing. All ten
independent seed blocks are retained.

ART's pooled NMSE increases by 0.40279 for gain/rotation and 0.47008 for
rotation. CWM's changes are close to zero, with adjusted intervals spanning
zero in both streams. The positive ART-minus-CWM harm intervals therefore
indicate that changing appearance erodes ART's larger persistent-appearance
advantage.

\begin{table}[!htb]\centering\small
\begin{tabular}{p{.45\linewidth}rr}\toprule
Gain + rotation contrast & Estimate & Adjusted 95\% interval\\\midrule
\multicolumn{3}{l}{First bootstrap stream}\\
ART minus CWM harm & 0.40325 & [0.33825, 0.46122]\\
ART harm & 0.40279 & [0.33793, 0.46081]\\
CWM harm & -0.00046197 & [-0.0013814, 0.00039946]\\
\multicolumn{3}{l}{Second bootstrap stream}\\
ART minus CWM harm & 0.40325 & [0.33852, 0.46131]\\
ART harm & 0.40279 & [0.33823, 0.46084]\\
CWM harm & -0.00046197 & [-0.001378, 0.00038877]\\*
\bottomrule
\end{tabular}
\vspace{-0.1cm}
\caption{Paired appearance contrasts with nominal adjusted bootstrap intervals. Harm is changing-minus-persistent NMSE, so smaller values indicate less degradation. Positive ART-minus-CWM harm indicates greater degradation for ART. Intervals retain the prespecified five-contrast adjustment within one physical mechanism.}\label{tab:appearance-gain-rotation-harm}
\end{table}
\begin{table}[!htb]\centering\small
\begin{tabular}{p{.45\linewidth}rr}\toprule
Rotation contrast & Estimate & Adjusted 95\% interval\\\midrule
\multicolumn{3}{l}{First bootstrap stream}\\
ART minus CWM harm & 0.47048 & [0.4487, 0.49275]\\
ART harm & 0.47008 & [0.44823, 0.4924]\\
CWM harm & -0.00039862 & [-0.0011501, 0.00020913]\\
\multicolumn{3}{l}{Second bootstrap stream}\\
ART minus CWM harm & 0.47048 & [0.44847, 0.49296]\\
ART harm & 0.47008 & [0.44798, 0.49264]\\
CWM harm & -0.00039862 & [-0.00115, 0.00020966]\\*
\bottomrule
\end{tabular}
\vspace{-0.1cm}
\caption{Paired appearance contrasts with nominal adjusted bootstrap intervals. Harm is changing-minus-persistent NMSE, so smaller values indicate less degradation. Positive ART-minus-CWM harm indicates greater degradation for ART. Intervals retain the prespecified five-contrast adjustment within one physical mechanism.}\label{tab:appearance-rotation-harm}
\end{table}
\paragraph{Secondary conditions and planning.}
Table~\ref{tab:appearance-secondary-nmse} reports descriptive NMSEs for
joint and force-only queries. ART has lower error in all eight comparisons.
Under persistent appearance, its advantage is much larger for joint-action
queries than for force-only queries. Under changing appearance, the
remaining advantages are small for both query types.
\Needspace{5\baselineskip}\begingroup\small\setlength{\LTcapwidth}{\linewidth}
\begin{longtable}{p{.43\linewidth}rr}\toprule
Setting / condition & CWM & ART\\\midrule\endfirsthead
\toprule
Setting / condition & CWM & ART\\\midrule\endhead
\bottomrule
\noalign{\vspace{3pt}}
\caption[]{Continued on next page.}\\
\endfoot
\endlastfoot
Rotation, persistent / joint & 0.87349 & \textbf{0.37375}\\
Rotation, persistent / u only & 0.13735 & \textbf{0.13411}\\
Gain + rotation, persistent / joint & 0.89842 & \textbf{0.46165}\\
Gain + rotation, persistent / u only & 0.13793 & \textbf{0.13496}\\
Rotation, changing / joint & 1.5532 & \textbf{1.5383}\\
Rotation, changing / u only & 0.81359 & \textbf{0.80629}\\
Gain + rotation, changing / joint & 1.5486 & \textbf{1.5294}\\
Gain + rotation, changing / u only & 0.78525 & \textbf{0.778}\\*
\bottomrule
\noalign{\vspace{3pt}}
\caption{Secondary physical NMSE in the appearance study. Lower is better. Bold marks the smaller NMSE in each row.\label{tab:appearance-secondary-nmse}}\\
\end{longtable}\endgroup
\begin{table}[!htb]\centering\small
\begin{tabular}{llrrr}\toprule
Setting & Method & Success & Distance & Regret\\\midrule
Gain + rotation, persistent & CWM after readout & 0.52271 & 0.053832 & 0.002546\\
 & ART & \textbf{0.64385} & \textbf{0.044813} & \textbf{0.0013443}\\
Gain + rotation, changing & CWM after readout & 0.39976 & 0.063022 & 0.0037572\\
 & ART & \textbf{0.40273} & \textbf{0.062752} & \textbf{0.0037135}\\
Rotation, persistent & CWM after readout & 0.53882 & 0.052318 & 0.0022889\\
 & ART & \textbf{0.67412} & \textbf{0.042551} & \textbf{0.0010138}\\
Rotation, changing & CWM after readout & 0.41001 & 0.062073 & 0.003572\\
 & ART & \textbf{0.41206} & \textbf{0.06186} & \textbf{0.0035388}\\
\bottomrule\end{tabular}
\vspace{-0.1cm}
\caption{Descriptive planning outcomes in the appearance study. Success is
the fraction of events whose selected endpoint lies within $0.05$ of the
goal. Distance is the mean achieved goal distance. Regret is the mean
excess squared goal distance relative to the best realized endpoint among
the same sixteen candidates. Higher success and lower distance and regret
are better. Bold marks the better method for each metric within a setting.}
\label{tab:planning-followup}
\end{table}

\paragraph{Planning and appearance.}
Figure~\ref{fig:planning-followup} in the main text summarizes success and
regret from Table~\ref{tab:planning-followup}. The table additionally reports
mean achieved goal distance. All estimates are descriptive outcomes on the
shared candidate sets, with ten paired seed blocks per setting.
ART improves all three planning metrics in every setting. Success gains
are 13.5 and 12.1 percentage points under persistent rotation and
gain/rotation, respectively, but only 0.21 and 0.30 points under changing
appearance.

\subsection{Calibration sensitivity on the mechanism study}\label{app:followup-calibration}
\begin{figure}[!tp]\centering\includegraphics[width=\linewidth]{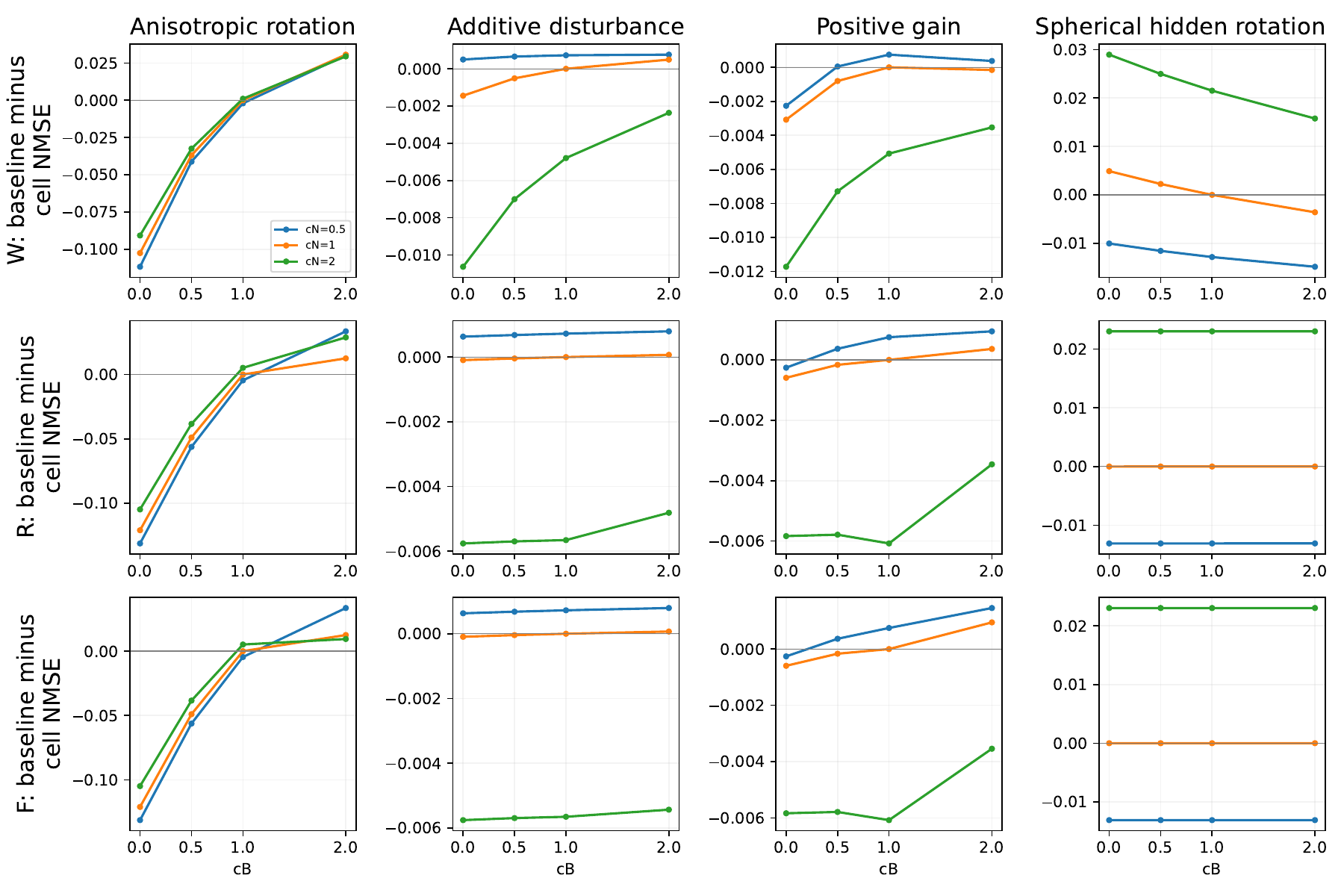}
\vspace{-0.4cm}
\caption{Primary $q$-only calibration sensitivity for all three diagnostic modes and four mechanisms in the mechanism study. Lines vary $c_N$; horizontal position varies $c_B$. The vertical quantity is reference-calibration ART NMSE minus diagnostic-setting NMSE, averaged over paired available datasets; positive values favor the diagnostic setting. Missing points indicate infeasible settings.}\label{fig:calibration-response}\end{figure}

The reported ART comparisons in Section~\ref{sec:experiment} retain the
reference calibration. Here we examine 36 diagnostic settings per mechanism on the same thirty
mechanism-study datasets, separating changes in covariance weighting
from geometry refits. Table~\ref{tab:calibration-summary} summarizes the
NMSE ranges and comparisons with CWM. Tables~\ref{tab:calibration-rotation}--\ref{tab:calibration-spherical}
report every prescribed setting for the primary $q$-only condition, and
Figure~\ref{fig:calibration-response} shows the response curves. The reference
setting $(c_B,c_N)=(1,1)$ uses the ART map fitted in the mechanism study. The three diagnostic modes differ in which fitted quantities
are recomputed: W retains that map's disturbance geometry and changes only
covariance weighting in $\widehat K_{ba}$; R recomputes the feasibility
factor $\gamma$ and refits geometry after scaling the covariance proxies;
F retains the reference $\gamma$ and refits geometry only when the
perturbed covariance subtraction meets the specified eigenvalue floor.
Reference cells reuse the mechanism study's map, including its flooring,
while subtraction feasibility is reported separately. Infeasible perturbed
F cells return no prediction and are excluded from that setting's error
average.

SD denotes the sample standard deviation of dataset NMSEs. $\Delta$ CWM is
the mean CWM NMSE minus the mean diagnostic-setting NMSE, evaluated on
exactly the same datasets and queries for which the diagnostic setting
returns predictions. Positive values favor the diagnostic setting. These
sensitivity results describe the effect of calibration choices.

\begin{table}[!htb]
\centering\normalsize\setlength{\tabcolsep}{6pt}
\begin{tabular}{@{}lcc@{}}\toprule
Mechanism & Mean NMSE range & Settings below CWM\\\midrule
Anisotropic rotation & $0.30834$--$0.47317$ & 36/36\\
Additive disturbance & $0.06008$--$0.07150$ & 13/36\\
Positive gain & $0.07529$--$0.09022$ & 36/36\\
Spherical hidden rotation & $0.73381$--$0.77761$ & 36/36\\\bottomrule
\end{tabular}
\vspace{-0.1cm}
\caption{Exploratory calibration sensitivity on the mechanism-study datasets,
primary $q$-only condition. Lower NMSE is better. A larger fraction of
settings below CWM indicates more consistent improvement across the sweep.
Each diagnostic setting averages dataset NMSEs over its available fits and
compares with CWM on the same subset. Ranges span the 36 settings. Full response curves are in
Figure~\ref{fig:calibration-response}.}
\label{tab:calibration-summary}
\end{table}

\paragraph{Calibration interpretation.}
For the primary condition, all 36 diagnostic settings have lower mean NMSE
than CWM in rotation and positive gain, comparing each setting on exactly its
available-dataset subset. The ranges of mean dataset NMSE are
0.30834--0.47317 and 0.07529--0.09022, respectively. Only 13 of 36 additive
settings improve on CWM by this descriptive criterion; the range is
0.06008--0.07150. Spherical settings range from 0.73381 to 0.77761, below
CWM, without resolving the hidden coupling.
One additive and three gain settings have at least one infeasible dataset.
These are sensitivity results on previously evaluated data, not confidence
statements or a selection of the best calibration. Reported ART performance uses the reference calibration
$c_B=c_N=1$.

Among settings returning predictions for every dataset, the lowest mean
NMSEs are 0.30834 for rotation (Table~\ref{tab:calibration-rotation}) and
0.060077 for additive disturbance (Table~\ref{tab:calibration-additive}),
both attained by modes R and F at $(c_B,c_N)=(2,0.5)$.
For positive gain (Table~\ref{tab:calibration-gain}), mode R at the same
coefficients gives 0.077544.
The smaller F value 0.075291 uses only one of five datasets, so it does not
represent the same evaluation set. For spherical hidden rotation
(Table~\ref{tab:calibration-spherical}),
weighting-only mode W at $(c_B,c_N)=(0,2)$ gives the lowest mean, 0.73381.
The strongest observed reductions therefore depend on the mechanism and
on whether weighting or geometry is changed.

\Needspace{5\baselineskip}\begingroup\small\setlength{\LTcapwidth}{\linewidth}
\begin{longtable}{lrrrrrr}\toprule
Anisotropic rotation mode & $c_B$ & $c_N$ & Mapped & NMSE & SD & $\Delta$ CWM\\\midrule\endfirsthead
\toprule
Anisotropic rotation mode & $c_B$ & $c_N$ & Mapped & NMSE & SD & $\Delta$ CWM\\\midrule\endhead
\bottomrule
\noalign{\vspace{3pt}}
\caption[]{Continued on next page.}\\
\endfoot
\endlastfoot
W & 0 & 0.5 & 10/10 & 0.45364 & 0.054342 & 0.33923\\
W & 0 & 1 & 10/10 & 0.44444 & 0.053006 & 0.34843\\
W & 0 & 2 & 10/10 & 0.43264 & 0.050764 & 0.36023\\
W & 0.5 & 0.5 & 10/10 & 0.3831 & 0.035199 & 0.40977\\
W & 0.5 & 1 & 10/10 & 0.37877 & 0.034779 & 0.4141\\
W & 0.5 & 2 & 10/10 & 0.37435 & 0.034094 & 0.41852\\
W & 1 & 0.5 & 10/10 & 0.34393 & 0.02412 & 0.44893\\
W & 1 & 1 & 10/10 & 0.34188 & 0.023992 & 0.45099\\
W & 1 & 2 & 10/10 & 0.34084 & 0.023843 & 0.45203\\
W & 2 & 0.5 & 10/10 & 0.31165 & 0.016453 & 0.48122\\
W & 2 & 1 & 10/10 & 0.31125 & 0.016133 & 0.48161\\
W & 2 & 2 & 10/10 & 0.31241 & 0.015657 & 0.48045\\
R & 0 & 0.5 & 10/10 & 0.47317 & 0.047037 & 0.3197\\
R & 0 & 1 & 10/10 & 0.46292 & 0.04669 & 0.32995\\
R & 0 & 2 & 10/10 & 0.44673 & 0.046017 & 0.34614\\
R & 0.5 & 0.5 & 10/10 & 0.39814 & 0.034315 & 0.39473\\
R & 0.5 & 1 & 10/10 & 0.39085 & 0.034087 & 0.40202\\
R & 0.5 & 2 & 10/10 & 0.38027 & 0.033758 & 0.41259\\
R & 1 & 0.5 & 10/10 & 0.34644 & 0.024251 & 0.44643\\
R & 1 & 1 & 10/10 & 0.34188 & 0.023992 & 0.45099\\
R & 1 & 2 & 10/10 & 0.3367 & 0.023557 & 0.45617\\
R & 2 & 0.5 & 10/10 & \textbf{0.30834} & 0.017689 & \textbf{0.48453}\\
R & 2 & 1 & 10/10 & 0.32933 & 0.075704 & 0.46354\\
R & 2 & 2 & 10/10 & 0.31305 & 0.016483 & 0.47982\\
F & 0 & 0.5 & 10/10 & 0.47317 & 0.047037 & 0.3197\\
F & 0 & 1 & 10/10 & 0.46292 & 0.04669 & 0.32995\\
F & 0 & 2 & 10/10 & 0.44673 & 0.046017 & 0.34614\\
F & 0.5 & 0.5 & 10/10 & 0.39814 & 0.034315 & 0.39473\\
F & 0.5 & 1 & 10/10 & 0.39085 & 0.034087 & 0.40202\\
F & 0.5 & 2 & 10/10 & 0.38027 & 0.033758 & 0.41259\\
F & 1 & 0.5 & 10/10 & 0.34644 & 0.024251 & 0.44643\\
F & 1 & 1 & 10/10 & 0.34188 & 0.023992 & 0.45099\\
F & 1 & 2 & 10/10 & 0.3367 & 0.023557 & 0.45617\\
F & 2 & 0.5 & 10/10 & \textbf{0.30834} & 0.017689 & \textbf{0.48453}\\
F & 2 & 1 & 10/10 & 0.32933 & 0.075704 & 0.46354\\
F & 2 & 2 & 10/10 & 0.33243 & 0.07084 & 0.46044\\*
\bottomrule
\noalign{\vspace{3pt}}
\caption{All thirty-six calibration settings for anisotropic rotation in the mechanism study, primary $q$-only condition. Modes W, R, and F are defined above. The Mapped column gives the number of datasets yielding a prediction divided by the total number for that mechanism. Covariance-subtraction feasibility is checked separately. $\Delta$ CWM compares mean CWM and diagnostic-setting NMSEs on the same available datasets. Lower NMSE and larger $\Delta$ CWM are better. Bold marks their best values among rows with all datasets mapped, including ties.\label{tab:calibration-rotation}}\\
\end{longtable}\endgroup
\Needspace{5\baselineskip}\begingroup\small\setlength{\LTcapwidth}{\linewidth}
\begin{longtable}{lrrrrrr}\toprule
Additive disturbance mode & $c_B$ & $c_N$ & Mapped & NMSE & SD & $\Delta$ CWM\\\midrule\endfirsthead
\toprule
Additive disturbance mode & $c_B$ & $c_N$ & Mapped & NMSE & SD & $\Delta$ CWM\\\midrule\endhead
\bottomrule
\noalign{\vspace{3pt}}
\caption[]{Continued on next page.}\\
\endfoot
\endlastfoot
W & 0 & 0.5 & 10/10 & 0.060374 & 0.0017755 & 0.00021109\\
W & 0 & 1 & 10/10 & 0.062318 & 0.0016212 & -0.0017329\\
W & 0 & 2 & 10/10 & 0.071505 & 0.0022056 & -0.010919\\
W & 0.5 & 0.5 & 10/10 & 0.060214 & 0.0018471 & 0.00037083\\
W & 0.5 & 1 & 10/10 & 0.061385 & 0.0017519 & -0.00079961\\
W & 0.5 & 2 & 10/10 & 0.067874 & 0.0017402 & -0.0072891\\
W & 1 & 0.5 & 10/10 & 0.060147 & 0.0018987 & 0.00043797\\
W & 1 & 1 & 10/10 & 0.060872 & 0.0018416 & -0.00028736\\
W & 1 & 2 & 10/10 & 0.065667 & 0.001735 & -0.005082\\
W & 2 & 0.5 & 10/10 & 0.060114 & 0.0019735 & 0.0004715\\
W & 2 & 1 & 10/10 & 0.06038 & 0.001947 & 0.00020553\\
W & 2 & 2 & 10/10 & 0.063237 & 0.0018762 & -0.0026518\\
R & 0 & 0.5 & 10/10 & 0.060241 & 0.0018066 & 0.00034436\\
R & 0 & 1 & 10/10 & 0.060967 & 0.0017373 & -0.0003816\\
R & 0 & 2 & 10/10 & 0.066632 & 0.0015835 & -0.0060467\\
R & 0.5 & 0.5 & 10/10 & 0.060191 & 0.0018498 & 0.00039389\\
R & 0.5 & 1 & 10/10 & 0.060915 & 0.001789 & -0.00032982\\
R & 0.5 & 2 & 10/10 & 0.066569 & 0.0016742 & -0.0059837\\
R & 1 & 0.5 & 10/10 & 0.060148 & 0.0018975 & 0.00043726\\
R & 1 & 1 & 10/10 & 0.060872 & 0.0018416 & -0.00028736\\
R & 1 & 2 & 10/10 & 0.066528 & 0.0017504 & -0.0059433\\
R & 2 & 0.5 & 10/10 & \textbf{0.060077} & 0.0019924 & \textbf{0.00050765}\\
R & 2 & 1 & 10/10 & 0.060804 & 0.0019428 & -0.00021891\\
R & 2 & 2 & 10/10 & 0.065684 & 0.0023263 & -0.0050985\\
F & 0 & 0.5 & 10/10 & 0.060241 & 0.0018066 & 0.00034436\\
F & 0 & 1 & 10/10 & 0.060967 & 0.0017373 & -0.0003816\\
F & 0 & 2 & 10/10 & 0.066632 & 0.0015835 & -0.0060467\\
F & 0.5 & 0.5 & 10/10 & 0.060191 & 0.0018498 & 0.00039389\\
F & 0.5 & 1 & 10/10 & 0.060915 & 0.001789 & -0.00032982\\
F & 0.5 & 2 & 10/10 & 0.066569 & 0.0016742 & -0.0059837\\
F & 1 & 0.5 & 10/10 & 0.060148 & 0.0018975 & 0.00043726\\
F & 1 & 1 & 10/10 & 0.060872 & 0.0018416 & -0.00028736\\
F & 1 & 2 & 10/10 & 0.066528 & 0.0017504 & -0.0059433\\
F & 2 & 0.5 & 10/10 & \textbf{0.060077} & 0.0019924 & \textbf{0.00050765}\\
F & 2 & 1 & 10/10 & 0.060804 & 0.0019428 & -0.00021891\\
F & 2 & 2 & 8/10 & 0.06634 & 0.0020494 & -0.0058394\\*
\bottomrule
\noalign{\vspace{3pt}}
\caption{All thirty-six calibration settings for additive disturbances in the mechanism study, primary $q$-only condition. Modes W, R, and F are defined above. The Mapped column gives the number of datasets yielding a prediction divided by the total number for that mechanism. Covariance-subtraction feasibility is checked separately. $\Delta$ CWM compares mean CWM and diagnostic-setting NMSEs on the same available datasets. Lower NMSE and larger $\Delta$ CWM are better. Bold marks their best values among rows with all datasets mapped, including ties.\label{tab:calibration-additive}}\\
\end{longtable}\endgroup
\Needspace{5\baselineskip}\begingroup\small\setlength{\LTcapwidth}{\linewidth}
\begin{longtable}{lrrrrrr}\toprule
Positive gain mode & $c_B$ & $c_N$ & Mapped & NMSE & SD & $\Delta$ CWM\\\midrule\endfirsthead
\toprule
Positive gain mode & $c_B$ & $c_N$ & Mapped & NMSE & SD & $\Delta$ CWM\\\midrule\endhead
\bottomrule
\noalign{\vspace{3pt}}
\caption[]{Continued on next page.}\\
\endfoot
\endlastfoot
W & 0 & 0.5 & 5/5 & 0.080751 & 0.0025458 & 0.038446\\
W & 0 & 1 & 5/5 & 0.081567 & 0.0023727 & 0.03763\\
W & 0 & 2 & 5/5 & 0.090217 & 0.0048938 & 0.02898\\
W & 0.5 & 0.5 & 5/5 & 0.078442 & 0.0023899 & 0.040756\\
W & 0.5 & 1 & 5/5 & 0.079294 & 0.0023081 & 0.039903\\
W & 0.5 & 2 & 5/5 & 0.085781 & 0.0033566 & 0.033416\\
W & 1 & 0.5 & 5/5 & 0.077744 & 0.0024089 & 0.041453\\
W & 1 & 1 & 5/5 & 0.078489 & 0.0024146 & 0.040709\\
W & 1 & 2 & 5/5 & 0.083561 & 0.0029619 & 0.035637\\
W & 2 & 0.5 & 5/5 & 0.078115 & 0.0026867 & 0.041082\\
W & 2 & 1 & 5/5 & 0.078645 & 0.0027271 & 0.040553\\
W & 2 & 2 & 5/5 & 0.082021 & 0.002987 & 0.037177\\
R & 0 & 0.5 & 5/5 & 0.078748 & 0.002674 & 0.040449\\
R & 0 & 1 & 5/5 & 0.079083 & 0.0026474 & 0.040115\\
R & 0 & 2 & 5/5 & 0.084326 & 0.0031273 & 0.034871\\
R & 0.5 & 0.5 & 5/5 & 0.078122 & 0.0025783 & 0.041075\\
R & 0.5 & 1 & 5/5 & 0.078653 & 0.0025333 & 0.040544\\
R & 0.5 & 2 & 5/5 & 0.084279 & 0.0030702 & 0.034918\\
R & 1 & 0.5 & 5/5 & 0.077738 & 0.0024637 & 0.041459\\
R & 1 & 1 & 5/5 & 0.078489 & 0.0024146 & 0.040709\\
R & 1 & 2 & 5/5 & 0.08457 & 0.0030973 & 0.034628\\
R & 2 & 0.5 & 5/5 & \textbf{0.077544} & 0.0025055 & \textbf{0.041653}\\
R & 2 & 1 & 5/5 & 0.078127 & 0.0025295 & 0.04107\\
R & 2 & 2 & 5/5 & 0.081949 & 0.0021414 & 0.037249\\
F & 0 & 0.5 & 5/5 & 0.078748 & 0.002674 & 0.040449\\
F & 0 & 1 & 5/5 & 0.079083 & 0.0026474 & 0.040115\\
F & 0 & 2 & 5/5 & 0.084326 & 0.0031273 & 0.034871\\
F & 0.5 & 0.5 & 5/5 & 0.078122 & 0.0025783 & 0.041075\\
F & 0.5 & 1 & 5/5 & 0.078653 & 0.0025333 & 0.040544\\
F & 0.5 & 2 & 5/5 & 0.084279 & 0.0030702 & 0.034918\\
F & 1 & 0.5 & 5/5 & 0.077738 & 0.0024637 & 0.041459\\
F & 1 & 1 & 5/5 & 0.078489 & 0.0024146 & 0.040709\\
F & 1 & 2 & 5/5 & 0.08457 & 0.0030973 & 0.034628\\
F & 2 & 0.5 & 1/5 & 0.075291 & n/a & 0.042883\\
F & 2 & 1 & 1/5 & 0.075802 & n/a & 0.042372\\
F & 2 & 2 & 1/5 & 0.080293 & n/a & 0.03788\\*
\bottomrule
\noalign{\vspace{3pt}}
\caption{All thirty-six calibration settings for positive gain in the mechanism study, primary $q$-only condition. Modes W, R, and F are defined above. The Mapped column gives the number of datasets yielding a prediction divided by the total number for that mechanism. Covariance-subtraction feasibility is checked separately. $\Delta$ CWM compares mean CWM and diagnostic-setting NMSEs on the same available datasets. Lower NMSE and larger $\Delta$ CWM are better. Bold marks their best values among rows with all datasets mapped, including ties.\label{tab:calibration-gain}}\\
\end{longtable}\endgroup
\Needspace{5\baselineskip}\begingroup\small\setlength{\LTcapwidth}{\linewidth}
\begin{longtable}{lrrrrrr}\toprule
Spherical hidden rotation mode & $c_B$ & $c_N$ & Mapped & NMSE & SD & $\Delta$ CWM\\\midrule\endfirsthead
\toprule
Spherical hidden rotation mode & $c_B$ & $c_N$ & Mapped & NMSE & SD & $\Delta$ CWM\\\midrule\endhead
\bottomrule
\noalign{\vspace{3pt}}
\caption[]{Continued on next page.}\\
\endfoot
\endlastfoot
W & 0 & 0.5 & 5/5 & 0.77281 & 0.0081083 & 0.01721\\
W & 0 & 1 & 5/5 & 0.75786 & 0.0094424 & 0.032154\\
W & 0 & 2 & 5/5 & \textbf{0.73381} & 0.011026 & \textbf{0.056202}\\
W & 0.5 & 0.5 & 5/5 & 0.77433 & 0.0077959 & 0.015688\\
W & 0.5 & 1 & 5/5 & 0.76051 & 0.0089281 & 0.029502\\
W & 0.5 & 2 & 5/5 & 0.73779 & 0.010373 & 0.052231\\
W & 1 & 0.5 & 5/5 & 0.7756 & 0.0075585 & 0.014415\\
W & 1 & 1 & 5/5 & 0.76276 & 0.0085282 & 0.027255\\
W & 1 & 2 & 5/5 & 0.74125 & 0.0098368 & 0.048763\\
W & 2 & 0.5 & 5/5 & 0.77761 & 0.0072278 & 0.012408\\
W & 2 & 1 & 5/5 & 0.76636 & 0.0079574 & 0.023654\\
W & 2 & 2 & 5/5 & 0.747 & 0.0090225 & 0.043017\\
R & 0 & 0.5 & 5/5 & 0.77586 & 0.0075139 & 0.014154\\
R & 0 & 1 & 5/5 & 0.76276 & 0.0085299 & 0.027254\\
R & 0 & 2 & 5/5 & 0.73974 & 0.010072 & 0.050277\\
R & 0.5 & 0.5 & 5/5 & 0.77586 & 0.0075131 & 0.014155\\
R & 0.5 & 1 & 5/5 & 0.76276 & 0.0085291 & 0.027255\\
R & 0.5 & 2 & 5/5 & 0.73974 & 0.010072 & 0.050278\\
R & 1 & 0.5 & 5/5 & 0.77586 & 0.0075122 & 0.014155\\
R & 1 & 1 & 5/5 & 0.76276 & 0.0085282 & 0.027255\\
R & 1 & 2 & 5/5 & 0.73974 & 0.010071 & 0.050278\\
R & 2 & 0.5 & 5/5 & 0.77586 & 0.0075102 & 0.014157\\
R & 2 & 1 & 5/5 & 0.76276 & 0.0085262 & 0.027257\\
R & 2 & 2 & 5/5 & 0.73974 & 0.010069 & 0.050279\\
F & 0 & 0.5 & 5/5 & 0.77586 & 0.0075139 & 0.014154\\
F & 0 & 1 & 5/5 & 0.76276 & 0.0085299 & 0.027254\\
F & 0 & 2 & 5/5 & 0.73974 & 0.010072 & 0.050277\\
F & 0.5 & 0.5 & 5/5 & 0.77586 & 0.0075131 & 0.014155\\
F & 0.5 & 1 & 5/5 & 0.76276 & 0.0085291 & 0.027255\\
F & 0.5 & 2 & 5/5 & 0.73974 & 0.010072 & 0.050278\\
F & 1 & 0.5 & 5/5 & 0.77586 & 0.0075122 & 0.014155\\
F & 1 & 1 & 5/5 & 0.76276 & 0.0085282 & 0.027255\\
F & 1 & 2 & 5/5 & 0.73974 & 0.010071 & 0.050278\\
F & 2 & 0.5 & 5/5 & 0.77586 & 0.0075102 & 0.014157\\
F & 2 & 1 & 5/5 & 0.76276 & 0.0085262 & 0.027257\\
F & 2 & 2 & 5/5 & 0.73974 & 0.010069 & 0.050279\\*
\bottomrule
\noalign{\vspace{3pt}}
\caption{All thirty-six calibration settings for spherical hidden rotation in the mechanism study, primary $q$-only condition. Modes W, R, and F are defined above. The Mapped column gives the number of datasets yielding a prediction divided by the total number for that mechanism. Covariance-subtraction feasibility is checked separately. $\Delta$ CWM compares mean CWM and diagnostic-setting NMSEs on the same available datasets. Lower NMSE and larger $\Delta$ CWM are better. Bold marks their best values among rows with all datasets mapped, including ties.\label{tab:calibration-spherical}}\\
\end{longtable}\endgroup

\subsection{Identification and finite-sample stress}\label{app:followup-stress}
These nonvisual experiments support the identification and fallback
results in Section~\ref{sec:experiment}. They impose the shared-error
model, supply known calibration matrices, and cover eighty distinct
cells with five independent seeds per cell. Here $n_{\rm tr}$ denotes
covariance-training events per action; $\delta$, $G$, and $L$ denote
anisotropy, action-grid size, and the declared angular-slope bound.
The comparisons below use predictions fitted from factual residual samples.
Population risks computed from simulator moments, frame diagnostics,
selected branches, calibration feasibility, and oracle predictions based
on true simulator quantities are evaluation diagnostics.

\begin{figure}[!htbp]
\centering\includegraphics[width=\linewidth]{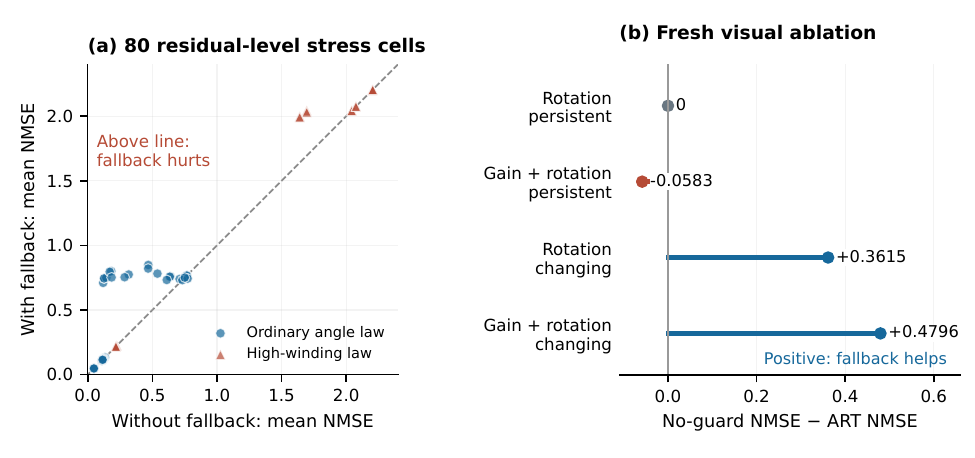}
\vspace{-0.4cm}
\caption{Fallback trade-offs. (a) Each point is one of the 80 unique stress
cells, averaging five seeds. Above the diagonal, fallback raises error;
below it, fallback lowers error. Counts are 20 higher, one lower and
59 unchanged. Points are not jittered, so some overlap. (b) The same
guard-free versus guarded comparison in the appearance study, using pooled
primary NMSE over ten seed blocks; positive differences favor fallback.
These are descriptive ablations.}
\label{fig:art-fallback}
\end{figure}

\paragraph{Fallback trade-offs.}
Figure~\ref{fig:art-fallback} summarizes the effect of fallback across
the stress cells and compares it with the appearance-study ablation.
ART has lower mean NMSE than CWM in every stress cell, although fallback
can worsen prediction relative to the same candidate without the guard.
Fallback executes in 21 of the 80 cells. Relative to the identical fitted
candidate without fallback, it increases mean NMSE in 20 cells, decreases it
in one, and changes nothing in 59. Sixteen harmful cells use the ordinary
angle law and four use the winding law, so the problem is not confined to
deliberate bound misspecification. The largest increase in
cell-mean NMSE caused by fallback is $0.62596$; the only decrease is $0.02935$.
Each cell averages five independent fits. Within each fit, both predictions
start from the same selected covariance candidate and calibration quantities.
The guarded prediction then applies the query-dependent fallback in
Section~\ref{sec:guard}, switching to the same-gain, zero-rotation candidate
when the rotation criterion flags the query path.

\FloatBarrier

\begin{figure}[!htbp]\centering\includegraphics[width=0.85\linewidth]{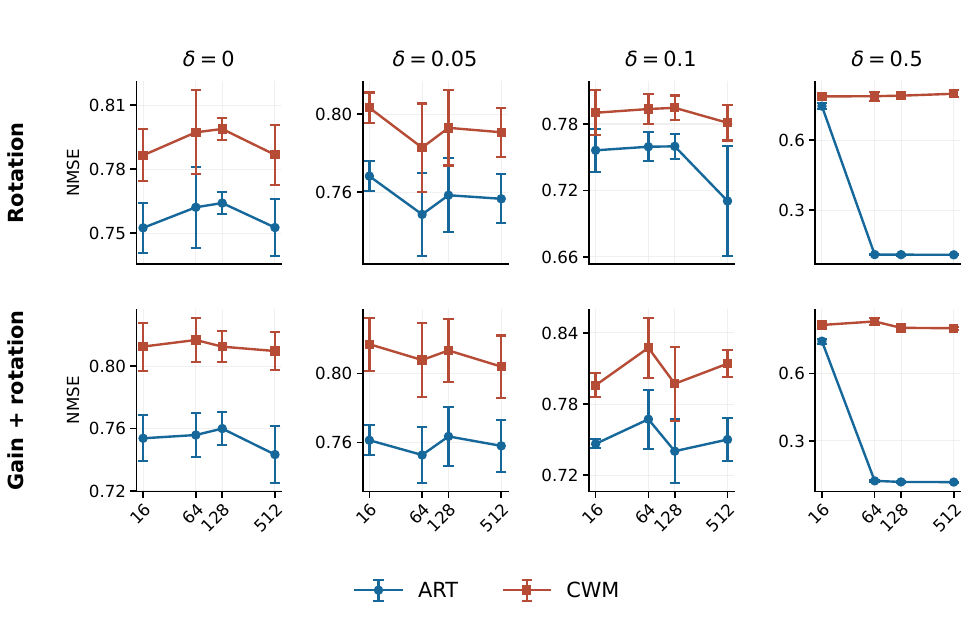}
\vspace{-0.4cm}
\caption{Sample-size and anisotropy response at fixed grid size. Error bars are sample standard deviations across five seeds.}\label{fig:art-sample-anisotropy}\end{figure}

\Needspace{0.8\textheight}
\paragraph{Identification and sample size.}
Figure~\ref{fig:art-sample-anisotropy} varies training samples per action
and anisotropy at $G=33$, complementing the grid-resolution sweep under
fixed per-action and approximately fixed total training budgets in
Figure~\ref{fig:art-grid-resolution}.
At $G=33$, $n_{\rm tr}=128$ and the ordinary rotation law, ART has mean
NMSE 0.10959 for $\delta=0.5$, compared with CWM's 0.79002. At $\delta=0$,
the corresponding errors are 0.76415 and 0.79891.
At $\delta=0.5$ and $G=33$, increasing the ordinary-rotation training
budget from 16 to 64 events per action lowers ART NMSE from 0.74527 to
0.10996; further increases to 128 and 512 yield 0.10959 and 0.10896.
The gain/rotation mechanism shows a similar drop from 0.74501 to 0.12052
between 16 and 64 events. Thus most of the observed improvement in these
settings occurs before the 128-event reference budget.

\begin{figure}[!htbp]\centering\includegraphics[width=0.8\linewidth]{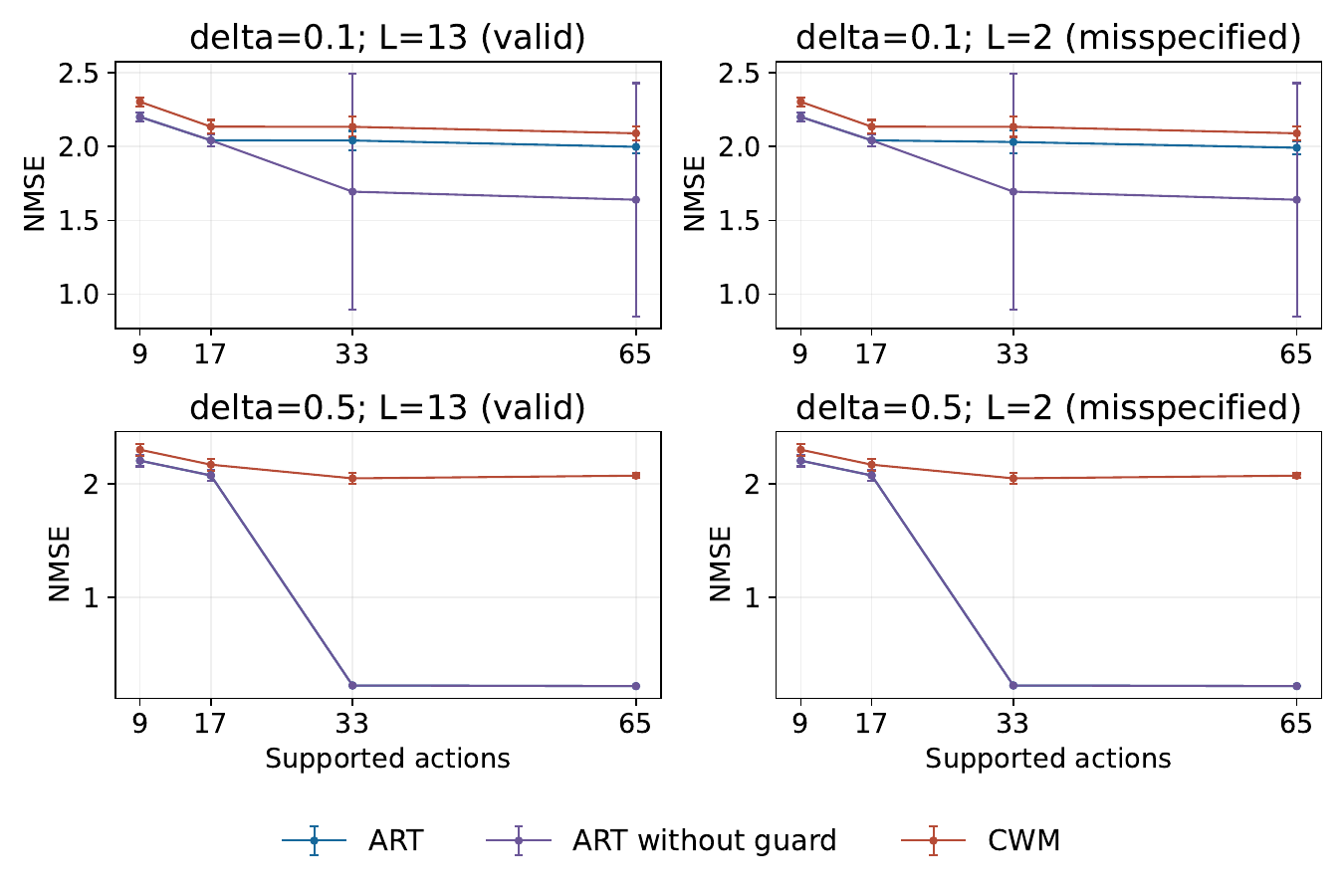}
\vspace{-0.4cm}
\caption{High-winding stress with valid and deliberately misspecified smoothness bounds. Varying grid resolution tests cases where distinct physical rotations yield the same covariance axes, and the $\pi/2$ adjacent-angle threshold at which nearest-neighbor axial lifting becomes ambiguous. Points are mean NMSEs and error bars are sample standard deviations across five seeds. These settings are reported separately from those using the ordinary rotation law.}\label{fig:stress-winding}\end{figure}

\paragraph{High-winding stress.}
Figure~\ref{fig:stress-winding} compares the rotation law
$\theta(q)=4\pi q$ under the valid angular-slope bound $L=13$
and the deliberately misspecified bound $L=2$.
The adjacent physical-angle change is $8\pi/(G-1)$: it equals
$\pi$ at $G=9$ and $\pi/2$ at $G=17$, so these grids cannot
uniquely resolve orientation by nearest-neighbor axial lifting.
At $G=33$ and $G=65$, the increments fall below this ambiguity threshold.
For $\delta=0.5$, ART's mean NMSE decreases from 2.206 and 2.076
on the two coarse grids to 0.224 and 0.218 on the finer grids,
under both declared bounds.
For weaker anisotropy, $\delta=0.1$, guarded ART
	remains near NMSE 2 even on the finer grids, whereas removing
	the guard gives 1.695 and 1.640.
Thus grid refinement helps substantially in the strongly anisotropic
setting, while the weaker-anisotropy results also expose the
finite-sample cost of fallback.

\paragraph{Complete cell-level results.}
Table~\ref{tab:stress-cells} reports all eighty cells, including the
settings summarized in the figures above. Guard gain is unguarded minus
guarded ART NMSE, so positive values indicate a benefit from fallback.

\clearpage
\Needspace{5\baselineskip}\begingroup\small\setlength{\LTcapwidth}{\linewidth}
\begin{longtable}{lrrrrrrr}\toprule
Mech. & $\delta$ & $G$ & $n_{\rm tr}$ & $L$ & CWM & ART & Guard gain\\\midrule\endfirsthead
\toprule
Mech. & $\delta$ & $G$ & $n_{\rm tr}$ & $L$ & CWM & ART & Guard gain\\\midrule\endhead
\bottomrule
\noalign{\vspace{3pt}}
\caption[]{Continued on next page.}\\
\endfoot
\endlastfoot
C & 0.1 & 33 & 16 & 2 & 0.04946 & \textbf{0.047256} & 0\\
C & 0.1 & 33 & 64 & 2 & 0.050143 & \textbf{0.047937} & 0\\
C & 0.1 & 33 & 128 & 2 & 0.050289 & \textbf{0.048174} & 0\\
C & 0.1 & 33 & 512 & 2 & 0.050445 & \textbf{0.048224} & 0\\
C & 0.5 & 33 & 16 & 2 & 0.051511 & \textbf{0.048442} & 0\\
C & 0.5 & 33 & 64 & 2 & 0.050235 & \textbf{0.047691} & 0\\
C & 0.5 & 33 & 128 & 2 & 0.051827 & \textbf{0.04903} & 0\\
C & 0.5 & 33 & 512 & 2 & 0.050191 & \textbf{0.047598} & 0\\
GR & 0 & 33 & 16 & 2 & 0.81264 & \textbf{0.75375} & 0\\
GR & 0 & 33 & 64 & 2 & 0.81688 & \textbf{0.75585} & 0\\
GR & 0 & 33 & 128 & 2 & 0.81259 & \textbf{0.75999} & 0\\
GR & 0 & 33 & 512 & 2 & 0.80979 & \textbf{0.7433} & 0\\
GR & 0.05 & 33 & 16 & 2 & 0.8169 & \textbf{0.76136} & 0\\
GR & 0.05 & 33 & 64 & 2 & 0.80773 & \textbf{0.75282} & 0\\
GR & 0.05 & 33 & 128 & 2 & 0.81329 & \textbf{0.76356} & 0\\
GR & 0.05 & 33 & 512 & 2 & 0.80393 & \textbf{0.75808} & -0.12277\\
GR & 0.1 & 9 & 128 & 2 & 0.90174 & \textbf{0.82108} & -0.3537\\
GR & 0.1 & 9 & 469 & 2 & 0.91967 & \textbf{0.75255} & -0.56786\\
GR & 0.1 & 17 & 128 & 2 & 0.83784 & \textbf{0.77505} & -0.45799\\
GR & 0.1 & 17 & 248 & 2 & 0.84494 & \textbf{0.75415} & -0.46897\\
GR & 0.1 & 33 & 16 & 2 & 0.7959 & \textbf{0.74652} & 0\\
GR & 0.1 & 33 & 64 & 2 & 0.82745 & \textbf{0.76726} & 0\\
GR & 0.1 & 33 & 128 & 2 & 0.79718 & \textbf{0.74034} & -0.029405\\
GR & 0.1 & 33 & 512 & 2 & 0.81408 & \textbf{0.75015} & -0.60654\\
GR & 0.1 & 65 & 64 & 2 & 0.80269 & \textbf{0.75111} & 0\\
GR & 0.1 & 65 & 128 & 2 & 0.79439 & \textbf{0.74382} & 0.029355\\
GR & 0.5 & 9 & 128 & 2 & 0.89273 & \textbf{0.1333} & 0\\
GR & 0.5 & 9 & 469 & 2 & 0.9031 & \textbf{0.12645} & 0\\
GR & 0.5 & 17 & 128 & 2 & 0.82935 & \textbf{0.12112} & 0\\
GR & 0.5 & 17 & 248 & 2 & 0.86038 & \textbf{0.12033} & 0\\
GR & 0.5 & 33 & 16 & 2 & 0.81723 & \textbf{0.74501} & -0.61868\\
GR & 0.5 & 33 & 64 & 2 & 0.83302 & \textbf{0.12052} & 0\\
GR & 0.5 & 33 & 128 & 2 & 0.8044 & \textbf{0.11576} & 0\\
GR & 0.5 & 33 & 512 & 2 & 0.80274 & \textbf{0.11502} & 0\\
GR & 0.5 & 65 & 64 & 2 & 0.80106 & \textbf{0.11468} & 0\\
GR & 0.5 & 65 & 128 & 2 & 0.79859 & \textbf{0.11649} & 0\\
R & 0 & 33 & 16 & 2 & 0.78654 & \textbf{0.7525} & 0\\
R & 0 & 33 & 64 & 2 & 0.79735 & \textbf{0.76215} & 0\\
R & 0 & 33 & 128 & 2 & 0.79891 & \textbf{0.76415} & 0\\
R & 0 & 33 & 512 & 2 & 0.78678 & \textbf{0.75265} & 0\\
R & 0.05 & 33 & 16 & 2 & 0.80322 & \textbf{0.76819} & 0\\
R & 0.05 & 33 & 64 & 2 & 0.78278 & \textbf{0.74856} & 0\\
R & 0.05 & 33 & 128 & 2 & 0.79294 & \textbf{0.7584} & 0\\
R & 0.05 & 33 & 512 & 2 & 0.79067 & \textbf{0.75658} & 0\\
R & 0.1 & 9 & 128 & 2 & 0.88834 & \textbf{0.84896} & -0.38078\\
R & 0.1 & 9 & 469 & 2 & 0.87804 & \textbf{0.80066} & -0.61895\\
R & 0.1 & 17 & 128 & 2 & 0.81767 & \textbf{0.78206} & -0.24283\\
R & 0.1 & 17 & 248 & 2 & 0.83381 & \textbf{0.79595} & -0.62596\\
R & 0.1 & 33 & 16 & 2 & 0.79016 & \textbf{0.75621} & 0\\
R & 0.1 & 33 & 64 & 2 & 0.79354 & \textbf{0.75945} & 0\\
R & 0.1 & 33 & 128 & 2 & 0.79464 & \textbf{0.7598} & -0.11947\\
R & 0.1 & 33 & 512 & 2 & 0.7811 & \textbf{0.7104} & -0.59123\\
R & 0.1 & 65 & 64 & 2 & 0.76517 & \textbf{0.73195} & 0\\
R & 0.1 & 65 & 128 & 2 & 0.76638 & \textbf{0.73279} & -0.12126\\
R & 0.5 & 9 & 128 & 2 & 0.8985 & \textbf{0.12394} & 0\\
R & 0.5 & 9 & 469 & 2 & 0.88715 & \textbf{0.1208} & 0\\
R & 0.5 & 17 & 128 & 2 & 0.81759 & \textbf{0.1135} & 0\\
R & 0.5 & 17 & 248 & 2 & 0.82214 & \textbf{0.11355} & 0\\
R & 0.5 & 33 & 16 & 2 & 0.78668 & \textbf{0.74527} & -0.61912\\
R & 0.5 & 33 & 64 & 2 & 0.78787 & \textbf{0.10996} & 0\\
R & 0.5 & 33 & 128 & 2 & 0.79002 & \textbf{0.10959} & 0\\
R & 0.5 & 33 & 512 & 2 & 0.79823 & \textbf{0.10896} & 0\\
R & 0.5 & 65 & 64 & 2 & 0.78268 & \textbf{0.11047} & 0\\
R & 0.5 & 65 & 128 & 2 & 0.78388 & \textbf{0.10944} & 0\\
R* & 0.1 & 9 & 128 & 2 & 2.304 & \textbf{2.2017} & 0\\
R* & 0.1 & 9 & 128 & 13 & 2.304 & \textbf{2.2017} & 0\\
R* & 0.1 & 17 & 128 & 2 & 2.1354 & \textbf{2.0428} & 0\\
R* & 0.1 & 17 & 128 & 13 & 2.1354 & \textbf{2.0428} & 0\\
R* & 0.1 & 33 & 128 & 2 & 2.1347 & \textbf{2.0316} & -0.33676\\
R* & 0.1 & 33 & 128 & 13 & 2.1347 & \textbf{2.0417} & -0.34688\\
R* & 0.1 & 65 & 128 & 2 & 2.0905 & \textbf{1.9925} & -0.35251\\
R* & 0.1 & 65 & 128 & 13 & 2.0905 & \textbf{1.9988} & -0.35873\\
R* & 0.5 & 9 & 128 & 2 & 2.3023 & \textbf{2.2057} & 0\\
R* & 0.5 & 9 & 128 & 13 & 2.3023 & \textbf{2.2057} & 0\\
R* & 0.5 & 17 & 128 & 2 & 2.1707 & \textbf{2.0758} & 0\\
R* & 0.5 & 17 & 128 & 13 & 2.1707 & \textbf{2.0758} & 0\\
R* & 0.5 & 33 & 128 & 2 & 2.05 & \textbf{0.22385} & 0\\
R* & 0.5 & 33 & 128 & 13 & 2.05 & \textbf{0.22385} & 0\\
R* & 0.5 & 65 & 128 & 2 & 2.0738 & \textbf{0.21837} & 0\\
R* & 0.5 & 65 & 128 & 13 & 2.0738 & \textbf{0.21837} & 0\\*
\bottomrule
\noalign{\vspace{3pt}}
\caption{All eighty unique stress cells: mean observed NMSE. Lower NMSE is better. Bold marks the smaller CWM/ART value within each cell. C is constant, R rotation, GR gain plus rotation; an asterisk denotes the high-winding law. Guard gain is no-guard minus guarded ART NMSE: positive means help and negative means harm. Under winding, $L=13$ is valid and $L=2$ deliberately misspecified. Overlapping panel cells are fitted once.\label{tab:stress-cells}}\\
\end{longtable}\endgroup

\end{document}